\documentclass{article}
\usepackage{style}
\usepackage{times}
\usepackage{enumitem}
\usepackage{hyperref}
\usepackage{url}
\usepackage{xspace}
\usepackage{needspace}
\usepackage{amsmath}
\usepackage{amssymb}
\usepackage{amsthm}
\usepackage{amsfonts}
\usepackage{bm}
\usepackage{algorithm}
\usepackage{algorithmic}
\usepackage{graphicx}
\usepackage{tabularx}
\usepackage{booktabs}
\usepackage{multirow}
\usepackage{array}
\usepackage{xcolor}
\usepackage{colortbl}

\theoremstyle{plain}
\newtheorem{theorem}{Theorem}
\newtheorem{lemma}{Lemma}             
\newtheorem{proposition}{Proposition}
\newtheorem{corollary}{Corollary}

\theoremstyle{definition}

\theoremstyle{remark}
\newtheorem{remark}{Remark}

\definecolor{posgreen}{RGB}{21, 128, 61}
\definecolor{negred}{RGB}{185, 28, 28}
\definecolor{zerogray}{RGB}{107, 114, 128}

\newcommand{\venice}{\textsc{Venice}\xspace}
\newcommand{\rslm}{\textsc{Rslm}\xspace}
\newcommand{\turboquant}{\textsc{TurboQuant}\xspace}
\newcommand{\rabitq}{\textsc{RaBitQ}\xspace}
\newcommand{\eden}{\textsc{EDEN}\xspace}

\newcommand{\pq}{\textsc{PQ}\xspace}
\newcommand{\caq}{\textsc{CAQ}\xspace}
\newcommand{\saq}{\textsc{SAQ}\xspace}

\newcommand{\opq}{\textsc{OPQ}\xspace}
\newcommand{\avq}{\textsc{AVQ}\xspace}

\newcommand{\glove}{\textsc{GloVe}\xspace}
\newcommand{\openai}{\textsc{OpenAI}\xspace}
\newcommand{\bigann}{\textsc{BigANN}\xspace}
\newcommand{\wikifull}{\textsc{Wiki}\xspace}
\newcommand{\gist}{\textsc{GIST-960}\xspace}
\newcommand{\wiki}{\textsc{Wiki}\xspace}
\newcommand{\recat}[2]{\ensuremath{\mathrm{Recall}@#1@#2}\xspace}

\newcommand{\topk}{Top-\ensuremath{k}\xspace}

\newcommand{\mips}{MIPS\xspace}

\newcommand{\vnu}{\bm{\nu}}

\def\Figref#1{Figure~\ref{#1}}

\def\Secref#1{Section~\ref{#1}}

\def\eqref#1{equation~\ref{#1}}

\def\Algref#1{Algorithm~\ref{#1}}

\def\Appref#1{Appendix~\ref{#1}}

\def\Propref#1{Proposition~\ref{#1}}
\def\Lemref#1{Lemma~\ref{#1}}
\def\Remref#1{Remark~\ref{#1}}

\def\1{\bm{1}}

\def\veta{{\bm{\eta}}}
\def\veps{{\bm{\varepsilon}}}
\def\vzero{{\bm{0}}}
\def\vone{{\bm{1}}}
\def\vmu{{\bm{\mu}}}

\def\vb{{\bm{b}}}

\def\ve{{\bm{e}}}

\def\vo{{\bm{o}}}
\def\vp{{\bm{p}}}
\def\vq{{\bm{q}}}
\def\vr{{\bm{r}}}
\def\vs{{\bm{s}}}

\def\vu{{\bm{u}}}
\def\vv{{\bm{v}}}
\def\vw{{\bm{w}}}
\def\vx{{\bm{x}}}
\def\vy{{\bm{y}}}
\def\vz{{\bm{z}}}

\def\mPi{{\bm{\Pi}}}
\def\mzero{{\boldsymbol{0}}}
\def\mA{{\bm{A}}}

\def\mC{{\bm{C}}}
\def\mD{{\bm{D}}}

\def\mH{{\bm{H}}}
\def\mI{{\bm{I}}}

\def\mO{{\bm{O}}}

\def\mR{{\bm{R}}}
\def\mS{{\bm{S}}}

\def\mU{{\bm{U}}}
\def\mV{{\bm{V}}}
\def\mW{{\bm{W}}}
\def\mX{{\bm{X}}}

\def\mZ{{\bm{Z}}}

\def\mLambda{{\bm{\Lambda}}}
\def\mSigma{{\bm{\Sigma}}}

\DeclareMathAlphabet{\mathsfit}{\encodingdefault}{\sfdefault}{m}{sl}
\SetMathAlphabet{\mathsfit}{bold}{\encodingdefault}{\sfdefault}{bx}{n}

\def\gB{{\mathcal{B}}}

\def\gF{{\mathcal{F}}}

\def\gI{{\mathcal{I}}}

\def\gQ{{\mathcal{Q}}}

\def\sP{{\mathbb{P}}}

\def\sR{{\mathbb{R}}}

\newcommand{\E}{\mathbb{E}}
\newcommand{\Ls}{\mathcal{L}}

\newcommand{\Var}{\mathrm{Var}}

\DeclareMathOperator*{\argmax}{arg\,max}

\DeclareMathOperator{\Tr}{Tr}

\title{Venice: Universal Spectral Rate-Distortion Quantization Framework for Vector Search}

\author{Thomas Vecchiato \thanks{Work done as a Student Researcher at Google.} \\
University of Copenhagen, Google \\
\texttt{thomas.vecchiato@di.ku.dk}
\And
Ji\v{r}\'{\i} I\v{s}a \\
Google \\
\texttt{jisa@google.com}
\And
Rastislav Lenhardt \\
Google \\
\texttt{lenhardt@google.com}
}

\iclrfinalcopy
\begin{document}

\maketitle

\begin{abstract}
High-dimensional vector embeddings impose severe memory and latency constraints in large-scale maximum inner product search.
Vector quantization has emerged as the standard compression paradigm, where existing state-of-the-art methods perform effectively under classical assumptions of uncorrelated dimensions and isotropic energy distributions.
Most real-world embeddings, however, exhibit a different geometry characterized by coordinate cross-correlations and anisotropic spectral decay, which we prove randomized Hadamard transforms redistribute rather than remove.
To harness the benefits of non-uniform bit budgets, remove these cross-correlations, and correct inner product distortion, we present \venice, a universal spectral framework that wraps arbitrary base quantizers as plug-and-play black boxes.
Grounded in Shannon rate-distortion theory, \venice transforms anisotropic embeddings into decoupled sub-vectors of uniform sensitivity through closed-form spectral decorrelation, water-filling rate allocation, and sensitivity equalization. This establishes the geometry downstream codecs were designed for, while norm restoration corrects the shrinkage of their output.
We not only mathematically prove the foundational properties of \venice, but also empirically validate its benefits across five benchmarks, wrapping six codecs of diverse nature.
Across $4$-, $2$-, and $1$-bit regimes, \venice consistently improves both training-free and learned codecs on anisotropic spectra, cutting recall loss by up to $93\%$ and rescuing ultra-low-bit quantizers from performance collapse.
\end{abstract}

\section{Introduction}
\label{sec:intro}

Vector search---returning the \topk items of a collection most similar to a query under inner product or Euclidean distance---is the retrieval primitive behind semantic search, recommendation and retrieval-augmented generation~\citep{johnson2019billionscalesimilarity, guo2020scann, malkov2018hnsw, wang2021survey}. Such collections routinely run to billions of high-dimensional vectors and cannot be held in full precision, so they are quantized and the scores are estimated from the codes. We focus on maximum inner product search (\mips); the same geometry arises in the quantization of LLM weights and KV caches~\citep{chee2023quip, ashkboos2024quarot}, which we do not address.

Quantizers are designed to minimize reconstruction error, yet what a retrieval system loses is the distortion of the scores it ranks by: for an encoding error $\ve$, that loss is $\Ls(\ve)=\ve^\top\mH\ve$, with $\mH$ the second moment of the query distribution (\Secref{sec:formulation:retrieval-distortion}). This loss is separable only in the eigenbasis of $\mH$, where each coordinate enters with an effective weight $\lambda_k\sigma_k^2$: its variance, scaled by its sensitivity $\lambda_k$, the cost the loss charges for an error along it. We show that a uniform budget then inflates the distortion by the ratio of the arithmetic to the geometric mean of these weights, which equals one only if the weights are equal (\Secref{sec:formulation:misalignment}). The two standard remedies prepare the data before coding, in opposite directions. \emph{Dimension balancing} applies a random orthogonal rotation so all coordinates carry comparable variance, which is what justifies giving each the same number of bits \citep{gao2025erabitq, zandieh2026turboquant}; \emph{adaptive allocation} keeps them unequal and varies the budget accordingly, granting more bits to the coordinates that carry more energy and few or none to the rest \citep{guo2016apq, paparrizos2022vaq}. We prove that a random rotation redistributes the energy of $\mH$ rather than removing it from the off-diagonal, and provably equalizes the diagonal only at high effective rank, which learned embeddings lack \citep{mu2017allbutthetop, gao2019representationdegeneration} (\Secref{sec:formulation:rotations}). Recent work combines the two, splitting PCA-ordered coordinates into consecutive groups, each rotated and given its own budget \citep{li2025saq}, but sets that budget per segment rather than per coordinate, and by variance alone.

\venice does not choose between the two. It makes coordinates equal in \emph{sensitivity} and applies the randomized rotation only inside blocks it has first made isotropic. It rests on four pillars, each with a formal guarantee (\Secref{sec:venice}). \emph{Spectral decorrelation} rotates into the eigenbasis of $\mH$ and subtracts the rotated mean, which cancels the cross-talk exactly and leaves every coordinate with its own weight $\lambda_k\sigma_k^2$. \emph{Reverse water-filling} distributes the rate over those weights in closed form, down to a level below which a coordinate earns no bits at all: pruning is part of the optimum. \emph{Sensitivity equalization} multiplies each surviving coordinate by $\lambda_k^{1/2}$, which turns the Hessian block of every tier---the coordinates that share a bit-width---into the identity, fulfilling expectations of base codecs; only then is a randomized Hadamard transform applied inside the tier, spreading its energy at no cost. Both orderings matter: the budget has to be decided while the weights are still unequal, since equalizing first would leave nothing to allocate on, and within a tier the rescaling has to precede the rotation, which would otherwise make the block non-diagonal again and restore the cross-talk. \emph{Norm restoration} finally overwrites the decoded length with a stored $f$-bit norm, undoing the shrinkage that decoding introduces, which differs from one vector to the next and reorders candidates whose scores are close. What each base quantizer receives is a zero-mean sub-vector whose coordinates are equally weighted, of comparable variance, and with energy spread across them: the regime it was built for. No stage is learned---the four reduce to an eigendecomposition, a bisection on a scalar, a diagonal rescaling followed by a random rotation, and a per-vector norm ratio.

\venice is thus designed as a framework rather than a standalone codec: because its four pillars act on the geometry and never on the code, it leaves the base quantizer's encoder and decoder untouched and wraps it as it is, adding one eigenbasis shared by the collection and one $f$-bit scalar per vector. We wrap six codecs, training-free and learned alike, on five collections of $100$ to $3072$ dimensions, at $4$, $2$ and $1$ bits per dimension. Recall loss drops by up to $93\%$ across every codec, collection, and rate but one, with \venice reducing recall loss by up to $51\%$ over \saq~\citep{li2025saq}. The sole exception is the null case the theory predicts: on \glove, whose spectrum is nearly flat, a water-filling returns a uniform allocation, and \venice reduces to a change of basis, yielding no statistically significant difference. A leave-one-out ablation finds no redundant pillar: removing spectral decorrelation or reverse water-filling costs up to $18.0$ recall points at $1$ bit.

Our contributions are the following.
\begin{itemize}[leftmargin=*, nosep]
\item \textbf{A retrieval-aware analysis of vector quantization (\Secref{sec:formulation}).} From the $\mH$-weighted retrieval loss we derive three design requirements---removing coordinate cross-talk, allocating rate to the weights $\lambda_k\sigma_k^2$, and correcting heterogeneous norm contraction---and prove that randomized Hadamard transforms retain most of the off-diagonal energy of $\mH$ and guarantee a uniform diagonal only at high effective rank, which most embeddings lack.
\item \textbf{\venice, a closed-form, codec-agnostic framework (\Secref{sec:venice}).} \venice separates data geometry from the code to wrap any base quantizer untouched via four pillars with formal guarantees: spectral decorrelation in the eigenbasis of $\mH$, reverse water-filling with built-in pruning, sensitivity equalization by $\lambda_k^{1/2}$ into tiers with identity Hessian blocks followed by a localized randomized Hadamard transform---an exact isometry of the retrieval loss---and per-vector norm restoration.
\item \textbf{Empirical validation (\Secref{sec:eval:results}).} Across six training-free and learned codecs, five collections and three bit budgets, \venice delivers consistent recall gains outside the predicted null case, surpasses \saq overall when wrapping \saq's own base codec (\caq), and has no redundant pillar under a leave-one-out ablation.
\end{itemize}

\section{Related Work}
\label{sec:related_work}

\textbf{Learned codebooks.}
\pq \citep{jegou2011pq} splits a vector into subvectors and learns one codebook per subspace by $k$-means; additive schemes \citep{babenko2014aq} drop the split and represent a vector as a sum of codewords drawn from multiple full-dimensional codebooks. \opq \citep{ge2013opq} learns the rotation applied before the split, in its parametric form choosing it so that variance is balanced across subspaces. A parallel line replaces Euclidean reconstruction with an objective aligned to retrieval: \citet{guo2016quantizationfastmips} learn codebooks that minimize inner-product error, and \avq \citep{guo2020scann} weights residual components parallel to each datapoint more heavily than orthogonal ones. Across all of them the bit budget is fixed in advance and identical across codebooks.

\textbf{Training-free codecs.}
A second family \citep{vargaftik2022eden, gao2024rabitq, gao2025erabitq, ann2026blockquant, zandieh2026turboquant, lenhardt2026rslm} involves no learning phase: the quantizer is built from a randomized orthogonal transform followed by a fixed rule applied at the same rate throughout, so its construction uses no training data and carries guarantees stated independently of the collection. Several of these codecs store the norm of a vector separately from its code.

\textbf{Adaptive codes.}
A third family varies the budget: across \pq subspaces \citep{guo2016apq}, across subspace codebooks sized by explained variance \citep{paparrizos2022vaq}, and across segments of PCA-projected coordinates by dynamic programming on quantization error \citep{li2025saq}; LVQ \citep{aguerrebere2024lvq} instead adapts the scale of each vector at a fixed bit-width.
In the three schemes that allocate budget, rate follows the variance of the data and the unit of allocation is a group of coordinates. \venice departs on both counts, allocating one budget per coordinate and weighting that coordinate's variance by how much the retrieval objective charges an error along it. SAQ \citep{li2025saq} is closest to \venice, making it a natural comparison on retrieval accuracy (\Secref{sec:eval}): it alone allocates bit-widths rather than dictionary sizes, and also rotates each group before quantizing it. The groups differ, though---in SAQ contiguous segments found by dynamic programming, in \venice the coordinates that received the same budget---and \venice rescales them before rotating, so the rotation acts on coordinates of equal retrieval weight (\Secref{sec:venice:equalization}).

Each of the above is a codec: a geometry and a code designed together. \venice separates them, determining only the geometry and leaving the code to any wrapped quantizer. This separation lets one construction be applied, unchanged, to learned and training-free codecs alike (\Secref{sec:eval}).

\section{Problem Formulation and Design Requirements}
\label{sec:formulation}

\subsection{Retrieval Distortion under Vector Quantization}
\label{sec:formulation:retrieval-distortion}

Given a query $\vq \in \sR^d$ and a finite collection of vectors $\mX \subset \sR^d$, \mips retrieves the vector $\vx^* \in \argmax_{\vx \in \mX} \langle \vq, \vx \rangle$. When collection cardinality $|\mX|$ and dimensionality $d$ are large, storing full-precision vectors creates severe memory and bandwidth bottlenecks. This motivates lossy vector quantization $\widehat{\vx} = \mathcal{Q}(\vx)$ at low bit-widths $b \ll 32$ bits per dimension (typically $b \le 8$) to compress storage footprint and accelerate query throughput \citep{jegou2011pq, johnson2019billionscalesimilarity}.

Replacing $\vx$ by $\widehat{\vx}$ induces an inner product error $\Delta_{\mathrm{IP}} = \langle \vq, \ve \rangle$, where $\ve = \vx - \widehat{\vx}$ is the quantization residual. Its squared error expands as $\Delta_{\mathrm{IP}}^2 = \ve^\top (\vq \vq^\top) \ve$. Since $\ve$ does not depend on $\vq$, taking the expectation over the query distribution $\vq \sim \mathcal{D}_\vq$ gives
\begin{equation}
\label{eq:expected-ip-loss}
\Ls(\ve) \triangleq \E_\vq\left[ \Delta_{\mathrm{IP}}^2 \right] = \ve^\top \mH \ve, 
\qquad
\mH \triangleq \E_\vq\left[\vq \vq^\top \right],
\end{equation}
so retrieval distortion is the $\mH$-weighted quadratic form of the residual, with $\mH$ the query second-moment matrix (referred to as the Hessian in the quantization literature).
Being symmetric positive semi-definite, $\mH$ admits the eigendecomposition
\begin{equation}
\label{eq:hessian-eigendecomposition}
\mH = \mV \mLambda \mV^\top = \sum_{k=1}^{d} \lambda_k \vv_k \vv_k^\top,
\;\;
\mV = [\vv_1, \dots, \vv_d],
\;\;
\mLambda = \mathrm{diag}(\lambda_1, \dots, \lambda_d),
\;\;
\lambda_1 \ge \cdots \ge \lambda_d \ge 0 .
\end{equation}
Following standard practice we assume that queries and datapoints share the same second-moment structure \citep{guo2016quantizationfastmips} and estimate $\mH$ by the empirical second moment $\tfrac{1}{|\mX|}\sum_{\vx \in \mX} \vx \vx^\top$.
In contrast to isotropic Euclidean error, \eqref{eq:expected-ip-loss} penalizes residual directions unequally: an error along $\vv_k$ costs $\lambda_k$ per unit of squared magnitude, and plain mean squared error is recovered only when $\mH \propto \mI$.
Learned embeddings, however, exhibit sharply decaying spectra with $\lambda_1 \gg \lambda_d$ \citep{mu2017allbutthetop, gao2019representationdegeneration}, so the two objectives are not equivalent.

Minimizing equation~\ref{eq:expected-ip-loss} also directly governs top-$k$ ranking: quantization inverts two candidates only when the score perturbation $\langle \vq, \ve_i - \ve_j \rangle$—whose RMS scale is $\sqrt{\ve^\top \mH \ve}$—exceeds their exact score gap.
Moreover, because relevant queries and documents share a collection's dominant semantic subspace, estimating $\mH$ from $\mX$ remains robust even under substantial query--document shift, as we verify in Section~\ref{sec:eval:results} and Appendix~\ref{app:query-shift}.

\subsection{Design Requirements for Retrieval-Aware Quantization}
\label{sec:formulation:misalignment}

We isolate three structural properties of \eqref{eq:expected-ip-loss} that bear directly on quantizer design.

\textsc{Cross-talk between coordinates.}
In the canonical basis the loss splits into a diagonal and an off-diagonal part,
\begin{equation}
\label{eq:crosstalk}
\Ls(\ve) = \sum_{j=1}^{d} H_{jj} e_j^2 + \sum_{j \ne k} H_{jk} e_j e_k .
\end{equation}
Encoders acting independently on coordinates, or on disjoint blocks of them---separable encoders---can only control the first sum; this class includes, for instance, scalar quantization~\citep{lloyd1982leastsquaresquantization}, \pq~\citep{jegou2011pq}, and the rotation-plus-coordinate-wise codecs of recent \mips systems~\citep{gao2024rabitq, zandieh2026turboquant, lenhardt2026rslm}. The loss and its diagonal part agree for every $\ve$ if and only if $\mH$ is diagonal, respectively block-diagonal, and the neglected energy $\mathrm{od}(\mH) \triangleq \sum_{j \ne k} H_{jk}^2 = \|\mH\|_F^2 - \sum_j H_{jj}^2$ is large precisely when the eigenbasis $\mV$ of \eqref{eq:hessian-eigendecomposition} is misaligned with the coordinate axes. This energy is inaccessible to any encoder in this class.

\textsc{Rate allocation across coordinates.}
In the eigenbasis of $\mH$ the loss is separable, but the bit-rate must still be distributed across coordinates. The high-resolution distortion-rate law makes the squared error of coordinate $j$ at bit-width $b_j$ proportional to $\sigma_j^2 2^{-2 b_j}$, with $\sigma_j^2$ the source variance along $\vv_j$~\citep{gersho2012vectorquantization}; its contribution to \eqref{eq:expected-ip-loss} is therefore proportional to $w_j 2^{-2 b_j}$, with effective weight $w_j = \lambda_j \sigma_j^2 > 0$. Standard pipelines enforce a uniform bit allocation $b_j \equiv R$. The following classical result~\citep{goyal2001theoreticaltransformcoding} quantifies the cost of ignoring the heterogeneity of $\vw = (w_1, \dots, w_d)$; we prove it in \Appref{app:proof-transform-gain}.
\begin{proposition}[Transform coding gain]
\label{prop:transform-coding-gain}
Let $w_1, \dots, w_d > 0$, and let $D(\vb) = \sum_j w_j 2^{-2 b_j}$ be the total distortion of the bit allocation $\vb = (b_1, \dots, b_d)$ subject to $b_j \ge 0$ and the budget $\tfrac{1}{d}\sum_j b_j = R$. Write $\mathrm{AM}(\vw)$ and $\mathrm{GM}(\vw)$ for the arithmetic and geometric means of $\vw$. If $R \ge \max_j \tfrac{1}{2}\log_2\big(\mathrm{GM}(\vw)/w_j\big)$, the uniform allocation $b_j \equiv R$ satisfies
\begin{equation}
\label{eq:am-gm-gain}
\frac{D(\text{uniform})}{\min_{\vb} D(\vb)} = \frac{\mathrm{AM}(\vw)}{\mathrm{GM}(\vw)} \ge 1,
\end{equation}
with equality iff $w_1 = \cdots = w_d$; the minimum is attained at $b_j^\star = R + \tfrac{1}{2}\log_2\big(w_j / \mathrm{GM}(\vw)\big)$.
\end{proposition}
The penalty is the arithmetic-to-geometric mean ratio of the effective weights: a uniform budget is optimal only for a flat profile, and the ratio grows without bound as $\vw$ becomes skewed. Under the estimator of \Secref{sec:formulation:retrieval-distortion}, $\sigma_j^2$ equals $\lambda_j$ up to a squared mean component, so $\vw$ tracks the squared spectrum, whose sharp decay is precisely the regime where uniform allocation is most costly.

\textsc{Norm contraction under MMSE reconstruction.}
Any quantizer reconstructing by the conditional mean of its cell satisfies the orthogonality principle $\E[\langle \widehat{\vx}, \ve \rangle] = 0$~\citep{gersho2012vectorquantization}, hence $\E[\|\widehat{\vx}\|_2^2] = \E[\|\vx\|_2^2] - \E[\|\ve\|_2^2] \le \E[\|\vx\|_2^2]$: reconstructions are systematically shorter than their originals and inner products are biased toward zero. A \emph{common} multiplicative factor would be harmless, since \mips rankings are invariant to a global positive rescaling of all scores; what matters is that the shrinkage is \emph{heterogeneous} across datapoints, which reorders candidates with nearby scores; this is the regime that determines \topk recall. These three properties are simultaneously addressed by quantizing in the eigenbasis of $\mH$, allocating rate to the spectrum, and restoring norms after decoding. A natural objection is that a cheap randomized rotation already secures the first, a possibility we examine in \Secref{sec:formulation:rotations}.

\subsection{Randomized Rotations under Spectral Anisotropy}
\label{sec:formulation:rotations}

A Randomized Hadamard Transform (RHT)~\citep{ailon2006rht} is the standard data-oblivious remedy for coordinate heterogeneity and the preprocessing step of the rotation-based codecs cited above. Let $\mR = \mW \mD$, where $\mW$ is the normalized Walsh-Hadamard matrix, so that $|W_{ij}| = d^{-1/2}$, and $\mD = \mathrm{diag}(\varepsilon_1, \dots, \varepsilon_d)$ has i.i.d. Rademacher entries; write $\widetilde{\mH} = \mR \mH \mR^\top$. We measure how far $\widetilde{\mH}$ is from the isotropic target $(\Tr \mH / d)\, \mI$, which is the relevant target because these codecs minimize an unweighted squared error, optimal precisely when $\mH \propto \mI$: the question is whether the rotation makes that implicit assumption true. Proofs are deferred to \Appref{app:rotation-proofs}.

\begin{theorem}[Diagonal equalization]
\label{thm:rht-variance}
$\forall i$, $\E_\mD[\widetilde{H}_{ii}] = \Tr(\mH)/d$ and
\begin{equation}
\label{eq:rht-variance}
\Var_\mD\big(\widetilde{H}_{ii}\big) = \frac{2\,\mathrm{od}(\mH)}{d^2} .
\end{equation}
\end{theorem}
The transform equalizes the diagonal in expectation, but its fluctuation is governed by $\mathrm{od}(\mH)$, the same quantity that \Secref{sec:formulation:misalignment} identified as inaccessible to separable encoders, and vanishes only when $\mH$ is already diagonal. The proof uses only $|W_{ij}| = d^{-1/2}$.
\begin{corollary}[Off-diagonal retention]
\label{cor:od-retention}
Let $r(\mH) \triangleq (\Tr \mH)^2 / \|\mH\|_F^2 \in [1, d]$. Then
\begin{equation}
\label{eq:od-retention}
\frac{\E_\mD\big[\mathrm{od}(\widetilde{\mH})\big]}{\|\mH\|_F^2}
= 1 - \frac{r(\mH)}{d} - \frac{2\,\mathrm{od}(\mH)}{d\,\|\mH\|_F^2}
\ \ge\ 1 - \frac{r(\mH) + 2}{d} .
\end{equation}
\end{corollary}
The quantity $r(\mH)$ is the effective number of significant eigenvalues: $r(\mH) = d$ for a flat spectrum and $r(\mH) = 1$ when $\mH$ has rank one. Since $\|\widetilde{\mH}\|_F = \|\mH\|_F$ for every rotation, \eqref{eq:od-retention} says that a random rotation redistributes Frobenius energy rather than removing it, leaving, in expectation, a fraction at least $1 - (r(\mH)+2)/d$ off the diagonal.
\begin{theorem}[Concentration]
\label{thm:rht-concentration}
Let $\rho(\mH) \triangleq \Tr(\mH) / \|\mH\|_2$. There is an absolute constant $c > 0$ such that, for every $\epsilon \in (0,1)$,
\begin{equation}
\label{eq:rht-concentration}
\sP_\mD\Big( \max_{i \le d} \big| \widetilde{H}_{ii} - \Tr(\mH)/d \big|
> \epsilon \,\Tr(\mH)/d \Big)
\le 2d \exp\!\big( -c \min\{ \epsilon^2 r(\mH),\, \epsilon \rho(\mH) \} \big) .
\end{equation}
\end{theorem}
The right-hand side falls below one only if $r(\mH) \gtrsim \epsilon^{-2} \log(2d)$ and $\rho(\mH) \gtrsim \epsilon^{-1} \log(2d)$. Both quantities are at most $d$, with equality only for a flat spectrum, so at any moderate accuracy $\epsilon$ the guarantee requires a high effective rank: precisely the situation excluded in \Secref{sec:formulation:retrieval-distortion}. Theorem~\ref{thm:rht-variance} also locates the regime in which a randomized transform is exactly benign: a vanishing \eqref{eq:rht-variance} is not enough, since a diagonal but non-isotropic $\mH$ has no fluctuation and is still rotated into a non-diagonal $\mR\mH\mR^\top$, whereas on a block equal to $\lambda\mI$ the transform acts trivially, $\mO(\lambda\mI)\mO^\top = \lambda\mI$ for every orthogonal $\mO$. A randomized rotation can thus reshape the source distribution at no cost to \eqref{eq:expected-ip-loss}, when applied within the eigenbasis of $\mH$ rather than in place of it (\Secref{sec:venice}).

\section{The \venice Framework}
\label{sec:venice}

\definecolor{algcomment}{RGB}{148, 163, 184}
\newcommand{\algcomm}[1]{\textcolor{algcomment}{// #1}}

\begin{algorithm}[t]
\caption{\venice: universal spectral rate-distortion framework wrapping a base quantizer}
\label{alg:venice-framework}
{\footnotesize
\begin{algorithmic}[1]
\REQUIRE Vectors $\mX \in \sR^{N\times d}$, with rows indexed by
  $i \in \{1,\dots,N\}$ and coordinates by $k \in \{1,\dots,d\}$; target rate
  $R \in \sR_{>0}$ in b/dim; bit tiers $\gB = \{0\} \cup \gB^{+}$, with active
  tiers $\gB^{+} \subset \mathbb{Z}_{\ge 1}$; norm precision $f$ in bits;
  iterations $T_{\max}$; base quantizers
  $(\gQ_b, \gQ_b^{-1})_{b \in \gB^{+}}$, applied row-wise.
\ENSURE Per index: basis $\mV$, rotated mean $\vnu$, allocation $\vb^\star$,
  scales $\vs$, tier rotations $\{\mR_b\}$. Per vector: codes
  $\big(c^{(b)}_i\big)_{b \in \gB^{+}}$ and quantized norm $n_i$.
\STATE $\mH \leftarrow \tfrac{1}{N}\mX^\top\mX$; \quad
  $\mH = \mV\mLambda\mV^\top$, $\lambda_1 \ge \dots \ge \lambda_d \ge 0$
  \hfill \algcomm{\textbf{Pillar I}: decorrelation}
\STATE $\vmu \leftarrow \tfrac{1}{N}\mX^\top\vone_N$; \;
  $\vnu \leftarrow \mV^\top\vmu$; \;
  $\mZ \leftarrow \mX\mV - \vone_N\vnu^\top$
  \hfill \algcomm{rotate, then center}
\STATE $w_k \leftarrow \lambda_k\sigma_k^2$ with
  $\sigma_k^2 = \tfrac{1}{N}\sum_i Z_{ik}^2$, $\forall k$
\STATE $[\theta_{\min},\theta_{\max}] \leftarrow
  \big[\, 2^{-2\max\gB}\min_k w_k, \;\, \max_k w_k \,\big]$
  \hfill \algcomm{\textbf{Pillar II}: reverse water-filling}
\STATE \textbf{for} $t = 1, \dots, T_{\max}$ \textbf{do}
\STATE \quad $\theta \leftarrow \tfrac{1}{2}(\theta_{\min}+\theta_{\max})$; \;
  \textbf{if} \; $\sum_k \big\lfloor \tfrac{1}{2}\log_2(w_k/\theta) \big\rfloor_\gB
  > Rd$ \; \textbf{then} \; $\theta_{\min} \leftarrow \theta$ \; \textbf{else} \;
  $\theta_{\max} \leftarrow \theta$
\STATE $b^\star_k \leftarrow
  \big\lfloor \tfrac{1}{2}\log_2(w_k/\theta_{\max}) \big\rfloor_\gB$,
  $\forall k$; \;
  $\gI_b \leftarrow \{k : b^\star_k = b\}$, \;
  $d_b \leftarrow |\gI_b|$, \; $\forall b \in \gB$; \;
  $\gI_{+} \leftarrow \bigcup_{b \in \gB^{+}} \gI_b$
\STATE $s_k \leftarrow \lambda_k^{-1/2}$ for $k \in \gI_{+}$ and $1$ otherwise;
  \; $\mU \leftarrow \mZ \operatorname{diag}(\vs)^{-1}$
  \hfill \algcomm{\textbf{Pillar III}: $\lambda_k s_k^2 = 1$ on $\gI_{+}$}
\STATE \textbf{for all} $b \in \gB^{+}$: \;
  $\mC_b \leftarrow \gQ_b\big( \mU_{[:,\gI_b]} \, \mR_b^\top \big)$
  \hfill \algcomm{localized RHT}
\STATE $n_i \leftarrow \big[\, \|\vz_{i,\gI_{+}}\| \,\big]_f$, $\forall i$
  \hfill \algcomm{\textbf{Pillar IV}: norm of the active coordinates}
\end{algorithmic}
\hrule
\vspace{0.5ex}
\noindent\textbf{Decode.} For every active tier $b \in \gB^{+}$ set
$\widehat{\mU}_{[:,\gI_b]} \leftarrow \gQ_b^{-1}(\mC_b)\,\mR_b$, so that
$\widehat{\vu}_i$ is supported on $\gI_{+}$.
Undo the scaling, $\widetilde{\vz}_i \leftarrow
\operatorname{diag}(\vs)\,\widehat{\vu}_i$; rescale the resulting direction to
the stored length, $\widehat{\vz}_i \leftarrow
n_i \cdot \big( \widetilde{\vz}_i / \|\widetilde{\vz}_i\| \big)$, or $\vzero$ if
$\widetilde{\vz}_i = \vzero$; rotate back,
$\widehat{\vx}_i \leftarrow \mV(\widehat{\vz}_i + \vnu)$.
\par
\noindent\textbf{Notation.} $\vz_i$ and $\vu_i$ are the $i$-th rows of $\mZ$ and
$\mU$, $\mU_{[:,\gI]}$ is the submatrix of columns indexed by $\gI$, and
$\vz_{i,\gI}$ is the restriction of $\vz_i$ to the coordinates in $\gI$;
$\gI_{+}$ is the set of active coordinates and $\gI_0$ its complement;
$\mC_b$ stacks the tier-$b$ codes $c^{(b)}_i$, one per vector;
$[\,a\,]_f$ is the scalar $a$ quantized to $f$ bits;
$\lfloor r \rfloor_\gB = \max\{b \in \gB : b \le \max(r,0)\}$ rounds a
continuous rate down to an admissible tier;
$\mR_b = \mW_{d_b}\mD_b$ is the RHT of \Secref{sec:formulation:rotations}
restricted to the tier-$b$ block, applied block-wise so that $\mR_b$ is
orthogonal for every $d_b$.
}
\end{algorithm}

\venice realizes, in a single index-construction stage, the three remedies of \Secref{sec:formulation:misalignment} together with the rotation that \Secref{sec:formulation:rotations} shows to be exactly benign inside the eigenbasis. \emph{Spectral decorrelation} (\Secref{sec:venice:decorrelation}) rotates into the eigenbasis of $\mH$ and subtracts the rotated mean, turning the Hessian into $\mLambda$ and cancelling the cross-talk term of \eqref{eq:crosstalk}. \emph{Reverse water-filling} (\Secref{sec:venice:allocation}) distributes the target rate across coordinates according to the weights $\vw$ of \Secref{sec:formulation:misalignment}, realizing the gain of \eqref{eq:am-gm-gain} over a uniform budget; bit-widths come from the tier set $\gB$, and the coordinates that do not earn an active tier are pruned. \emph{Sensitivity equalization} (\Secref{sec:venice:equalization}) multiplies each active coordinate by $\lambda_k^{1/2}$, which makes the Hessian block of every tier the identity, the condition required by \Secref{sec:formulation:rotations}, and only then applies a randomized rotation inside the block, reshaping the sub-vector without changing \eqref{eq:expected-ip-loss}. \emph{Norm restoration} (\Secref{sec:venice:norm}) counteracts the heterogeneous shrinkage of \Secref{sec:formulation:misalignment} with one factor per datapoint.

\Algref{alg:venice-framework} states the procedure, with $\mX$ now denoting the $N \times d$ matrix stacking the collection. Every active tier thus receives a sub-vector whose coordinates are equally important, its Hessian block being the identity, and whose energy the in-block rotation spreads uniformly: the regime a base quantizer is built for. \venice asks nothing of $\gQ_b$ beyond an encoder and a decoder, which is what lets one construction wrap codecs of different nature; it is also free of learned parameters, its four stages reducing to an eigendecomposition, a bisection on a scalar, a rescaling followed by a random rotation, and a per-vector norm ratio.

\subsection{Pillar I: Spectral Decorrelation}
\label{sec:venice:decorrelation}

\venice encodes in the eigenbasis $\mV$ of \eqref{eq:hessian-eigendecomposition}, computed once from the index. Writing $\vmu$ for the sample mean of $\mX$ and $\vnu \triangleq \mV^\top \vmu$ for its coordinates in that basis, each vector is encoded as $\vz_i = \mV^\top \vx_i - \vnu$ and reconstructed as $\widehat{\vx}_i = \mV(\widehat{\vz}_i + \vnu)$, with $\mV$ and $\vnu$ shared by the whole index. Since $\mV$ is orthogonal and $\vnu$ is re-added exactly, the residual is $\ve_i = \mV(\vz_i - \widehat{\vz}_i)$, so \eqref{eq:expected-ip-loss} evaluates to
\begin{equation}
\label{eq:venice:diagonal-loss}
\Ls(\ve_i)
= (\vz_i - \widehat{\vz}_i)^\top \big( \mV^\top \mH \mV \big) (\vz_i - \widehat{\vz}_i)
= \sum_{k=1}^{d} \lambda_k \big( z_{ik} - \widehat{z}_{ik} \big)^2 ,
\end{equation}
because $\mV^\top \mH \mV = \mLambda$ by \eqref{eq:hessian-eigendecomposition}.
This settles the first requirement of \Secref{sec:formulation:misalignment} exactly: $\mathrm{od}(\mV^\top \mH \mV) = 0$, so the off-diagonal sum of \eqref{eq:crosstalk} is removed, the diagonal objective available to a separable encoder coincides with the retrieval loss for every residual, and the energy declared there to be inaccessible no longer exists. No other basis achieves this, since $\mathrm{od}(\mU^\top \mH \mU) = 0$ forces the columns of $\mU$ to be eigenvectors of $\mH$, whereas a data-oblivious rotation leaves, in expectation, a fraction at least $1 - (r(\mH)+2)/d$ of that energy off the diagonal by \eqref{eq:od-retention}. Finally, the coordinates $z_{ik}$ have zero mean and variance $\sigma_k^2 = \lambda_k - \nu_k^2$, since $\mV^\top \mSigma \mV = \mLambda - \vnu\vnu^\top$ for the covariance $\mSigma = \mH - \vmu\vmu^\top$; they form the weights $w_k = \lambda_k \sigma_k^2$ used by \Secref{sec:venice:allocation}.

\subsection{Pillar II: Reverse Water-Filling}
\label{sec:venice:allocation}

The off-diagonal term of \eqref{eq:crosstalk} couples the coordinates, so before \Secref{sec:venice:decorrelation} the distortion was not a sum of per-coordinate ones and no rate could be assigned to a coordinate in isolation. It now is: \Secref{sec:formulation:misalignment} charges coordinate $k$ the distortion $w_k 2^{-2 b_k}$ at bit-width $b_k$, so an allocation costs $D(\vb) = \sum_k w_k 2^{-2 b_k}$, and the weights $w_k = \lambda_k \sigma_k^2$ decay steeply (\Secref{sec:formulation:retrieval-distortion}), which is the regime in which the uniform $b_k \equiv R$ is most wasteful, by \eqref{eq:am-gm-gain}. We therefore allocate by reverse water-filling~\citep{shannon1959waterfilling, cover1991informationtheory}, derived for $D(\vb)$ from the Karush-Kuhn-Tucker conditions in \Appref{app:proof-waterfilling}.

\begin{proposition}[Reverse water-filling]
\label{prop:reverse-waterfilling}
Let $w_1, \dots, w_d > 0$ and $R > 0$. The problem $\min_{\vb} D(\vb)$ subject to
$b_k \ge 0$ and $\tfrac{1}{d}\sum_k b_k = R$ has a unique minimizer,
\begin{equation}
\label{eq:venice:waterfilling}
b^\star_k = \Big( \tfrac{1}{2} \log_2 \frac{w_k}{\theta} \Big)_{\!+} ,
\qquad
D(\vb^\star) = \sum_{k=1}^{d} \min(\theta, w_k) ,
\end{equation}
where $(\cdot)_+ = \max(\cdot, 0)$ and $\theta > 0$ is the unique level at which
$\sum_k b^\star_k = Rd$.
\end{proposition}

The level $\theta$ is a distortion threshold determined by the rate budget. Every coordinate with $w_k > \theta$ receives rate until its distortion equals $\theta$; every coordinate with $w_k \le \theta$ already costs no more than that, so the same rate reduces $D(\vb)$ more elsewhere and it is left unencoded, $b^\star_k = 0$. Pruning is therefore part of the optimum rather than a criterion beside it, and it concentrates the $Rd$ bits on the $m = |\gI_{+}| \le d$ active coordinates, an average of $Rd/m \ge R$ bits each.

\venice evaluates \eqref{eq:venice:waterfilling} over the tier set $\gB$, replacing $(\cdot)_+$ by $\lfloor \cdot \rfloor_\gB$ and locating $\theta$ by bisection on $[\theta_{\min}, \max_k w_k]$ (\Algref{alg:venice-framework}, lines~4--6), which converges because raising $\theta$ lowers every $b^\star_k$; rounding down keeps the realized rate at or below $R$, and restricting rates to $\gB$ is the usual Lagrangian treatment of a discrete quantizer family \citep{shoham1988efficientbitallocation}. The law $w_k2^{-2b_k}$ is derived in the limit of large $b_k$, whereas the allocation is computed at low rate. The law is exact at $b_k=0$ (Remark~\ref{rem:app:wf-exact} in Appendix~\ref{app:proof-waterfilling}), and for any strictly decreasing distortion curve shared by all coordinates, the optimal allocation still assigns rate in the order of $w_k$, and any pruned coordinates are those of smallest weight (Remark~\ref{rem:app:beyond_law}). A more accurate curve can therefore only shift the boundaries between tiers: allocating instead with the measured distortion of each base codec changes the mean recall loss of \venice by at most $3.3\%$ at $R\in\{1,2,4\}$ (Appendix~\ref{app:distortion}).

Coordinates in a tier share a bit-width but not a sensitivity: the $\lambda_k$ inside it still differ, so \eqref{eq:venice:diagonal-loss} charges their errors unequally, while the base quantizer minimizes an unweighted one. \Secref{sec:venice:equalization} removes the mismatch.

\subsection{Pillar III: Sensitivity Equalization}
\label{sec:venice:equalization}

A tier groups coordinates of the same bit-width but of different sensitivity, and $\gQ_b$ never sees $\lambda_k$. \venice moves the weights out of the metric and into the data,
\begin{equation}
\label{eq:venice:scaling}
u_{ik} = \lambda_k^{1/2} z_{ik} \quad (k \in \gI_{+}),
\qquad\text{so that}\qquad
\mLambda_b \mapsto \mLambda_b^{-1/2} \mLambda_b \mLambda_b^{-1/2} = \mI_{d_b}
\quad \forall b \in \gB^{+} ,
\end{equation}
making every tier block $\mLambda_b$ of $\mLambda$ the identity, so that unweighted squared error on $\vu$ is exactly what those coordinates contribute to \eqref{eq:venice:diagonal-loss}. The same rescaling gives $u_{ik}$ variance $w_k$, and since \Secref{sec:venice:allocation} assigns the same bit-width to coordinates of comparable $w_k$, a tier is also a group of comparable variance. An identity block is moreover the condition under which \Secref{sec:formulation:rotations} shows an in-block rotation to be harmless, so each tier is then rotated by the RHT $\mR_b$ of that section, $\vy_{i,b} = \mR_b \vu_{i,b}$, where $\vu_{i,b}$ is the tier-$b$ block of $\vu_i$; the rotation spreads its energy at no cost to the loss, and $\vy_{i,b}$ is the sub-vector handed to $\gQ_b$. The order matters: rotating first would leave $\mR_b \mLambda_b \mR_b^\top$, no longer diagonal, and the cross-talk removed in \Secref{sec:venice:decorrelation} would return. Both steps are isometries of \eqref{eq:venice:diagonal-loss}, proved in \Appref{app:proof-tier-isometry}.

\begin{proposition}[Tier isometry]
\label{prop:tier-isometry}
Let $\widehat{\vy}_{i,b}$ be the reconstruction of $\vy_{i,b}$ returned by $\gQ_b$, and let $\widetilde{\vz}_i$ have blocks $\mLambda_b^{-1/2} \mR_b^\top \widehat{\vy}_{i,b}$ and zero on $\gI_0$. For every orthogonal $\mR_b$,
\begin{equation}
\label{eq:venice:tier-isometry}
\Ls\big( \mV(\vz_i - \widetilde{\vz}_i) \big)
= \sum_{b \in \gB^{+}} \big\| \vy_{i,b} - \widehat{\vy}_{i,b} \big\|_2^2
\; + \sum_{k \in \gI_0} \lambda_k z_{ik}^2 .
\end{equation}
\end{proposition}

Every tier therefore reaches its quantizer as a zero-mean sub-vector whose coordinates are equally weighted, of comparable variance, and with energy spread across them: the regime a base quantizer is built for. Its squared error is the first term of \eqref{eq:venice:tier-isometry}, charged to \eqref{eq:expected-ip-loss} without reweighting, so any reduction of it lowers the retrieval loss by the same amount, whatever $\gQ_b$ optimizes internally; the second term is the pruning cost already fixed by \Secref{sec:venice:allocation}. All components are attributed for: the shrinkage of \Secref{sec:formulation:misalignment} survives, and \Secref{sec:venice:norm} corrects it.

\subsection{Pillar IV: Norm Restoration}
\label{sec:venice:norm}

The first three pillars shape the input of $\gQ_b$; the last corrects its output. On average a decoder returns a reconstruction shorter than the vector it encodes (\Lemref{lem:contraction}, \Appref{app:contraction}), and the amount differs from one vector to the next. A common factor would be harmless, since \mips orderings are invariant to a global positive rescaling, but unequal factors reorder candidates whose scores are close---the regime that decides top-$k$ recall (\Secref{sec:formulation:misalignment}). The correction is therefore made one datapoint at a time: \venice stores the norm of its active coordinates to $f$ bits, $n_i = [\,\|\vz_{i,\gI_{+}}\|\,]_f$, and rescales the decoded direction to that length,
\begin{equation}
\label{eq:venice:norm}
\widehat{\vz}_i = n_i \, \frac{\widetilde{\vz}_i}{\|\widetilde{\vz}_i\|} ,
\qquad\text{so that}\qquad
\|\widehat{\vz}_i\| = n_i \quad \forall i.
\end{equation}
Every contraction factor is set to one, and what remains is an error in direction. The step reads only $\widetilde{\vz}_i$ and overwrites its length, so it assumes nothing about how the code was produced: a quantizer that already restores its own norm, as in \citet{lenhardt2026rslm} or \citet{zandieh2026turboquant}, is left as it was up to the $f$-bit precision, since the stored length replaces the one it returns, while a quantizer that does not is corrected.

\section{Experimental Evaluation}
\label{sec:eval}

\subsection{Experimental Setup}
\label{sec:eval:setup}

\textbf{Datasets.}
We evaluate on five standard benchmarks spanning modalities, data geometries, and dimensional regimes: 
\glove ($d{=}100$, $1$M vectors) \citep{pennington2014glove},
\bigann ($d{=}128$, $100$M vectors) \citep{jegou2011bigann},
\gist ($d{=}960$, $1$M vectors) \citep{jegou2011pq},
\openai ($d{=}1536$, $2$M vectors) \citep{neelakantan2022openai, simhadri2022bigannbenchamrks}, and
\wikifull ($d{=}3072$, $2$M vectors) \citep{wikipedia2026corpus, google2026geminiembedding}; \Appref{app:datasets} describes each.
For each we evaluate $500$ randomly sampled test queries against exact full-precision ground truth.

\textbf{Base codecs.}
We consider six codecs of different nature: \eden~\citep{vargaftik2022eden}, \textsc{Extended-}\rabitq (hereafter \rabitq)~\citep{gao2025erabitq}, \turboquant~\citep{zandieh2026turboquant}, \rslm~\citep{lenhardt2026rslm}, \pq~\citep{jegou2011pq}, and \caq~\citep{li2025saq}; \Appref{app:codecs} describes each. Every codec is evaluated standalone and wrapped, unmodified, by \venice at $4$-, $2$- and $1$-bit per dimension on average.

\textbf{Metrics.}
$\mathrm{Recall}@X@Y$ is the fraction of the exact Top-$X$ neighbors appearing in the Top-$Y$ returned; we report the \emph{recall loss} $1 - \mathrm{Recall}@X@Y$, with $X{=}Y{=}10$ as our primary metric. We also report the \emph{normalized reconstruction error} $\Ls_{\mathrm{MSE}} = \|\vx - \widehat{\vx}\|^2 / \|\vx\|^2$.

\textbf{Configuration.}
\venice uses a single configuration across all datasets and base codecs, with no per-dataset tuning: $\mH$ is estimated from $N = 10^4$ vectors, bit-widths are drawn from $\mathcal{B} = \{0, 1, 2, 4, 8\}$, $\theta$ is found with $60$ bisection steps, and every per-vector scalar is stored in $f = 16$ bits.
The value of $N$ lies within the plateau of the recall loss on all datasets, and doubling it brings no gain (Appendix~\ref{app:calib}).
At each rate, only three non-zero widths are admissible ($\{2, 4, 8\}$ for $R = 4$ and $\{1, 2, 4\}$ for $R \le 2$). Coordinates sharing a width form a tier encoded by a uniform instance of the base codec, so at most three tiers are active per vector (Appendix~\ref{app:storage-accounting}).
Finally, $f = 16$ matches the recall of 32-bit scalars at half the storage, provided the format keeps sufficient mantissa precision~\citep{lenhardt2026rslm}.

\textbf{Storage overhead and Pareto optimality.}
Reported rates $R \in \{1, 2, 4\}$ denote nominal code bits per dimension.
A standalone codec stores $\lceil dR/8 \rceil + m$ bytes per $d$-dimensional vector, where $m$ is its per-vector metadata.
Because \venice wraps an unmodified codec on each of $T \le 3$ active bit tiers and stores one $16$-bit active-coordinate norm, it adds $2 + (T - 1)m$ bytes per vector. We provide full details per each evaluated codec and dataset in Appendix \ref{app:storage-accounting}. Even for lower dimensional datasets, where fixed metadata weighs more, \venice remains strictly Pareto-optimal by a wide margin, see Figure \ref{fig:pareto-storage} in Appendix \ref{app:storage-accounting}.

\subsection{Experimental Results}
\label{sec:eval:results}

\begin{figure}
    \centering
    \includegraphics[width=0.90\linewidth]{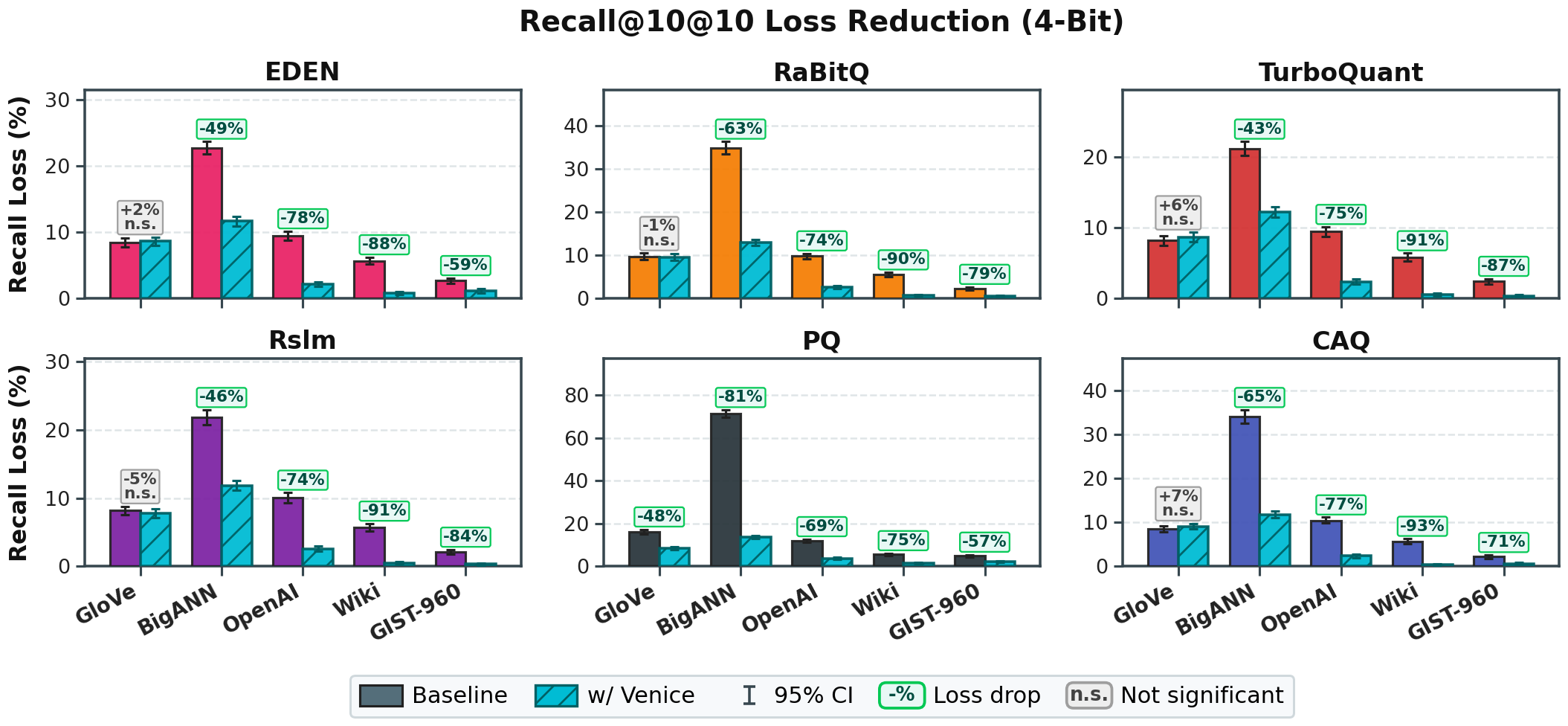}
    \vspace{5pt}
    \noindent\textcolor{gray!40}{\rule{0.75\linewidth}{0.4pt}}
    \vspace{5pt}
    \includegraphics[width=0.90\linewidth]{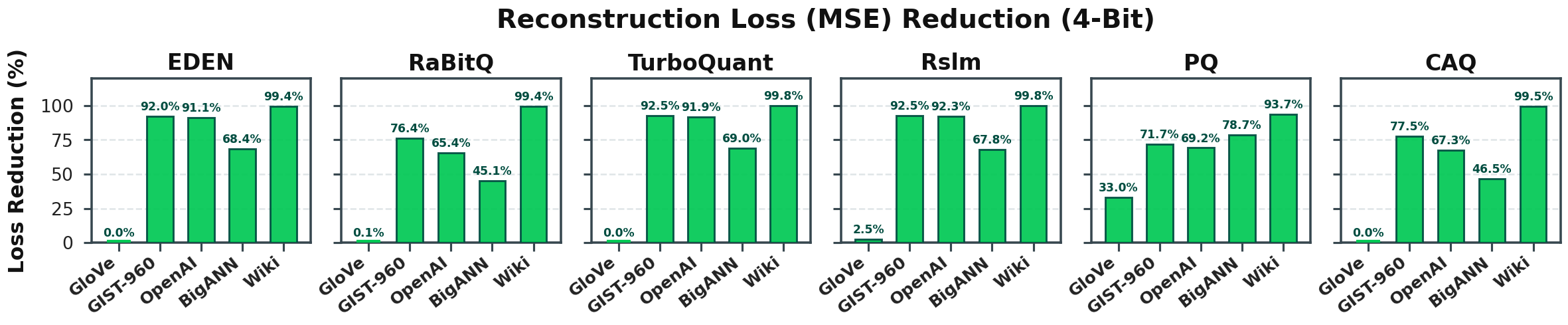}
    \caption{Recall loss ($1-\recat{10}{10}$, top) and reduction of the reconstruction error $\Ls_{\mathrm{MSE}}$ (bottom) at $4$ bits per dimension, with and without
\venice. Badges: relative loss drop; n.s.: not significant (95\% CI).}
    \label{fig:venice-res-4bit}
\end{figure}

\textbf{Wrapping base codecs.}
Figure~\ref{fig:venice-res-4bit} reports recall loss with and without \venice at $4$ bits per dimension. Our framework reduces the loss for every codec on every dataset except \glove, by $43$ to $93\%$. The pattern holds as the budget tightens: at $1$ bit \venice still removes more than $60\%$ of the loss on \openai and \wikifull for all six codecs which is significant as it makes these ultra low-bit rates suddenly useful in practice (\Appref{app:eval:recall10}; see also \Appref{app:eval:recall1} for \recat{1}{1} showing similar pattern). \bigann is the dataset with the highest recall loss, with $85\%$ of its variance in $64$ of its $128$ dimensions, and \venice removes $43$ to $81\%$ of the loss there. In contrast, wrapping \glove at $4$ bits provides no benefits for the majority of the codecs. The spectrum of \glove is nearly flat, so \venice even after water-filling keeps all dimensions to be $4$-bit and the difference is not significant, except on \pq, which benefits from the rotation and norm restoration. Reconstruction error $\Ls_{\mathrm{MSE}}$ improves as well, falling by $45.1$ to $99.8\%$ on all datasets except \glove.

\begin{figure}
    \centering
    \includegraphics[width=0.90\linewidth]{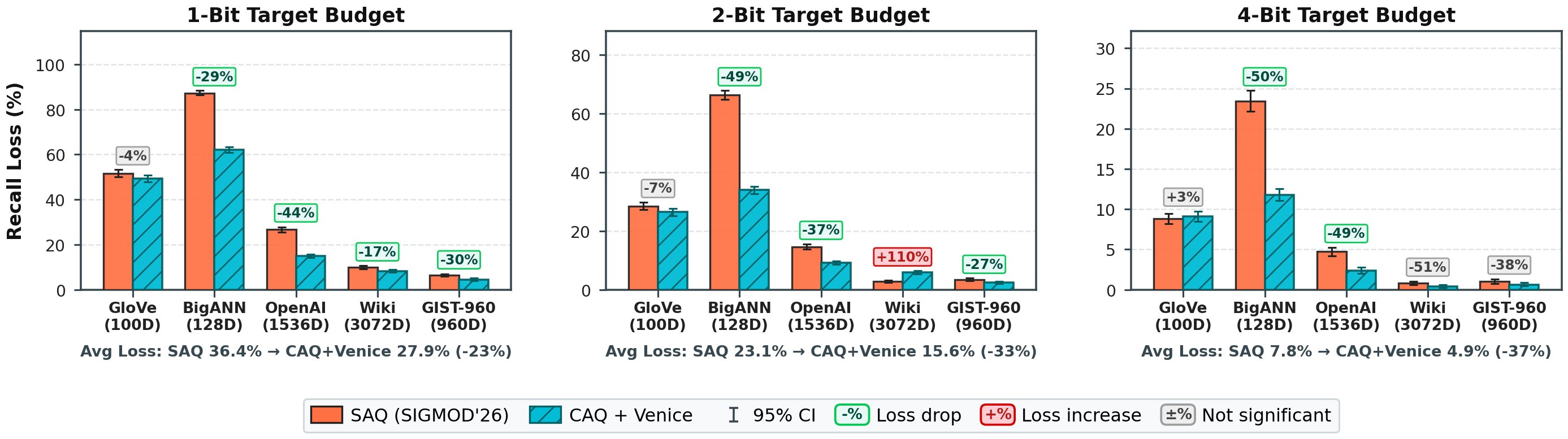}
    \caption{\recat{10}{10} loss of \saq{} and of \caq{} wrapped by \venice{}. Badges: relative  drop.}
    \label{fig:venice-vs-saq}
\end{figure}

\textbf{Comparison with \saq.}
\saq is \caq together with its segmentation and bit allocation (\Secref{sec:related_work}), so wrapping \caq with \venice keeps the base quantizer fixed and replaces the construction around it: bits follow the weights $\lambda_k\sigma_k^2$ rather than the variances $\sigma_k^2$ alone \citep[Eq.~17]{li2025saq}, bits are allocated per coordinate in closed form rather than per segment by dynamic programming~\citep{li2025saq}, and tier boundaries need not be aligned to multiples of $64$ dimensions. Figure~\ref{fig:venice-vs-saq} shows macro-averaged Recall loss improving by $23\%$, $33\%$ and $37\%$ at $1$, $2$ and $4$ bits in favor of \venice.  The margin is concentrated where \saq's segmentation is most constrained: its segments are multiples of $64$ dimensions, so \bigann ($d{=}128$) admits at most two of them and \venice reduces the recall loss by $50\%$ at $4$ bits. \venice is also ahead on \openai at all bit rates, while \saq is ahead only on \wikifull at $2$ bits, where its finer segmentation gives it more per-segment scale factors, and by $0.3$ points on \glove at $4$ bits. A pillar-by-pillar ablation of \saq and \venice on \caq, examining the differences between the two methods, is reported in \Appref{app:eval:ablation_saq}.

\textbf{Ablation.}
We remove one pillar at a time on \pq and \rabitq (\Appref{app:eval:ablation}), contrasting a learned codebook against a training-free codec with built-in rotation and norm scaling. First, the contribution of \emph{spectral decorrelation} and \emph{reverse water-filling} grow sharply as the budget tightens: at $1$~bit they contribute up to $16.3$ and $18.0$~points of \recat{10}{10} on \pq ($16.4$ and $17.1$ on \rabitq), versus $3.3$ and $3.0$~points at $4$~bits ($5.5$ and $4.3$ on \rabitq), while remaining statistically neutral at $4$~bits on the near-flat spectrum of \glove.
Second, \emph{sensitivity equalization} matters little on \rabitq, which already rotates its input (at most $1.7$~points), but yields up to $7.8$~points on \pq (\gist, $2$~bits) by balancing coordinates across subspaces.
Third, \emph{norm restoration} (\Secref{sec:venice:norm}) corrects centroid norm shrinkage on \pq across all datasets, whereas on norm-preserving \rabitq it is neutral when full-dimensional norms are retained (\glove across all bit-widths; \wiki and \gist at $4$~bits) and only activates when water-filling truncates $0$-bit tail dimensions.

\textbf{Query distribution shift and connection to ranking loss.}
Although Section~\ref{sec:formulation:retrieval-distortion} estimates $\mH = \mathbb{E}_{\vq}[\vq\vq^\top]$ from the document collection, our five benchmarks already exhibit pronounced query--document shift, including large mean misalignment ($\cos(\vmu_q, \vmu_x) = 0.16$ on \glove, $0.78$ on \wiki) and spectral shift ($19.0\%$ vs.\ $24.6\%$ energy in the top-$10$ document principal components on \openai).
Comparing real queries against a matched-distribution control of $500$ held-out documents $\vq \sim \mathcal{D}_x$ ($\mH_q = \mH_x$, self-matches removed) across all $90$ codec--dataset--rate settings shows nearly identical relative Recall@10@10 loss reductions ($54.3\%$ vs.\ $56.5\%$; Pearson $r = 0.992$, $\text{MAE} = 3.0$ points across the $15$ dataset--rate means; Appendix~\ref{app:query-shift}).
To connect equation~\ref{eq:expected-ip-loss} directly to top-$k$ recall, note that score perturbations $\langle \vq, \ve \rangle$ of RMS scale $\sqrt{\ve^\top \mH \ve}$ cause rank swaps only when they exceed the exact score gap between top candidates: normalizing score noise by the top-$1$-to-top-$20$ margin $\Delta_{1\text{--}20}$ yields a parameter-free noise-to-margin ratio $\eta$ that collapses all $360$ standalone and \venice runs across datasets, rates, and both query distributions onto a single monotonic curve (Figure~\ref{fig:query-shift}b).

\textbf{Computational cost and query latency.}
Offline calibration on $10^4$ vectors takes $4$--$6$\,s once, and pruning $0$-bit coordinates makes index encoding comparable to or up to $5.8\times$ faster than \caq/\saq on high-dimensional data.
At serving time, \venice fuses the projection onto the $m \le d$ active coordinates with the tier rotations $\{\mR_b\}$ into one cache-resident SIMD matrix-vector product of $\mathcal{O}(md)$ cost per query ($\le 2.5\%$ of exhaustive scan time at $N = 10^6$, and $10\%$--$40\%$ on $N = 10^4$ candidate lists).
Although several base codecs rotate queries in $\mathcal{O}(d \log d)$ via FWHT, \venice prunes $d - m$ dimensions and reaches target recall at roughly half the bit rate, yielding $1.2$--$2\times$ lower end-to-end latency at matched recall on high-dimensional embeddings ($d \ge 1536$ at $N = 10^6$); it is slower mainly at low $d$, where arbitrary tier lengths bypass $64$-dimension-aligned SIMD kernels in reference codecs (Appendix~\ref{app:latency}).

\section{Conclusion}
\label{sec:conclusion}

Most vector quantizers assume that coordinates are uncorrelated and equally important, yet real-world embeddings are strongly correlated and skewed across directions. We showed that a global randomized rotation alone does not fix this mismatch on anisotropic data: it redistributes coordinate correlations rather than removing them. Instead of designing a new quantizer, \venice fixes the data geometry around any existing one in closed form. It decorrelates coordinates in the eigenbasis of $\mH$, allocates more bits to directions that matter most for retrieval while pruning the rest, equalizes and locally rotates coordinates within each bit tier, and restores vector norms after decoding. Wrapping six training-free and learned codecs without modification, \venice cuts recall loss by up to $93\%$ and reconstruction error up to $99.8\%$ on anisotropic embeddings. This sharp drop in reconstruction error is particularly valuable for applications that rely on faithful vector recovery, opening the door to integrating \venice with IVF and graph indices, estimating $\mH$ from live query logs, and compressing LLM weights and KV caches.

\subsection*{AI use statement}
In this work, we used generative AI tools for the early reviewer feedback to check phrasing, mathematical content and references, including suggestions of related work to compare against. We also used them to assist in the writing of proofs, by checking derivations, pointing out errors and suggesting corrections. We have not used generative AI tools for creating new datasets. Additionally, we used generative AI tools to generate some of the evaluation and plotting code. We have reviewed all AI-assisted work by at least two authors and cross-checked the numbers from the independent evaluations. We take responsibility for the final content of this work, including text, claims or artifacts produced with the aid of generative AI.

\subsection*{Reproducibility statement}
All theoretical results are stated with their assumptions and proved in \Appref{app:formulation-proofs} and \Appref{app:venice-proofs}. \venice is described in detail in \Algref{alg:venice-framework}, and \Secref{sec:eval:setup} gives its single configuration, used unchanged across datasets and codecs, together with the evaluation protocol. \Appref{app:experimental-details} describes the five datasets and the six base codecs, while Appendices~\ref{app:distortion}--\ref{app:query-shift} detail the distortion-calibrated allocation, sample-size sensitivity, and matched-distribution control protocols. Hardware specifications, reference C++/AVX2 implementations, and timing protocols are documented in \Appref{app:latency}, and full supplementary results and \saq crossover ablations are reported in Appendices~\ref{app:eval} and \ref{app:eval:ablation_saq}. The results are reported in \Secref{sec:eval:results} and \Appref{app:eval}.


\bibliography{biblio}

@inproceedings{zandieh2026turboquant,
  title={Turboquant: Online vector quantization with near-optimal distortion rate},
  author={Zandieh, Amir and Daliri, Majid and Hadian, Majid and Mirrokni, Vahab},
  booktitle={International Conference on Learning Representations},
  volume={2026},
  pages={56418--56439},
  year={2026}
}

@article{gao2024rabitq,
  title={Rabitq: Quantizing high-dimensional vectors with a theoretical error bound for approximate nearest neighbor search},
  author={Gao, Jianyang and Long, Cheng},
  journal={Proceedings of the ACM on Management of Data},
  volume={2},
  number={3},
  pages={1--27},
  year={2024},
  publisher={ACM New York, NY, USA}
}

@article{gao2025erabitq,
  title={Practical and asymptotically optimal quantization of high-dimensional vectors in euclidean space for approximate nearest neighbor search},
  author={Gao, Jianyang and Gou, Yutong and Xu, Yuexuan and Yang, Yongyi and Long, Cheng and Wong, Raymond Chi-Wing},
  journal={Proceedings of the ACM on Management of Data},
  volume={3},
  number={3},
  pages={1--26},
  year={2025},
  publisher={ACM New York, NY, USA}
}

@inproceedings{vargaftik2022eden,
  title={EDEN: Communication-Efficient and Robust Distributed Mean Estimation for Federated Learning},
  author={Vargaftik, Shay and Ben-Basat, Ran and Portnoy, Amit and Mendelson, Gal and Ben-Itzhak, Yaniv},
  booktitle={International Conference on Machine Learning (ICML)},
  pages={21984--22014},
  year={2022},
  volume={162},
  series={Proceedings of Machine Learning Research},
  url={https://proceedings.mlr.press/v162/vargaftik22a/vargaftik22a.pdf}
}

@article{jegou2011pq,
  title={Product Quantization for Nearest Neighbor Search},
  author={Jegou, Herve and Douze, Matthijs and Schmid, Cordelia},
  volume={33},
  number={1},
  pages={117-128},
  year={2011},
  month=jan,
  issue_date={January 2011},
  publisher={IEEE Computer Society},
  journal={IEEE Trans. Pattern Anal. Mach. Intell.},
  address={USA},
  issn={0162-8828},
  doi={10.1109/TPAMI.2010.57}
}

@misc{lenhardt2026rslm,
  title={RSLM: Training-Free Vector Quantization for Approximate Nearest Neighbor Search}, 
  author={Rastislav Lenhardt and Teodora Dobos and Thomas Vecchiato and Jiri Isa and Igor Ginzburg},
  year={2026},
  eprint={2608.30384},
  archivePrefix={arXiv},
  primaryClass={cs.LG},
  url={https://arxiv.org/abs/2608.30384}
}

@article{shannon1959waterfilling,
  title={Coding theorems for a discrete source with a fidelity criterion},
  author={Shannon, Claude E and others},
  journal={IRE Nat. Conv. Rec},
  volume={4},
  number={142-163},
  pages={1},
  year={1959}
}

@article{johnson2019billionscalesimilarity,
  title={Billion-scale similarity search with GPUs},
  author={Johnson, Jeff and Douze, Matthijs and J{\'e}gou, Herv{\'e}},
  journal={IEEE transactions on big data},
  volume={7},
  number={3},
  pages={535--547},
  year={2019},
  publisher={IEEE}
}

@inproceedings{guo2020scann,
  title={Accelerating large-scale inference with anisotropic vector quantization},
  author={Guo, Ruiqi and Sun, Philip and Lindgren, Erik and Geng, Quan and Simcha, David and Chern, Felix and Kumar, Sanjiv},
  booktitle={International Conference on Machine Learning},
  pages={3887--3896},
  year={2020},
  organization={PMLR}
}

@misc{rudelson2013hansonwrightinequality,
  title={Hanson-Wright inequality and sub-gaussian concentration}, 
  author={Mark Rudelson and Roman Vershynin},
  year={2013},
  eprint={1306.2872},
  archivePrefix={arXiv},
  primaryClass={math.PR},
  url={https://arxiv.org/abs/1306.2872}
}

@book{cover1991informationtheory,
  title={Elements of information theory},
  author={Cover, Thomas M and Thomas, Joy A and Kieffer, John},
  volume={2},
  year={1991},
  publisher={wiley New York}
}

@book{gersho2012vectorquantization,
  title={Vector quantization and signal compression},
  author={Gersho, Allen and Gray, Robert M},
  year={2012},
  publisher={Springer Science \& Business Media}
}

@inproceedings{jegou2011bigann,
  author    = {Herv{\'{e}} J{e}gou and Romain Tavenard and Matthijs Douze and Laurent Amsaleg},
  title     = {Searching in One Billion Vectors: Re-evaluating the State of the Art},
  booktitle = {Proceedings of the IEEE Conference on Computer Vision and Pattern Recognition ({CVPR})},
  pages     = {1817--1824},
  year      = {2011}
}

@misc{neelakantan2022openai,
  title={Text and Code Embeddings by Contrastive Pre-Training}, 
  author={Arvind Neelakantan and Tao Xu and Raul Puri and Alec Radford and Jesse Michael Han and Jerry Tworek and Qiming Yuan and Nikolas Tezak and Jong Wook Kim and Chris Hallacy and Johannes Heidecke and Pranav Shyam and Boris Power and Tyna Eloundou Nekoul and Girish Sastry and Gretchen Krueger and David Schnurr and Felipe Petroski Such and Kenny Hsu and Madeleine Thompson and Tabarak Khan and Toki Sherbakov and Joanne Jang and Peter Welinder and Lilian Weng},
  year={2022},
  eprint={2201.10005},
  archivePrefix={arXiv},
  primaryClass={cs.CL},
  url={https://arxiv.org/abs/2201.10005}, 
}

@inproceedings{simhadri2022bigannbenchamrks,
  title={Results of the NeurIPS’21 challenge on billion-scale approximate nearest neighbor search},
  author={Simhadri, Harsha Vardhan and Williams, George and Aum{\"u}ller, Martin and Douze, Matthijs and Babenko, Artem and Baranchuk, Dmitry and Chen, Qi and Hosseini, Lucas and Krishnaswamny, Ravishankar and Srinivasa, Gopal and others},
  booktitle={NeurIPS 2021 Competitions and Demonstrations Track},
  pages={177--189},
  year={2022},
  organization={PMLR}
}

@misc{google2026geminiembedding,
  title={Gemini Embedding 2: A Native Multimodal Embedding Model from Gemini}, 
  author={{Gemini Team, Google}},
  year={2026},
  eprint={2605.27295},
  archivePrefix={arXiv},
  primaryClass={cs.CV},
  url={https://arxiv.org/abs/2605.27295}, 
}

@misc{wikipedia2026corpus,
  author={{Wikimedia Foundation}},
  title={Wikimedia Downloads: Wikipedia Database Dumps},
  year={2026},
  howpublished={\url{https://dumps.wikimedia.org/}},
  note={English Wikipedia snapshot; accessed June 2026}
}

@inproceedings{pennington2014glove,
  title = "{G}lo{V}e: Global Vectors for Word Representation",
  author = "Pennington, Jeffrey  and Socher, Richard  and Manning, Christopher",
  editor = "Moschitti, Alessandro and Pang, Bo  and Daelemans, Walter",
  booktitle = "Proceedings of the 2014 Conference on Empirical Methods in Natural Language Processing ({EMNLP})",
  month = oct,
  year = "2014",
  address = "Doha, Qatar",
  publisher = "Association for Computational Linguistics",
  url = "https://aclanthology.org/D14-1162/",
  doi = "10.3115/v1/D14-1162",
  pages = "1532--1543"
}

@article{ann2026blockquant,
  title={Block-Sphere Vector Quantization},
  author={Ann, Heesang and Lee, Joongkyu and Oh, Min-hwan},
  journal={arXiv preprint arXiv:2605.19972},
  year={2026}
}

@article{ge2013opq,
  title={Optimized product quantization},
  author={Ge, Tiezheng and He, Kaiming and Ke, Qifa and Sun, Jian},
  journal={IEEE transactions on pattern analysis and machine intelligence},
  volume={36},
  number={4},
  pages={744--755},
  year={2013},
  publisher={IEEE}
}

@inproceedings{babenko2014aq,
  title={Additive quantization for extreme vector compression},
  author={Babenko, Artem and Lempitsky, Victor},
  booktitle={Proceedings of the IEEE Conference on Computer Vision and Pattern Recognition},
  pages={931--938},
  year={2014}
}

@article{li2025saq,
  author = {Li, Hui and Deng, Shiyuan and Yan, Xiao and Zhi, Xiangyu and Cheng, James},
  title = {SAQ: Pushing the Limits of Vector Quantization through Code Adjustment and Dimension Segmentation},
  journal={Proceedings of the ACM on Management of Data},
  year = {2025},
  issue_date = {December 2025},
  publisher = {Association for Computing Machinery},
  address = {New York, NY, USA},
  volume = {3},
  number = {6},
  url = {https://doi.org/10.1145/3769824},
  doi = {10.1145/3769824},
  month = dec,
  articleno = {359},
  numpages = {25}
}

@misc{aguerrebere2024lvq,
  title={Locally-Adaptive Quantization for Streaming Vector Search}, 
  author={Cecilia Aguerrebere and Mark Hildebrand and Ishwar Singh Bhati and Theodore Willke and Mariano Tepper},
  year={2024},
  eprint={2402.02044},
  archivePrefix={arXiv},
  primaryClass={cs.LG},
  url={https://arxiv.org/abs/2402.02044}, 
}

@inproceedings{paparrizos2022vaq,
  title={Fast adaptive similarity search through variance-aware quantization},
  author={Paparrizos, John and Edian, Ikraduya and Liu, Chunwei and Elmore, Aaron J and Franklin, Michael J},
  booktitle={2022 IEEE 38th International Conference on Data Engineering (ICDE)},
  pages={2969--2983},
  year={2022},
  organization={IEEE}
}

@article{guo2016apq,
  title={Adaptive bit allocation product quantization},
  author={Guo, Qin-Zhen and Zeng, Zhi and Zhang, Shuwu and Zhang, Guixuan and Zhang, Yuan},
  journal={Neurocomputing},
  volume={171},
  pages={866--877},
  year={2016},
  publisher={Elsevier}
}

@article{wang2021survey,
  title={A comprehensive survey and experimental comparison of graph-based approximate nearest neighbor search},
  author={Wang, Mengzhao and Xu, Xiaoliang and Yue, Qiang and Wang, Yuxiang},
  journal={arXiv preprint arXiv:2101.12631},
  year={2021}
}

@article{malkov2018hnsw,
  title={Efficient and robust approximate nearest neighbor search using hierarchical navigable small world graphs},
  author={Malkov, Yu A and Yashunin, Dmitry A},
  journal={IEEE transactions on pattern analysis and machine intelligence},
  volume={42},
  number={4},
  pages={824--836},
  year={2018},
  publisher={IEEE}
}

@article{chee2023quip,
  title={Quip: 2-bit quantization of large language models with guarantees},
  author={Chee, Jerry and Cai, Yaohui and Kuleshov, Volodymyr and De Sa, Christopher M},
  journal={Advances in neural information processing systems},
  volume={36},
  pages={4396--4429},
  year={2023}
}

@article{ashkboos2024quarot,
  title={Quarot: Outlier-free 4-bit inference in rotated llms},
  author={Ashkboos, Saleh and Mohtashami, Amirkeivan and Croci, Maximilian L and Li, Bo and Cameron, Pashmina and Jaggi, Martin and Alistarh, Dan and Hoefler, Torsten and Hensman, James},
  journal={Advances in Neural Information Processing Systems},
  volume={37},
  pages={100213--100240},
  year={2024}
}

@article{gao2019representationdegeneration,
  title={Representation degeneration problem in training natural language generation models},
  author={Gao, Jun and He, Di and Tan, Xu and Qin, Tao and Wang, Liwei and Liu, Tie-Yan},
  journal={arXiv preprint arXiv:1907.12009},
  year={2019}
}

@article{mu2017allbutthetop,
  title={All-but-the-top: Simple and effective postprocessing for word representations},
  author={Mu, Jiaqi and Bhat, Suma and Viswanath, Pramod},
  journal={arXiv preprint arXiv:1702.01417},
  year={2017}
}

@inproceedings{guo2016quantizationfastmips,
  title={Quantization based fast inner product search},
  author={Guo, Ruiqi and Kumar, Sanjiv and Choromanski, Krzysztof and Simcha, David},
  booktitle={Artificial intelligence and statistics},
  pages={482--490},
  year={2016},
  organization={PMLR}
}

@article{lloyd1982leastsquaresquantization,
  title={Least squares quantization in PCM},
  author={Lloyd, Stuart},
  journal={IEEE transactions on information theory},
  volume={28},
  number={2},
  pages={129--137},
  year={1982},
  publisher={IEEE}
}

@article{goyal2001theoreticaltransformcoding,
  title={Theoretical foundations of transform coding},
  author={Goyal, Vivek K},
  journal={IEEE Signal processing magazine},
  volume={18},
  number={5},
  pages={9--21},
  year={2001},
  publisher={IEEE}
}

@inproceedings{ailon2006rht,
  title={Approximate nearest neighbors and the fast Johnson-Lindenstrauss transform},
  author={Ailon, Nir and Chazelle, Bernard},
  booktitle={Proceedings of the thirty-eighth annual ACM symposium on Theory of computing},
  pages={557--563},
  year={2006}
}

@article{shoham1988efficientbitallocation,
  title={Efficient bit allocation for an arbitrary set of quantizers (speech coding)},
  author={Shoham, Yair and Gersho, Allen},
  journal={IEEE Transactions on Acoustics, Speech, and Signal Processing},
  volume={36},
  number={9},
  pages={1445--1453},
  year={1988},
  publisher={IEEE}
}
\bibliographystyle{biblio}

\clearpage

\appendix
\section{Proofs for \Secref{sec:formulation}}
\label{app:formulation-proofs}

\subsection{Transform Coding Gain}
\label{app:proof-transform-gain}

\begin{proposition}[Proposition~\ref{prop:transform-coding-gain} restated]
Let $w_1,\dots,w_d > 0$ and $R > 0$, let
$D(\vb) = \sum_{j=1}^{d} w_j 2^{-2b_j}$, and consider
\begin{equation}
\label{eq:app:tcg-problem}
\min_{\vb \in \sR^d} D(\vb)
\qquad \text{subject to} \qquad
b_j \ge 0 \;\;\forall j ,
\qquad \tfrac{1}{d}\textstyle\sum_{j=1}^{d} b_j = R .
\end{equation}
Write $\mathrm{AM}(\vw) = \tfrac{1}{d}\sum_j w_j$ and
$\mathrm{GM}(\vw) = \big(\prod_j w_j\big)^{1/d}$. If
$R \ge \max_j \tfrac{1}{2}\log_2\big(\mathrm{GM}(\vw)/w_j\big)$, then
\eqref{eq:app:tcg-problem} is solved uniquely by
$b_j^\star = R + \tfrac{1}{2}\log_2\big(w_j/\mathrm{GM}(\vw)\big)$ and
\begin{equation}
\label{eq:app:am-gm-gain}
\frac{D(\text{uniform})}{\min_{\vb} D(\vb)}
= \frac{\mathrm{AM}(\vw)}{\mathrm{GM}(\vw)} \ \ge\ 1 ,
\end{equation}
with equality if and only if $w_1 = \dots = w_d$.
\end{proposition}

\begin{proof}
\emph{Step 1 (relaxation and its unique solution).} Drop the constraints
$b_j \ge 0$ and consider
\begin{equation}
\label{eq:app:tcg-relaxed}
\min_{\vb \in \sR^d} D(\vb)
\qquad \text{subject to} \qquad
\textstyle\sum_{j} b_j = Rd .
\end{equation}
Each map $b \mapsto w_j 2^{-2b}$ has second derivative
$4(\ln 2)^2 w_j 2^{-2b} > 0$, so $D$ is strictly convex on $\sR^d$; the feasible
set of \eqref{eq:app:tcg-relaxed} is a nonempty affine subspace. A strictly
convex differentiable function admits at most one minimizer on a convex set, and
$D$ is coercive along the subspace,\footnote{If $\|\vb\| \to \infty$ with
$\sum_j b_j = Rd$, some $b_j \to -\infty$, hence $D(\vb) \to +\infty$.}
so the minimizer exists and is unique and is characterized by stationarity of
$L(\vb,\mu) = D(\vb) + \mu\big(\sum_j b_j - Rd\big)$:
\begin{equation}
\label{eq:app:tcg-stationarity}
\frac{\partial L}{\partial b_j}
= -2\ln 2\; w_j 2^{-2 b_j} + \mu = 0
\qquad \Longrightarrow \qquad
w_j 2^{-2b_j} = \theta \triangleq \frac{\mu}{2\ln 2}
\quad \forall j ,
\end{equation}
so at the optimum every coordinate carries the \emph{same} distortion $\theta$.
Note $\theta > 0$, since $w_j 2^{-2b_j} > 0$.

\emph{Step 2 (value of $\theta$).} From \eqref{eq:app:tcg-stationarity},
$b_j = \tfrac{1}{2}\log_2 (w_j/\theta)$. Imposing the budget,
\begin{equation}
\sum_{j=1}^{d} \tfrac{1}{2}\log_2 \frac{w_j}{\theta} = Rd
\;\Longleftrightarrow\;
\tfrac{1}{2}\Big( \sum_j \log_2 w_j - d\log_2\theta \Big) = Rd
\;\Longleftrightarrow\;
\log_2 \theta = \frac{1}{d}\sum_j \log_2 w_j - 2R ,
\end{equation}
that is $\theta = \mathrm{GM}(\vw)\, 2^{-2R}$, and therefore
\begin{equation}
\label{eq:app:tcg-bstar}
b_j^\star
= \tfrac{1}{2}\log_2 \frac{w_j}{\mathrm{GM}(\vw)2^{-2R}}
= R + \tfrac{1}{2}\log_2 \frac{w_j}{\mathrm{GM}(\vw)} ,
\qquad
D(\vb^\star) = \sum_{j=1}^{d}\theta = d\,\mathrm{GM}(\vw)\,2^{-2R} .
\end{equation}

\emph{Step 3 (the hypothesis makes the relaxation tight).} We have
$b^\star_j \ge 0$ for all $j$ if and only if
$R \ge \tfrac{1}{2}\log_2\big(\mathrm{GM}(\vw)/w_j\big)$ for all $j$, i.e.\ if and
only if $R \ge \max_j \tfrac{1}{2}\log_2\big(\mathrm{GM}(\vw)/w_j\big)$, which is
the hypothesis. Hence $\vb^\star$ is feasible for \eqref{eq:app:tcg-problem}.
Since the feasible set of \eqref{eq:app:tcg-problem} is contained in that of
\eqref{eq:app:tcg-relaxed}, a feasible point attaining the relaxed minimum
attains the constrained one as well, and uniqueness is inherited from Step~1.

\emph{Step 4 (uniform allocation).} The point $b_j \equiv R$ is feasible for
\eqref{eq:app:tcg-problem}, since $R > 0$ and $\tfrac{1}{d}\sum_j R = R$, and
\begin{equation}
D(\text{uniform}) = \sum_{j=1}^{d} w_j 2^{-2R} = d\,\mathrm{AM}(\vw)\,2^{-2R} .
\end{equation}

\emph{Step 5 (ratio).} Dividing by \eqref{eq:app:tcg-bstar},
\begin{equation}
\frac{D(\text{uniform})}{D(\vb^\star)}
= \frac{d\,\mathrm{AM}(\vw)\,2^{-2R}}{d\,\mathrm{GM}(\vw)\,2^{-2R}}
= \frac{\mathrm{AM}(\vw)}{\mathrm{GM}(\vw)} .
\end{equation}
Finally, $\log$ is strictly concave on $(0,\infty)$, so Jensen's inequality gives
$\tfrac{1}{d}\sum_j \log w_j \le \log\big(\tfrac{1}{d}\sum_j w_j\big)$, i.e.\
$\log \mathrm{GM}(\vw) \le \log \mathrm{AM}(\vw)$, with equality if and only if
$w_1 = \dots = w_d$. Exponentiating yields \eqref{eq:app:am-gm-gain}.
\end{proof}

\begin{remark}
\label{rem:app:tcg-hypothesis}
The hypothesis on $R$ states exactly that no coordinate is pruned at the
optimum. When it fails, the constrained minimum exceeds the relaxed one, so
\begin{equation}
\frac{D(\text{uniform})}{\min_{\vb} D(\vb)} \;\le\; \frac{\mathrm{AM}(\vw)}{\mathrm{GM}(\vw)} ,
\end{equation}
and \eqref{eq:app:am-gm-gain} becomes an upper bound on the attainable gain. The
pruning regime is the one treated by \Propref{prop:reverse-waterfilling}, whose
water level $\theta$ is the same quantity as in
\eqref{eq:app:tcg-stationarity}.
\end{remark}

\subsection{Randomized Rotations}
\label{app:rotation-proofs}

\paragraph{Setup and conventions.}
Throughout this subsection $\mH \in \sR^{d\times d}$ is symmetric positive
semi-definite with eigenvalues $\lambda_1 \ge \dots \ge \lambda_d \ge 0$;
$\mW$ is the normalized Walsh--Hadamard matrix, so that $\mW\mW^\top = \mI_d$
and $|W_{ij}| = d^{-1/2}$ for all $i,j$;
$\mD = \mathrm{diag}(\varepsilon_1,\dots,\varepsilon_d)$ has i.i.d.\ Rademacher
entries, $\sP[\varepsilon_j = \pm 1] = 1/2$;
$\mR = \mW\mD$, which is orthogonal for every realization of $\mD$; and
$\widetilde{\mH} = \mR\mH\mR^\top = \mW\mD\mH\mD\mW^\top$. All expectations are
over $\mD$. We use repeatedly
\begin{equation}
\label{eq:app:moments}
\E[\varepsilon_j] = 0, \qquad
\varepsilon_j^2 = 1 \;\; \text{a.s.}, \qquad
\E\Big[\prod_{j \in J} \varepsilon_j\Big] = 0
\end{equation}
whenever some index of the multiset $J$ has odd multiplicity.

\begin{lemma}[Spectral ratios]
\label{lem:app:spectral-ratios}
Let $\mH \ne \mzero$ be symmetric positive semi-definite and set
$r(\mH) = (\Tr\mH)^2/\|\mH\|_F^2$ and $\rho(\mH) = \Tr\mH/\|\mH\|_2$. Then
\begin{equation}
1 \le r(\mH) \le d ,
\qquad
1 \le \rho(\mH) \le d ,
\end{equation}
and either upper bound is attained if and only if
$\lambda_1 = \dots = \lambda_d$, either lower bound if and only if
$\mathrm{rank}(\mH) = 1$.
\end{lemma}

\begin{proof}
Write $\Tr\mH = \sum_i \lambda_i$, $\|\mH\|_F^2 = \sum_i \lambda_i^2$ and
$\|\mH\|_2 = \lambda_1$, all with $\lambda_i \ge 0$.

\emph{Upper bounds.} Cauchy--Schwarz applied to
$(\lambda_1,\dots,\lambda_d)$ and $(1,\dots,1)$ gives
$\big(\sum_i \lambda_i\big)^2 \le d \sum_i \lambda_i^2$, i.e.\ $r(\mH) \le d$,
with equality if and only if the two vectors are proportional, i.e.\ all
$\lambda_i$ are equal. Similarly $\sum_i \lambda_i \le d\lambda_1$ gives
$\rho(\mH) \le d$, with equality if and only if $\lambda_i = \lambda_1$ for all
$i$.

\emph{Lower bounds.} Since $\lambda_i \ge 0$,
$\big(\sum_i\lambda_i\big)^2 = \sum_i \lambda_i^2 + \sum_{i \ne j}\lambda_i\lambda_j
\ge \sum_i\lambda_i^2$, so $r(\mH) \ge 1$, with equality if and only if
$\lambda_i\lambda_j = 0$ for all $i \ne j$, i.e.\ at most one eigenvalue is
nonzero. Likewise $\sum_i \lambda_i \ge \lambda_1$ gives $\rho(\mH) \ge 1$, with
equality if and only if $\lambda_i = 0$ for $i \ge 2$.
\end{proof}

\begin{theorem}[Diagonal equalization; Theorem~\ref{thm:rht-variance} restated]
For every $i \in \{1,\dots,d\}$,
\begin{equation}
\label{eq:app:rht-mean-var}
\E_\mD\big[\widetilde{H}_{ii}\big] = \frac{\Tr \mH}{d} ,
\qquad
\Var_\mD\big(\widetilde{H}_{ii}\big) = \frac{2\,\mathrm{od}(\mH)}{d^2} .
\end{equation}
\end{theorem}

\begin{proof}
Fix $i$. Expanding the matrix product,
\begin{equation}
\label{eq:app:Htilde-ii}
\widetilde{H}_{ii}
= \big( \mW\mD\mH\mD\mW^\top \big)_{ii}
= \sum_{j=1}^{d}\sum_{k=1}^{d} W_{ij}\,\varepsilon_j\, H_{jk}\, \varepsilon_k\, W_{ik} .
\end{equation}
Split the double sum into its diagonal and off-diagonal parts,
\begin{equation}
\widetilde{H}_{ii}
= \underbrace{\sum_{j=1}^{d} W_{ij}^2 \varepsilon_j^2 H_{jj}}_{\textstyle =: M_i}
\;+\;
\underbrace{\sum_{j \ne k} W_{ij}W_{ik} H_{jk}\, \varepsilon_j\varepsilon_k}_{\textstyle =: T_i} .
\end{equation}

\emph{Deterministic part.} Since $\varepsilon_j^2 = 1$ a.s.\ and
$W_{ij}^2 = 1/d$,
\begin{equation}
M_i = \frac{1}{d}\sum_{j=1}^{d} H_{jj} = \frac{\Tr\mH}{d}
\qquad \text{almost surely.}
\end{equation}

\emph{Mean.} For $j \ne k$ the product $\varepsilon_j\varepsilon_k$ has two
indices of multiplicity one, so $\E[\varepsilon_j\varepsilon_k] = 0$ by
\eqref{eq:app:moments}; hence $\E[T_i] = 0$ and
$\E[\widetilde{H}_{ii}] = M_i = \Tr\mH/d$, the first claim.

\emph{Variance.} Since $\Var(\widetilde{H}_{ii}) = \Var(T_i) = \E[T_i^2]$,
\begin{equation}
\E\big[T_i^2\big]
= \sum_{j \ne k}\;\sum_{p \ne q}
  W_{ij}W_{ik}W_{ip}W_{iq}\, H_{jk} H_{pq}\;
  \E\big[\varepsilon_j\varepsilon_k\varepsilon_p\varepsilon_q\big] .
\end{equation}
By \eqref{eq:app:moments} the expectation vanishes unless every index occurs an
even number of times; with $j \ne k$ and $p \ne q$ this happens exactly for
$(p,q) = (j,k)$ and $(p,q) = (k,j)$, in which case the expectation equals $1$.
Both surviving terms contribute $W_{ij}^2W_{ik}^2 H_{jk}^2$, using $H_{jk} = H_{kj}$,
so
\begin{equation}
\E\big[T_i^2\big]
= 2\sum_{j \ne k} W_{ij}^2 W_{ik}^2 H_{jk}^2
= 2 \sum_{j \ne k} \frac{1}{d}\cdot\frac{1}{d}\, H_{jk}^2
= \frac{2}{d^2}\sum_{j \ne k} H_{jk}^2
= \frac{2\,\mathrm{od}(\mH)}{d^2} . \qedhere
\end{equation}
\end{proof}

\begin{remark}
\label{rem:app:flatness-only}
The proof uses only $|W_{ij}| = d^{-1/2}$; orthogonality of $\mW$ is never
invoked. The conclusion therefore holds for any flat-entry matrix, which is why
\eqref{eq:app:rht-mean-var} is a property of the \emph{randomization}, not of
the Hadamard structure. In particular $\Var(\widetilde{H}_{ii}) = 0$ if and only
if $\mathrm{od}(\mH) = 0$: the diagonal is equalized deterministically exactly
when there is nothing off the diagonal to begin with.
\end{remark}

\begin{corollary}[Off-diagonal retention; Corollary~\ref{cor:od-retention} restated]
With $r(\mH) = (\Tr\mH)^2/\|\mH\|_F^2$,
\begin{equation}
\label{eq:app:od-retention}
\frac{\E_\mD\big[\mathrm{od}(\widetilde{\mH})\big]}{\|\mH\|_F^2}
= 1 - \frac{r(\mH)}{d} - \frac{2\,\mathrm{od}(\mH)}{d\,\|\mH\|_F^2}
\;\ge\; 1 - \frac{r(\mH)+2}{d} .
\end{equation}
\end{corollary}

\begin{proof}
Since $\mR$ is orthogonal, $\|\widetilde{\mH}\|_F^2 = \|\mR\mH\mR^\top\|_F^2
= \|\mH\|_F^2$ for every realization of $\mD$. By the definition of
$\mathrm{od}(\cdot)$,
\begin{equation}
\mathrm{od}\big(\widetilde{\mH}\big)
= \|\widetilde{\mH}\|_F^2 - \sum_{i=1}^{d} \widetilde{H}_{ii}^2
= \|\mH\|_F^2 - \sum_{i=1}^{d} \widetilde{H}_{ii}^2 .
\end{equation}
Taking expectations and using
$\E[X^2] = (\E[X])^2 + \Var(X)$ together with
Theorem~\ref{thm:rht-variance},
\begin{equation}
\E\Big[ \sum_{i=1}^{d} \widetilde{H}_{ii}^2 \Big]
= \sum_{i=1}^{d} \left[ \Big(\frac{\Tr\mH}{d}\Big)^{\!2}
                        + \frac{2\,\mathrm{od}(\mH)}{d^2} \right]
= \frac{(\Tr\mH)^2}{d} + \frac{2\,\mathrm{od}(\mH)}{d} .
\end{equation}
Therefore
\begin{equation}
\E\big[\mathrm{od}(\widetilde{\mH})\big]
= \|\mH\|_F^2 - \frac{(\Tr\mH)^2}{d} - \frac{2\,\mathrm{od}(\mH)}{d} ,
\end{equation}
and dividing by $\|\mH\|_F^2 > 0$ gives the equality in
\eqref{eq:app:od-retention}. For the inequality, note
$\mathrm{od}(\mH) = \|\mH\|_F^2 - \sum_j H_{jj}^2 \le \|\mH\|_F^2$, so
$2\,\mathrm{od}(\mH)/(d\|\mH\|_F^2) \le 2/d$.
\end{proof}

\begin{lemma}[Hanson--Wright inequality; \citealp{rudelson2013hansonwrightinequality}]
\label{lem:app:hanson-wright}
Let $\veps = (\varepsilon_1,\dots,\varepsilon_d)$ have independent, mean-zero,
sub-Gaussian entries with $\max_j \|\varepsilon_j\|_{\psi_2} \le K$, and let
$\mA \in \sR^{d\times d}$. There is an absolute constant $c_0 > 0$ such that,
for every $t \ge 0$,
\begin{equation}
\label{eq:app:hanson-wright}
\sP\Big( \big| \veps^\top \mA \veps - \E[\veps^\top\mA\veps] \big| > t \Big)
\;\le\; 2\exp\!\left( -c_0 \min\!\left\{
  \frac{t^2}{K^4 \|\mA\|_F^2},\;
  \frac{t}{K^2 \|\mA\|_2} \right\} \right) .
\end{equation}
\end{lemma}

\begin{theorem}[Concentration; Theorem~\ref{thm:rht-concentration} restated]
Let $\rho(\mH) = \Tr\mH/\|\mH\|_2$. There is an absolute constant $c>0$ such
that, for every $\epsilon \in (0,1)$,
\begin{equation}
\label{eq:app:rht-concentration}
\sP_\mD\Big( \max_{i \le d} \big| \widetilde{H}_{ii} - \Tr(\mH)/d \big|
> \epsilon\, \Tr(\mH)/d \Big)
\;\le\; 2d \exp\!\big( -c \min\{ \epsilon^2 r(\mH),\; \epsilon\, \rho(\mH) \} \big) .
\end{equation}
\end{theorem}

\begin{proof}
Fix $i$. Since $|W_{ij}| = d^{-1/2}$, write $W_{ij} = d^{-1/2}\sigma_{ij}$ with
$\sigma_{ij} \in \{-1,+1\}$ and set
$\mS_i \triangleq \mathrm{diag}(\sigma_{i1},\dots,\sigma_{id})$, which satisfies
$\mS_i^\top = \mS_i$ and $\mS_i^2 = \mI_d$, hence is orthogonal. From
\eqref{eq:app:Htilde-ii},
\begin{equation}
\widetilde{H}_{ii}
= \sum_{j,k} W_{ij}W_{ik} H_{jk}\,\varepsilon_j\varepsilon_k
= \veps^\top \mA^{(i)} \veps ,
\qquad
\mA^{(i)} \triangleq \frac{1}{d}\, \mS_i \mH \mS_i ,
\end{equation}
because $\big(\mS_i\mH\mS_i\big)_{jk} = \sigma_{ij}H_{jk}\sigma_{ik}$.

\emph{Norms of $\mA^{(i)}$.} Since $\mS_i$ is orthogonal, conjugation by it
preserves both the Frobenius and the spectral norm, so
\begin{equation}
\big\|\mA^{(i)}\big\|_F = \frac{\|\mH\|_F}{d} ,
\qquad
\big\|\mA^{(i)}\big\|_2 = \frac{\|\mH\|_2}{d} .
\end{equation}

\emph{Mean.} For Rademacher entries $\E[\varepsilon_j\varepsilon_k]=\delta_{jk}$,
so $\E[\veps^\top\mA^{(i)}\veps] = \Tr\mA^{(i)}
= \tfrac{1}{d}\Tr(\mS_i\mH\mS_i) = \tfrac{1}{d}\Tr(\mH)$ by cyclicity of the
trace and $\mS_i^2 = \mI_d$; this agrees with
Theorem~\ref{thm:rht-variance}.

\emph{Tail bound.} Rademacher variables are sub-Gaussian with
$\|\varepsilon_j\|_{\psi_2} = K_0$ an absolute constant. Apply
\Lemref{lem:app:hanson-wright} with $t = \epsilon\,\Tr(\mH)/d \ge 0$:
\begin{equation}
\frac{t^2}{K_0^4\|\mA^{(i)}\|_F^2}
= \frac{\epsilon^2 (\Tr\mH)^2/d^2}{K_0^4\|\mH\|_F^2/d^2}
= \frac{\epsilon^2\, r(\mH)}{K_0^4} ,
\qquad
\frac{t}{K_0^2\|\mA^{(i)}\|_2}
= \frac{\epsilon\,\Tr(\mH)/d}{K_0^2\|\mH\|_2/d}
= \frac{\epsilon\, \rho(\mH)}{K_0^2} ,
\end{equation}
so that, with $c \triangleq c_0\min\{K_0^{-4}, K_0^{-2}\}$,
\begin{equation}
\sP\Big( \big|\widetilde{H}_{ii} - \Tr(\mH)/d\big| > \epsilon\,\Tr(\mH)/d \Big)
\le 2\exp\!\big( -c \min\{\epsilon^2 r(\mH),\, \epsilon\,\rho(\mH)\} \big) .
\end{equation}

\emph{Union bound.} The event in \eqref{eq:app:rht-concentration} is the union
over $i = 1,\dots,d$ of the events just bounded, and the bound is uniform in
$i$; summing gives the factor $d$.
\end{proof}

\begin{remark}[The benign case]
\label{rem:app:benign-rotation}
A vanishing \eqref{eq:app:rht-mean-var} is not sufficient for a rotation to be
harmless: if $\mH$ is diagonal and not a multiple of the identity then
$\mathrm{od}(\mH) = 0$ and $\widetilde{H}_{ii} = \Tr(\mH)/d$ deterministically,
yet $\mR\mH\mR^\top$ is no longer diagonal and carries off-diagonal energy
$\|\mH\|_F^2\big(1 - r(\mH)/d\big)$ created by the rotation. What is harmless is
an isotropic block: if $\mH$ restricted to a block equals $\lambda\mI_n$, then
$\mO(\lambda\mI_n)\mO^\top = \lambda\,\mO\mO^\top = \lambda\mI_n$ for every
orthogonal $\mO \in \sR^{n\times n}$, so the block is invariant and $\Ls$ is
unchanged. This is the hypothesis exploited in
\Secref{sec:venice:equalization} and formalized in
\Propref{prop:tier-isometry}.
\end{remark}

\begin{remark}[Reading the two thresholds]
\label{rem:app:thresholds}
The right-hand side of \eqref{eq:app:rht-concentration} is below $1$ only if
$c\min\{\epsilon^2 r(\mH), \epsilon\rho(\mH)\} > \log(2d)$, i.e.\ only if
\begin{equation}
r(\mH) > \frac{\log (2d)}{c\,\epsilon^{2}}
\qquad \text{and} \qquad
\rho(\mH) > \frac{\log (2d)}{c\,\epsilon} .
\end{equation}
By \Lemref{lem:app:spectral-ratios} both quantities are at most $d$ and reach
$d$ only for a flat spectrum, so for any fixed accuracy $\epsilon$ the guarantee
degrades as the spectrum becomes anisotropic, and is void when
$r(\mH) = O(1)$---the sharply decaying spectra of
\Secref{sec:formulation:retrieval-distortion}.
\end{remark}

\clearpage

\section{Proofs for \Secref{sec:venice}}
\label{app:venice-proofs}

\subsection{Reverse Water-Filling}
\label{app:proof-waterfilling}

\begin{proposition}[Proposition~\ref{prop:reverse-waterfilling} restated]
Let $w_1,\dots,w_d > 0$ and $R > 0$, and let
$D(\vb) = \sum_{k=1}^{d} w_k 2^{-2b_k}$. The problem
\begin{equation}
\label{eq:app:wf-problem}
\min_{\vb \in \sR^d} D(\vb)
\qquad\text{subject to}\qquad
b_k \ge 0 \;\;\forall k ,
\qquad \tfrac{1}{d}\textstyle\sum_{k} b_k = R ,
\end{equation}
has a unique minimizer
\begin{equation}
\label{eq:app:wf-solution}
b^\star_k = \Big( \tfrac{1}{2}\log_2 \frac{w_k}{\theta} \Big)_{\!+} ,
\qquad
D(\vb^\star) = \sum_{k=1}^{d} \min(\theta, w_k) ,
\end{equation}
where $\theta > 0$ is the unique level at which $\sum_k b^\star_k = Rd$.
\end{proposition}

\begin{proof}
\emph{Step 1 (existence and uniqueness).} The feasible set
$\gF = \{\vb \in \sR^d : b_k \ge 0, \sum_k b_k = Rd\}$ is a scaled simplex:
nonempty (it contains $b_k \equiv R$), convex, and compact. Each summand
$b \mapsto w_k 2^{-2b}$ has second derivative
$4(\ln 2)^2 w_k 2^{-2b} > 0$, so $D$ is continuous and strictly convex on
$\sR^d$. A strictly convex continuous function on a nonempty compact convex set
attains its minimum at exactly one point.

\emph{Step 2 (KKT conditions are necessary and sufficient).} $D$ is
differentiable and the constraints are affine, so no constraint qualification
beyond affinity is required; by convexity the KKT conditions are also
sufficient. With multipliers $\mu \in \sR$ for the budget and $\eta_k \ge 0$ for
$b_k \ge 0$, the Lagrangian
\begin{equation}
L(\vb,\mu,\veta)
= \sum_{k} w_k 2^{-2b_k} + \mu\Big(\sum_k b_k - Rd\Big) - \sum_k \eta_k b_k
\end{equation}
gives the stationarity, dual feasibility and complementary slackness conditions
\begin{equation}
\label{eq:app:wf-kkt}
-2\ln 2\; w_k 2^{-2 b_k} + \mu - \eta_k = 0 ,
\qquad \eta_k \ge 0 ,
\qquad \eta_k b_k = 0 ,
\qquad \forall k .
\end{equation}
Since $Rd > 0$, at least one $b_k$ is positive; for such a $k$ complementary
slackness gives $\eta_k = 0$ and hence
$\mu = 2\ln 2\, w_k 2^{-2b_k} > 0$. Define
\begin{equation}
\theta \;\triangleq\; \frac{\mu}{2\ln 2} \;>\; 0 .
\end{equation}

\emph{Case $b_k > 0$.} Then $\eta_k = 0$ and \eqref{eq:app:wf-kkt} reads
\begin{equation}
\label{eq:app:wf-active}
w_k 2^{-2b_k} = \theta
\qquad\Longleftrightarrow\qquad
b_k = \tfrac{1}{2}\log_2 \frac{w_k}{\theta} ,
\end{equation}
and $b_k > 0$ holds if and only if $w_k > \theta$.

\emph{Case $b_k = 0$.} Then \eqref{eq:app:wf-kkt} gives
$\eta_k = \mu - 2\ln 2\, w_k \ge 0$, i.e.\ $w_k \le \theta$.

The two cases are exhaustive and mutually exclusive, so
$b^\star_k = \big(\tfrac12 \log_2 (w_k/\theta)\big)_+$, the first half of
\eqref{eq:app:wf-solution}.

\emph{Step 3 (existence and uniqueness of $\theta$).} Define
\begin{equation}
\label{eq:app:wf-B}
B(\theta) \;\triangleq\; \sum_{k=1}^{d}
  \Big( \tfrac{1}{2}\log_2 \frac{w_k}{\theta} \Big)_{\!+} ,
\qquad \theta \in \big(0, \textstyle\max_k w_k \big] .
\end{equation}
Each summand is continuous and non-increasing in $\theta$, hence so is $B$. For
$\theta < \max_k w_k$, the summand indexed by any $k \in \argmax_k w_k$ is
strictly positive and strictly decreasing, so $B$ is strictly decreasing on
$(0, \max_k w_k]$. Moreover $B(\max_k w_k) = 0$, and
$B(\theta) \ge \tfrac12 \log_2(\max_k w_k/\theta) \to +\infty$ as
$\theta \to 0^+$. By continuity and strict monotonicity there is exactly one
$\theta \in (0,\max_k w_k)$ with $B(\theta) = Rd$, for every $Rd > 0$.

\emph{Step 4 (distortion at the optimum).} Partition
$\gI_{+} = \{k : w_k > \theta\}$ and $\gI_0 = \{k : w_k \le \theta\}$. For
$k \in \gI_{+}$, \eqref{eq:app:wf-active} gives
$w_k 2^{-2b^\star_k} = \theta$; for $k \in \gI_0$, $b^\star_k = 0$ gives
$w_k 2^{0} = w_k$. Summing,
\begin{equation}
D(\vb^\star) = \sum_{k \in \gI_{+}} \theta + \sum_{k \in \gI_0} w_k
= \sum_{k=1}^{d} \min(\theta, w_k) . \qedhere
\end{equation}
\end{proof}

\begin{remark}[Exactness of the law at zero rate]
\label{rem:app:wf-exact}
The law $w_k 2^{-2b_k}$ is a high-resolution approximation, but at $b_k = 0$ it
is exact. An unencoded coordinate is reconstructed by its mean, and $\vz_i$ is
centered, so $\widehat{z}_{ik} = 0$ and the squared error is
$\E[z_{ik}^2] = \sigma_k^2$; its contribution to
\eqref{eq:venice:diagonal-loss} is $\lambda_k \sigma_k^2 = w_k$, which equals
$w_k 2^{-2\cdot 0}$. The pruning branch of \eqref{eq:app:wf-solution} therefore
rests on an identity, not on an approximation.
\end{remark}

\begin{remark}[Invariance and monotonicity beyond the high-resolution law]
\label{rem:app:beyond_law}
Let $\psi:\mathcal B\to(0,1]$, with $\psi(0)=1$, be the true distortion per unit weight, so that a
coordinate quantized with $\beta\in\mathcal B$ bits contributes $w_k\psi(\beta)$, and an allocation
$b=(b_1,\dots,b_d)$ costs $D_\psi(b)=\sum_k w_k\psi(b_k)$; the high-resolution law corresponds to
$\psi(\beta)=2^{-2\beta}$.
\emph{(i) Invariance.} If $\psi(\beta)=1-c\,(1-2^{-2\beta})$ for some $c\in(0,1]$, then
$D_\psi(b)=(1-c)\sum_k w_k+c\sum_k w_k2^{-2b_k}$, so the set of minimizers is unchanged.
\emph{(ii) Monotonicity.} A general $\psi$ need not have this form, but the allocation remains
ordered by weight. Suppose that $\psi$ is strictly decreasing on $\mathcal B$ and shared by all
coordinates, and that $w_j<w_k$ while $b_j>b_k$. Exchanging $b_j$ and $b_k$ preserves the budget and
changes the objective by $(w_k-w_j)\bigl(\psi(b_j)-\psi(b_k)\bigr)<0$. Hence every minimizer of
$D_\psi$ satisfies $w_j<w_k\Rightarrow b_j\le b_k$, and in particular any pruned coordinates are
those of smallest weight. A different curve can therefore only shift the boundaries between tiers,
including the pruning threshold. This extends the ordering conclusion of Proposition~\ref{prop:app:wf-robust}
below to discrete rates and non-convex curves, without its uniqueness and threshold characterization.
\end{remark}

\begin{proposition}[Robustness of the allocation law]
\label{prop:app:wf-robust}
Let $\psi : [0,\infty) \to (0,\infty)$ be differentiable, strictly decreasing
and strictly convex with $\psi(0) = 1$ and $\psi'(0)$ finite, and let
$D_\psi(\vb) = \sum_k w_k \psi(b_k)$. The minimizer of $D_\psi$ over $\gF$ is
unique and there exists $\theta_\psi > 0$ such that
\begin{equation}
\label{eq:app:wf-robust}
b^\star_k = 0 \iff w_k \le \theta_\psi ,
\qquad\text{and}\qquad
w_j \le w_k \;\Longrightarrow\; b^\star_j \le b^\star_k .
\end{equation}
\end{proposition}

\begin{proof}
Uniqueness follows as in Step~1, since $\psi$ strictly convex and $w_k > 0$ make
$D_\psi$ strictly convex, and $\gF$ is compact convex. The KKT conditions read
$w_k \psi'(b_k) + \mu - \eta_k = 0$ with $\eta_k \ge 0$, $\eta_k b_k = 0$. As
before $\mu = -w_k\psi'(b_k) > 0$ for any active $k$, because $\psi' < 0$.

Since $\psi$ is strictly convex and differentiable, $\psi'$ is strictly
increasing, and since $\psi$ is strictly decreasing, $\psi' < 0$; hence
$\psi' : [0,\infty) \to [\psi'(0), 0)$ is a strictly increasing bijection onto
its range, with strictly increasing inverse $(\psi')^{-1}$.

For $b_k > 0$ we get $\psi'(b_k) = -\mu/w_k$, which admits a solution in
$(0,\infty)$ if and only if $-\mu/w_k > \psi'(0)$, i.e.\ if and only if
$w_k > \mu/(-\psi'(0)) \triangleq \theta_\psi$. For $b_k = 0$ we get
$\eta_k = \mu + w_k\psi'(0) \ge 0$, i.e.\ $w_k \le \theta_\psi$. This is the
first claim. For the second, $b^\star_k = (\psi')^{-1}(-\mu/w_k)$ on the active
set, and $w \mapsto -\mu/w$ is increasing for $\mu > 0$, so $b^\star_k$ is
non-decreasing in $w_k$; pruned coordinates have $b^\star_k = 0$ and the
smallest weights, so the monotonicity extends to all $k$.
\end{proof}

\begin{remark}
\label{rem:app:wf-robust-reading}
Taking $\psi(b) = 2^{-2b}$ recovers Proposition~\ref{prop:reverse-waterfilling}.
\Propref{prop:app:wf-robust} shows that the two structural features of the
allocation---pruning by a threshold on $w_k$, and rate ordered as $w_k$---do not depend on the
exponential form of the distortion-rate law. By \Remref{rem:app:beyond_law}, the ordering by $w_k$
and the pruning of the smallest weights require only monotonicity; convexity additionally yields
uniqueness and the threshold form of \Propref{prop:app:wf-robust}. Together with
\Remref{rem:app:wf-exact} and \Remref{rem:app:beyond_law}, this is the precise sense in which the
high-rate approximation cannot reorder coordinates: it may change how many are kept and how much
rate each receives, but the kept ones are always those of largest $w_k$.
\end{remark}

\begin{remark}[Degenerate weights]
\label{rem:app:wf-degenerate}
If $\lambda_k = 0$ for some $k$ then $w_k = 0$, the hypothesis $w_k > 0$ fails,
and that coordinate contributes $\lambda_k(z_{ik}-\widehat{z}_{ik})^2 = 0$ to
\eqref{eq:venice:diagonal-loss} at any rate; it is pruned outright and the
proposition applies verbatim to the coordinates with $w_k > 0$.
\end{remark}

\begin{proposition}[Feasibility of the tiered allocation]
\label{prop:app:wf-tiered}
Let $\gB = \{0\} \cup \gB^{+}$ with $\gB^{+} \subset \mathbb{Z}_{\ge 1}$ finite,
and $\lfloor r \rfloor_\gB = \max\{b \in \gB : b \le \max(r,0)\}$. Define
\begin{equation}
B_\gB(\theta) \;\triangleq\; \sum_{k=1}^{d}
  \Big\lfloor \tfrac{1}{2}\log_2 \frac{w_k}{\theta} \Big\rfloor_\gB .
\end{equation}
Then $B_\gB$ is non-increasing on $(0,\infty)$,
$B_\gB(\max_k w_k) = 0$, and the bisection of
\Algref{alg:venice-framework} (lines~4--6) maintains the invariant
$B_\gB(\theta_{\max}) \le Rd$ at every iteration. Consequently the allocation
$b^\star_k = \lfloor \tfrac12\log_2(w_k/\theta_{\max}) \rfloor_\gB$ of line~7
satisfies $\tfrac{1}{d}\sum_k b^\star_k \le R$.
\end{proposition}

\begin{proof}
\emph{Well-posedness.} $\lfloor r \rfloor_\gB$ is well defined because
$0 \in \gB$ and $0 \le \max(r,0)$, so the set is nonempty, and finite because
$\gB$ is finite.

\emph{Monotonicity.} For fixed $w_k$, the map
$\theta \mapsto \tfrac12\log_2(w_k/\theta)$ is strictly decreasing, and
$r \mapsto \lfloor r \rfloor_\gB$ is non-decreasing; the composition is
non-increasing, and so is the finite sum $B_\gB$.

\emph{Initialization.} At $\theta = \max_k w_k$ we have
$\tfrac12\log_2(w_k/\theta) \le 0$ for every $k$, hence
$\max(\cdot,0) = 0$ and $\lfloor\cdot\rfloor_\gB = 0$, so
$B_\gB(\max_k w_k) = 0 \le Rd$: the invariant holds before the loop.

\emph{Preservation.} At each iteration the midpoint $\theta$ is tested. If
$B_\gB(\theta) > Rd$ the algorithm sets $\theta_{\min} \leftarrow \theta$ and
leaves $\theta_{\max}$ unchanged, so the invariant is preserved; otherwise
$B_\gB(\theta) \le Rd$ and the algorithm sets
$\theta_{\max} \leftarrow \theta$, for which the invariant holds by assumption
of that branch. By induction $B_\gB(\theta_{\max}) \le Rd$ after every
iteration, and line~7 evaluates exactly $B_\gB(\theta_{\max})$.
\end{proof}

\begin{remark}[Realized rate]
\label{rem:app:realized-rate}
\Propref{prop:app:wf-tiered} guarantees feasibility, not tightness: since
$\lfloor\cdot\rfloor_\gB$ rounds down and no greedy top-up follows, the realized
rate $\tfrac{1}{d}\sum_k b^\star_k$ may be strictly below $R$, by at most
$\max\gB$ bits per coordinate that is rounded. Adding the $f$ bits of $n_i$
(\Secref{sec:venice:norm}), the bits actually stored per vector correspond to
\begin{equation}
R_{\mathrm{eff}} = \frac{1}{d}\Big( \sum_{k=1}^{d} b^\star_k + f \Big) ,
\end{equation}
so $R$ is a budget imposed on the allocation and $R_{\mathrm{eff}}$ is the
realized rate of the index.
\end{remark}

\subsection{Tier Isometry}
\label{app:proof-tier-isometry}

\begin{lemma}[Invertibility on the active set]
\label{lem:app:active-positive}
For every $k \in \gI_{+}$ we have $\lambda_k > 0$, so $\mLambda_b$ is positive
definite and $\mLambda_b^{-1/2}$ is well defined for every $b \in \gB^{+}$.
\end{lemma}

\begin{proof}
By construction $k \in \gI_{+}$ means $b^\star_k \ge 1$, which by
\eqref{eq:app:wf-solution} requires $w_k > \theta > 0$. Since
$w_k = \lambda_k\sigma_k^2$ and $\sigma_k^2 \ge 0$, this forces
$\lambda_k > 0$. As $\mLambda_b = \mathrm{diag}(\lambda_k)_{k \in \gI_b}$ with
$\gI_b \subseteq \gI_{+}$ for $b \in \gB^{+}$, the matrix is diagonal with
strictly positive entries.
\end{proof}

\begin{proposition}[Proposition~\ref{prop:tier-isometry} restated]
Let $\widehat{\vy}_{i,b}$ be the reconstruction of
$\vy_{i,b} = \mR_b \vu_{i,b}$ returned by $\gQ_b$, and let $\widetilde{\vz}_i$
have blocks $\mLambda_b^{-1/2}\mR_b^\top \widehat{\vy}_{i,b}$ for
$b \in \gB^{+}$ and zero on $\gI_0$. For every orthogonal $\mR_b$,
\begin{equation}
\label{eq:app:tier-isometry}
\Ls\big( \mV(\vz_i - \widetilde{\vz}_i) \big)
= \sum_{b \in \gB^{+}} \big\| \vy_{i,b} - \widehat{\vy}_{i,b} \big\|_2^2
\;+\; \sum_{k \in \gI_0} \lambda_k z_{ik}^2 .
\end{equation}
\end{proposition}

\begin{proof}
\emph{Step 1 (reduction to a weighted sum).} Applying
\eqref{eq:venice:diagonal-loss} to the residual
$\ve_i = \mV(\vz_i - \widetilde{\vz}_i)$ and using that
$\{\gI_b\}_{b \in \gB}$ partitions $\{1,\dots,d\}$,
\begin{equation}
\Ls\big( \mV(\vz_i - \widetilde{\vz}_i) \big)
= \sum_{k=1}^{d} \lambda_k \big( z_{ik} - \widetilde{z}_{ik}\big)^2
= \sum_{b \in \gB^{+}} \sum_{k \in \gI_b}
    \lambda_k \big( z_{ik} - \widetilde{z}_{ik}\big)^2
  + \sum_{k \in \gI_0} \lambda_k z_{ik}^2 ,
\end{equation}
the last sum because $\widetilde{z}_{ik} = 0$ for $k \in \gI_0$ by hypothesis.

\emph{Step 2 (absorbing the weights).} Fix $b \in \gB^{+}$ and write
$\vz_{i,b}, \widetilde{\vz}_{i,b}$ for the tier-$b$ blocks. By
\Lemref{lem:app:active-positive}, $\mLambda_b^{1/2}$ is a diagonal matrix with
entries $\lambda_k^{1/2} > 0$, so
\begin{equation}
\sum_{k \in \gI_b} \lambda_k \big( z_{ik} - \widetilde{z}_{ik} \big)^2
= \sum_{k \in \gI_b} \Big( \lambda_k^{1/2} z_{ik}
                          - \lambda_k^{1/2}\widetilde{z}_{ik} \Big)^2
= \Big\| \mLambda_b^{1/2} \big( \vz_{i,b} - \widetilde{\vz}_{i,b} \big) \Big\|_2^2 .
\end{equation}

\emph{Step 3 (identifying the two terms).} By \eqref{eq:venice:scaling},
$\mLambda_b^{1/2}\vz_{i,b} = \vu_{i,b}$. By the definition of
$\widetilde{\vz}_i$,
\begin{equation}
\mLambda_b^{1/2}\widetilde{\vz}_{i,b}
= \mLambda_b^{1/2}\,\mLambda_b^{-1/2}\mR_b^\top \widehat{\vy}_{i,b}
= \mR_b^\top \widehat{\vy}_{i,b} .
\end{equation}
Moreover $\vy_{i,b} = \mR_b \vu_{i,b}$ and $\mR_b$ orthogonal give
$\vu_{i,b} = \mR_b^\top \vy_{i,b}$. Hence
\begin{equation}
\mLambda_b^{1/2}\big( \vz_{i,b} - \widetilde{\vz}_{i,b} \big)
= \mR_b^\top \vy_{i,b} - \mR_b^\top \widehat{\vy}_{i,b}
= \mR_b^\top \big( \vy_{i,b} - \widehat{\vy}_{i,b} \big) .
\end{equation}

\emph{Step 4 (isometry).} Since $\mR_b^\top$ is orthogonal it preserves the
Euclidean norm, so
\begin{equation}
\Big\| \mR_b^\top \big( \vy_{i,b} - \widehat{\vy}_{i,b} \big) \Big\|_2^2
= \big\| \vy_{i,b} - \widehat{\vy}_{i,b} \big\|_2^2 .
\end{equation}
Substituting into Step~1 and summing over $b \in \gB^{+}$ gives
\eqref{eq:app:tier-isometry}.
\end{proof}

\begin{remark}[The order of the two operations]
\label{rem:app:order}
Scaling before rotating is not interchangeable with the reverse. Rotating first
replaces the tier block $\mLambda_b$ by $\mR_b\mLambda_b\mR_b^\top$, which is
diagonal only if $\mLambda_b \propto \mI_{d_b}$; the subsequent equalization,
which can only rescale coordinates, would then leave off-diagonal terms and
reinstate inside the tier the cross-talk removed in
\Secref{sec:venice:decorrelation}. In the order used by \venice the block is
$\mI_{d_b}$ when the rotation is applied, and
$\mR_b \mI_{d_b} \mR_b^\top = \mI_{d_b}$ for every orthogonal $\mR_b$, which is
the benign regime identified in \Secref{sec:formulation:rotations}.
\end{remark}

\begin{remark}[Tier rotations for an arbitrary tier size]
\label{rem:app:hadamard-size}
Proposition~\ref{prop:tier-isometry} requires only that $\mR_b$ be orthogonal,
whereas a Walsh--Hadamard matrix of order $n$ exists only for restricted $n$ and
$d_b = |\gI_b|$ is arbitrary. Writing the binary expansion
$d_b = \sum_{j=1}^{J} 2^{p_j}$ with distinct exponents $p_j$, \venice uses
\begin{equation}
\mR_b = \mathrm{blockdiag}\big( \mW_{2^{p_1}}\mD_{b,1}, \dots,
        \mW_{2^{p_J}}\mD_{b,J} \big)\, \mPi_b ,
\end{equation}
where $\mPi_b$ is a fixed random permutation of the tier coordinates and the
$\mD_{b,j}$ are independent Rademacher sign matrices. Each diagonal block is
orthogonal and $\mPi_b$ is a permutation matrix, hence $\mR_b$ is orthogonal for
every $d_b$ and no padding is needed. Theorem~\ref{thm:rht-variance} and
Theorem~\ref{thm:rht-concentration} then apply within each block, with $d$
replaced by the block size $2^{p_j}$, the largest of which satisfies
$2^{p_J} > d_b/2$; the permutation prevents the block partition from aligning
with the coordinate order.
\end{remark}

\subsection{Norm Restoration}
\label{app:contraction}

\begin{lemma}[Contraction of squared-error decoders]
\label{lem:contraction}
Let $\vz$ be a random vector in $\sR^{n}$ with $\E\|\vz\|_2^2 < \infty$, let
$c(\cdot)$ be any measurable encoder, and let the decoder be optimal in squared
error, $\widehat{\vz} = \E\big[\vz \mid c(\vz)\big]$. Then
\begin{equation}
\label{eq:app:contraction}
\E\big\|\widehat{\vz}\big\|_2^2
= \E\big\|\vz\big\|_2^2 - \E\big\|\vz - \widehat{\vz}\big\|_2^2
\;\le\; \E\big\|\vz\big\|_2^2 ,
\end{equation}
with equality if and only if $\vz = \widehat{\vz}$ almost surely. Moreover, for
every code value $c$, writing $\widehat{\vz}_c = \E[\vz \mid c(\vz) = c]$,
\begin{equation}
\label{eq:app:contraction-conditional}
\E\big[ \|\vz\|_2^2 \,\big|\, c(\vz) = c \big]
- \big\|\widehat{\vz}_c\big\|_2^2
= \Tr \operatorname{Cov}\big[ \vz \,\big|\, c(\vz) = c \big] .
\end{equation}
\end{lemma}

\begin{proof}
Set $\vr \triangleq \vz - \widehat{\vz}$, so $\vz = \widehat{\vz} + \vr$. The
vector $\widehat{\vz}$ is $\sigma(c(\vz))$-measurable by construction, and
\begin{equation}
\E\big[ \vr \mid c(\vz) \big]
= \E\big[ \vz \mid c(\vz) \big] - \widehat{\vz} = \vzero .
\end{equation}
By the tower property, pulling out the $\sigma(c(\vz))$-measurable factor,
\begin{equation}
\E\big\langle \widehat{\vz}, \vr \big\rangle
= \E\Big[ \E\big[ \langle \widehat{\vz}, \vr\rangle \mid c(\vz) \big] \Big]
= \E\Big[ \big\langle \widehat{\vz}, \E[\vr \mid c(\vz)] \big\rangle \Big]
= 0 ,
\end{equation}
which is the orthogonality principle. Expanding,
\begin{equation}
\E\|\vz\|_2^2
= \E\|\widehat{\vz}\|_2^2 + 2\,\E\langle \widehat{\vz}, \vr\rangle
  + \E\|\vr\|_2^2
= \E\|\widehat{\vz}\|_2^2 + \E\|\vz - \widehat{\vz}\|_2^2 ,
\end{equation}
which gives \eqref{eq:app:contraction}; the inequality is
$\E\|\vz-\widehat{\vz}\|_2^2 \ge 0$, an equality if and only if
$\vz = \widehat{\vz}$ a.s. Conditioning on $\{c(\vz) = c\}$, where
$\widehat{\vz}_c$ is deterministic, the same expansion gives
\begin{equation}
\E\big[\|\vz\|_2^2 \mid c\big]
= \|\widehat{\vz}_c\|_2^2
  + \E\big[ \|\vz - \widehat{\vz}_c\|_2^2 \mid c \big] ,
\end{equation}
and $\E[\|\vz - \widehat{\vz}_c\|_2^2 \mid c] = \Tr\operatorname{Cov}[\vz \mid c]$
by definition of the conditional covariance, since $\widehat{\vz}_c$ is the
conditional mean.
\end{proof}

\begin{remark}[Why the correction must be per datapoint]
\label{rem:app:contraction-variation}
Equation \ref{eq:app:contraction} states that the contraction exists;
\eqref{eq:app:contraction-conditional} states that it is not uniform. The length
deficit of a code is its within-cell dispersion
$\Tr\operatorname{Cov}[\vz \mid c]$, a quantity that differs from cell to cell,
so the ratio $\|\widehat{\vz}_i\|_2/\|\vz_i\|_2$ varies across datapoints. This
makes precise the claim of \Secref{sec:formulation:misalignment} that the
shrinkage is heterogeneous: a common factor leaves \mips orderings unchanged,
whereas a factor that varies with $i$ does not. Neither statement requires the
encoder to be trained, optimal, or of any particular form; only the decoder is
assumed to be the conditional mean, which is the necessary condition for
squared-error optimality.
\end{remark}

\begin{proposition}[Effect of norm restoration]
\label{prop:app:norm-restoration}
Let $\mA \in \sR^{m\times m}$ be symmetric positive definite, write
$\|\vp\|_\mA^2 = \vp^\top\mA\vp$ and
$\langle \vp,\vr\rangle_\mA = \vp^\top \mA \vr$, and let
$\vz, \vv \in \sR^{m}\setminus\{\vzero\}$. For $t \ge 0$ set
$\widehat{\vz}(t) = t\,\vv / \|\vv\|_2$, so that
$\widehat{\vz}(\|\vv\|_2) = \vv$. Then, with
\begin{equation}
\label{eq:app:norm-sigma-tstar}
s \triangleq \frac{\|\vv\|_\mA^2}{\|\vv\|_2^2} > 0 ,
\qquad
t^\star \triangleq \frac{\langle \vz, \vv\rangle_\mA \,\|\vv\|_2}{\|\vv\|_\mA^2} ,
\end{equation}
the map $t \mapsto \|\vz - \widehat{\vz}(t)\|_\mA^2$ is strictly convex and
satisfies
\begin{equation}
\label{eq:app:norm-quadratic}
\big\| \vz - \widehat{\vz}(t) \big\|_\mA^2
= s\,(t - t^\star)^2 + \Big( \|\vz\|_\mA^2 - s\,(t^\star)^2 \Big) ,
\end{equation}
so it is uniquely minimized at $t = t^\star$. Consequently, replacing the
decoded $\vv$ by the restored $\widehat{\vz}(n)$ changes the error by exactly
\begin{equation}
\label{eq:app:norm-change}
\big\| \vz - \widehat{\vz}(n) \big\|_\mA^2 - \big\| \vz - \vv \big\|_\mA^2
= s\Big[ (n - t^\star)^2 - \big( \|\vv\|_2 - t^\star \big)^2 \Big] ,
\end{equation}
which is negative if and only if $|n - t^\star| < \big| \|\vv\|_2 - t^\star \big|$.
\end{proposition}

\begin{proof}
Since $\|\widehat{\vz}(t)\|_\mA^2 = t^2\|\vv\|_\mA^2/\|\vv\|_2^2 = s t^2$ and
$\langle \vz, \widehat{\vz}(t)\rangle_\mA
 = t \langle \vz,\vv\rangle_\mA/\|\vv\|_2 = s\,t\,t^\star$ by
\eqref{eq:app:norm-sigma-tstar},
\begin{equation}
g(t) \triangleq \big\|\vz - \widehat{\vz}(t)\big\|_\mA^2
= \|\vz\|_\mA^2 - 2 s\, t\, t^\star + s\,t^2 ,
\end{equation}
a quadratic with $g''(t) = 2s > 0$. Completing the square gives
\eqref{eq:app:norm-quadratic}, hence strict convexity and the unique minimizer
$t^\star$. Evaluating \eqref{eq:app:norm-quadratic} at $t = n$ and at
$t = \|\vv\|_2$, where $\widehat{\vz}(\|\vv\|_2) = \vv$, and subtracting, the
constant term cancels and \eqref{eq:app:norm-change} follows. The sign condition
is immediate since $s > 0$.
\end{proof}

\begin{remark}[Norm restoration is not an isometry]
\label{rem:app:pillar-four}
Proposition~\ref{prop:tier-isometry} accounts for $\widetilde{\vz}_i$, the
reconstruction \emph{before} \Secref{sec:venice:norm}; the deployed
reconstruction is $\widehat{\vz}_i$ of \eqref{eq:venice:norm}. Applying
\Propref{prop:app:norm-restoration} on the active block with
$\mA = \mLambda_{\gI_{+}}$, $\vz = \vz_{i,\gI_{+}}$,
$\vv = \widetilde{\vz}_{i,\gI_{+}}$ and $n = n_i$, the first term of
\eqref{eq:app:tier-isometry} changes by exactly \eqref{eq:app:norm-change}: the
step lowers the retrieval loss if and only if the restored length is closer than
the decoded one to $t^\star$, the length that minimizes the $\mLambda$-weighted
error along the decoded direction. It is therefore not an isometry, and not
error-optimal either, since $n_i = \|\vz_{i,\gI_{+}}\|_2 \ne t^\star$ in general.
This is deliberate: \eqref{eq:expected-ip-loss} is a surrogate for what
retrieval actually scores, the ranking induced by
$\langle \vq, \widehat{\vx}_i\rangle$, and by
\eqref{eq:app:contraction-conditional} the length deficit varies across
datapoints and therefore perturbs that ranking, whereas a uniform factor would
not.
\end{remark}

\subsection{Additional Remarks}
\label{app:venice-remarks}

\begin{remark}[Diagonalizing $\mH$ versus diagonalizing $\mSigma$]
\label{rem:app:h-vs-sigma}
With $\mH = \tfrac{1}{N}\mX^\top\mX$ and $\mSigma = \mH - \vmu\vmu^\top$, the
eigenbasis $\mV$ of $\mH$ gives
$\mV^\top\mSigma\mV = \mLambda - \vnu\vnu^\top$, whose off-diagonal entries are
$-\nu_j\nu_k$; this vanishes for all $j \ne k$ if and only if $\vnu$ has at most
one nonzero entry, i.e.\ if and only if $\vmu$ is an eigenvector of $\mH$.
Diagonalizing $\mH$ therefore leaves a rank-one correlation in the data, and the
two matrices admit a common eigenbasis only in that degenerate case. \venice
diagonalizes $\mH$ because $\mH$ is the matrix that
\eqref{eq:expected-ip-loss} charges: \eqref{eq:venice:diagonal-loss} is an
identity for every residual, whatever the residual correlation of the data,
whereas the eigenbasis of $\mSigma$ would decorrelate the data while leaving
$\mathrm{od}(\mV_{\mSigma}^\top \mH \mV_{\mSigma}) \ne 0$, hence a cross-talk
term no separable objective can charge.
\end{remark}

\clearpage

\section{Experimental Details}
\label{app:experimental-details}

\subsection{Benchmark Datasets}
\label{app:datasets}

Summary specifications and domain characteristics for the five datasets used in \Secref{sec:eval} are listed below:
\begin{itemize}
    \item \textbf{\glove} ($d{=}100$, $1$M vectors)~\citep{pennington2014glove}, comprising pre-trained dense word representations.
    \item \textbf{\bigann} ($d{=}128$, $100$M vectors)~\citep{jegou2011bigann}, containing unnormalized SIFT visual descriptors.
    \item \textbf{\gist} ($d{=}960$, $1$M vectors)~\citep{jegou2011pq}, containing holistic GIST visual scene descriptors.
    \item \textbf{\openai} ($d{=}1536$, $2$M vectors)~\citep{neelakantan2022openai, simhadri2022bigannbenchamrks}, consisting of dense sentence-level text embeddings.
    \item \textbf{\wikifull} ($d{=}3072$, $2$M vectors)~\citep{wikipedia2026corpus, google2026geminiembedding}, capturing Gemini document representations of Wikipedia articles.
\end{itemize}

\subsection{Base Quantization Codecs}
\label{app:codecs}

Below we summarize the encoding mechanism and design characteristics of the six base codecs wrapped by \venice:
\begin{itemize}
    \item \textbf{\eden}~\citep{vargaftik2022eden} combines Hadamard preconditioning with normal-calibrated Lloyd--Max scalar quantization and analytical bias correction.
    \item \textbf{\rabitq} (\textsc{Extended-}\rabitq)~\citep{gao2024rabitq, gao2025erabitq} applies a randomized Haar rotation followed by scale-invariant sign-binarization (and its multi-bit grid extension), backed by concentration bounds.
    \item \textbf{\turboquant}~\citep{zandieh2026turboquant} employs a randomized QR rotation paired with Beta-marginal Lloyd--Max quantization and unbiased QJL estimation.
    \item \textbf{\rslm}~\citep{lenhardt2026rslm} uses a linear-time Block-FWHT coupled with vector-adaptive norm correction and Gauss-calibrated Lloyd--Max quantization.
    \item \textbf{\pq}~\citep{jegou2011pq} splits the vector into sub-vectors of $8/b$ coordinates (2, 4, 8 at 4, 2, 1 bits), each encoded via a data-dependent 256-centroid $k$-means codebook.
    \item \textbf{\caq}~\citep{li2025saq} refines codes via linear-time coordinate descent, performing directional cosine maximization and scale-invariant code adjustment.
\end{itemize}

\clearpage

\section{Additional Experimental Results}
\label{app:eval}

This appendix reports supplementary results that complement those presented in \Secref{sec:eval:results}: the two tighter rate regimes at \recat{10}{10}, the full sweep at \recat{1}{1}, and the leave-one-out ablation across all three rates.

\subsection{Recall@10@10 at 2 and 1 Bits per Dimension}
\label{app:eval:recall10}

\begin{figure}[H]
    \centering
    \includegraphics[width=0.9\linewidth]{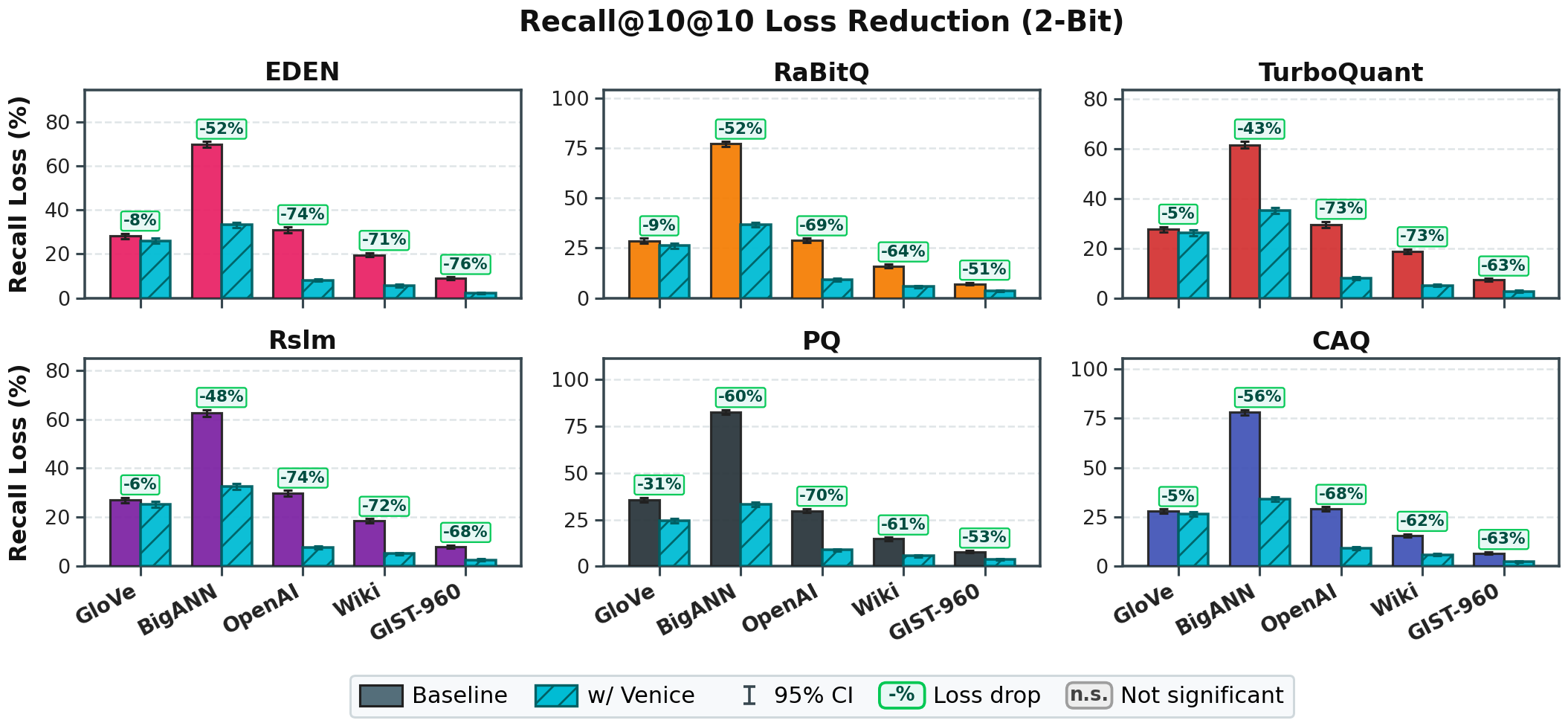}
    \vspace{5pt}
    \noindent\textcolor{gray!40}{\rule{0.75\linewidth}{0.4pt}}
    \vspace{5pt}
    \includegraphics[width=0.9\linewidth]{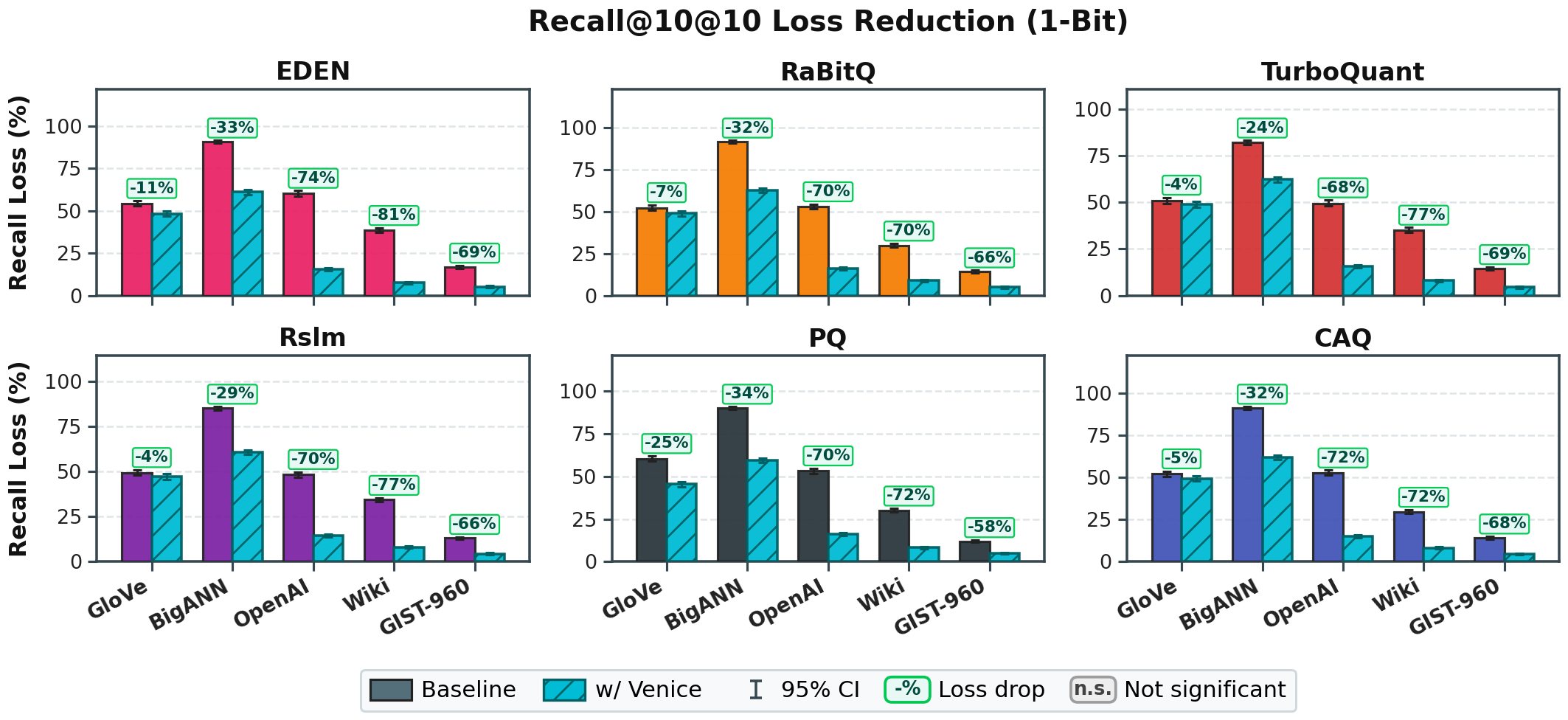}
    \caption{Recall loss ($1-\recat{10}{10}$) at $2$ bits (top) and $1$ bit (bottom) per dimension, with and without \venice. Badges as in Figure~\ref{fig:venice-res-4bit}.}
    \label{fig:venice-res-2-1bit-recall1010}
\end{figure}

Figure~\ref{fig:venice-res-2-1bit-recall1010} extends Figure~\ref{fig:venice-res-4bit} to $2$ and $1$ bits per dimension. Every codec improves on every dataset at both rates, \glove included: the inert regime of \Secref{sec:eval:results} is confined to $4$ bits, and once the budget is tight enough to make the allocation non-uniform the basis starts to help on \glove as well.

\vspace{20pt}

\clearpage

\subsection{Recall@1@1 at 4, 2, and 1 Bits per Dimension}
\label{app:eval:recall1}

\begin{figure}[H]
    \centering
    \includegraphics[width=0.9\linewidth]{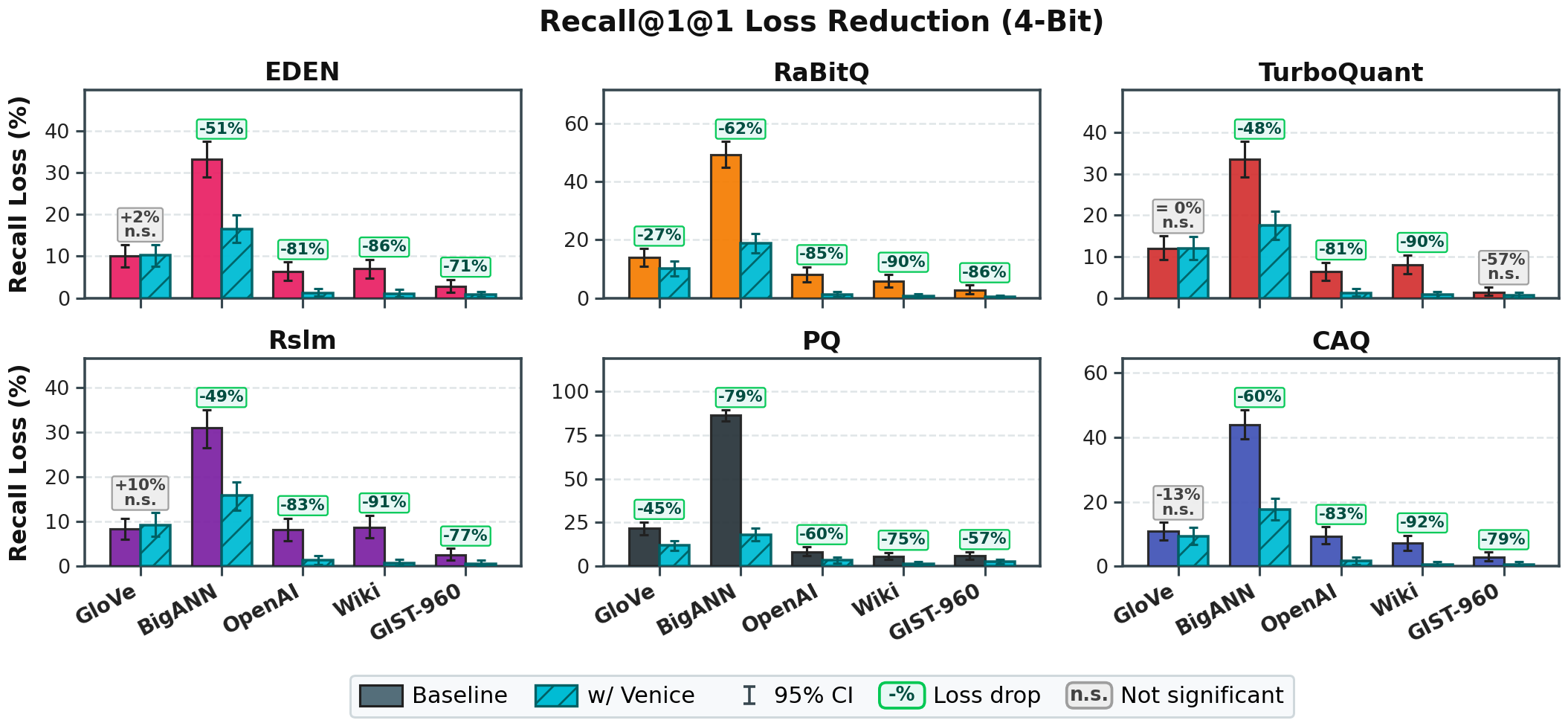}
    \vspace{5pt}
    \noindent\textcolor{gray!40}{\rule{0.75\linewidth}{0.4pt}}
    \vspace{5pt}
    \includegraphics[width=0.9\linewidth]{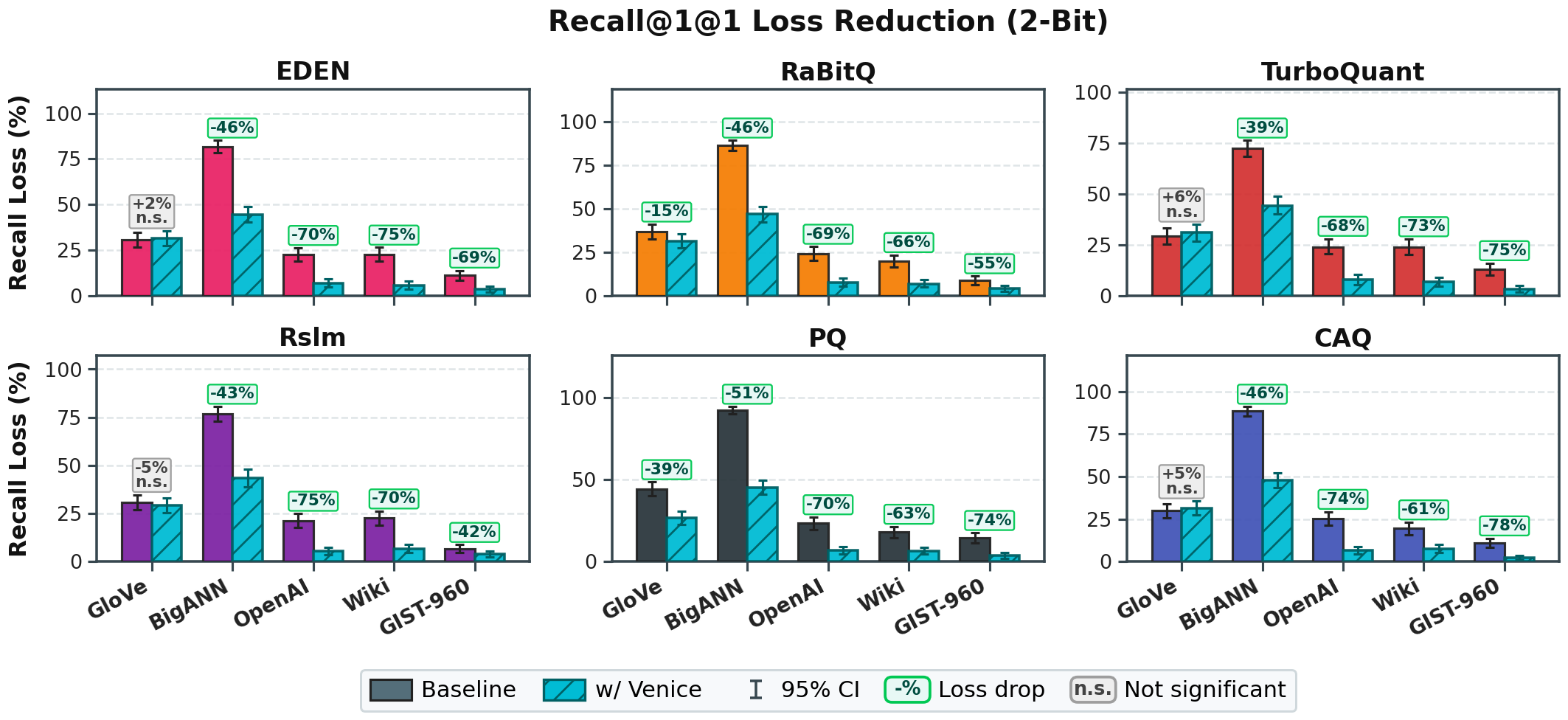}
    \vspace{5pt}
    \noindent\textcolor{gray!40}{\rule{0.75\linewidth}{0.4pt}}
    \vspace{5pt}
    \includegraphics[width=0.9\linewidth]{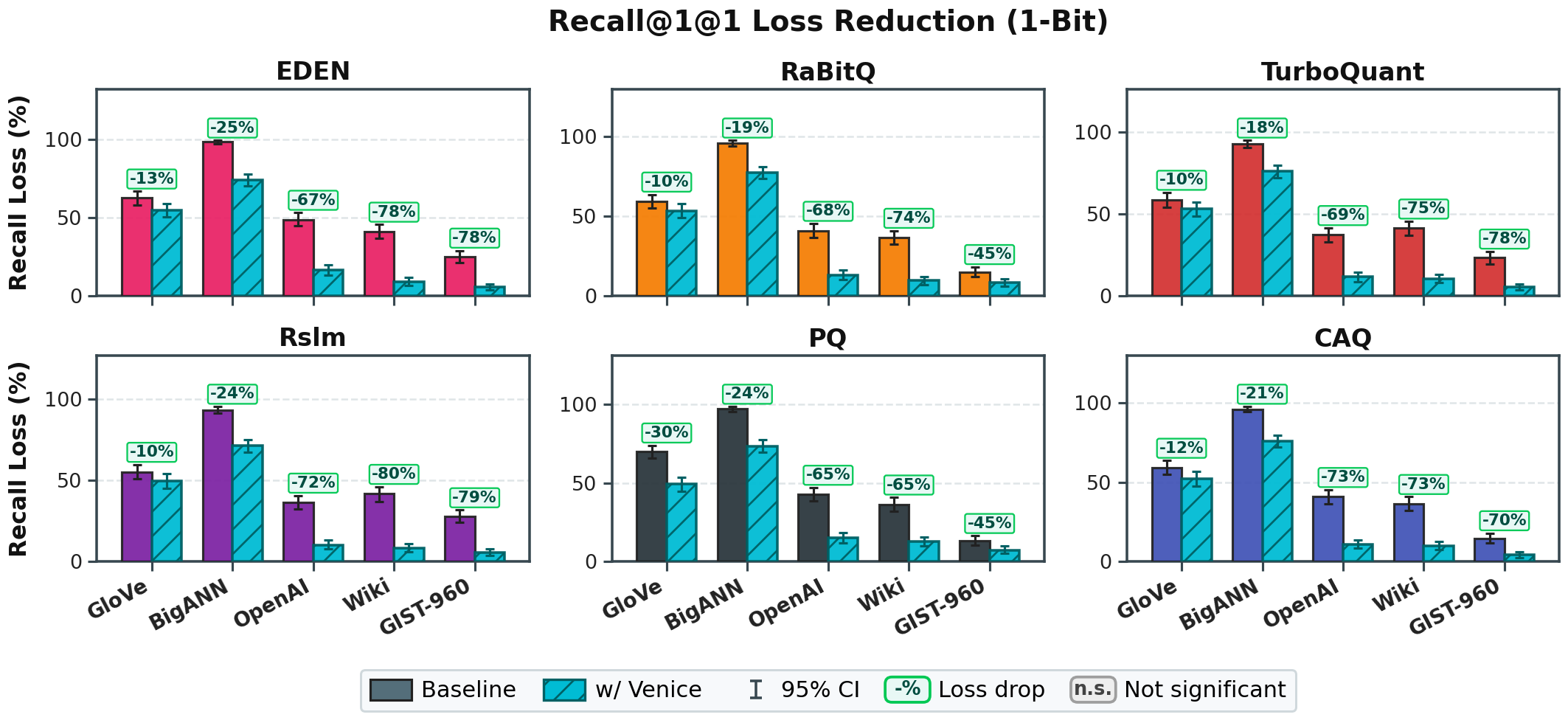}
    \caption{Recall loss ($1-\recat{1}{1}$) at $4$, $2$ and $1$ bits per dimension (top to bottom), with and without \venice. Badges as in Figure~\ref{fig:venice-res-4bit}.}
    \label{fig:venice-res-4-2-1bit-recall11}
\end{figure}

$\mathrm{Recall}@1@1$ requires the exact nearest neighbor to be returned in first position and is the stricter of the two metrics. Figure~\ref{fig:venice-res-4-2-1bit-recall11} repeats the full sweep under it. The whole picture is matching the conclusions made for $\mathrm{Recall}@10@10$ in the main text.

\clearpage

\subsection{Leave-One-Out Pillar Ablation}
\label{app:eval:ablation}

\begin{figure}[!h]
    \centering
    \includegraphics[width=0.95\linewidth]{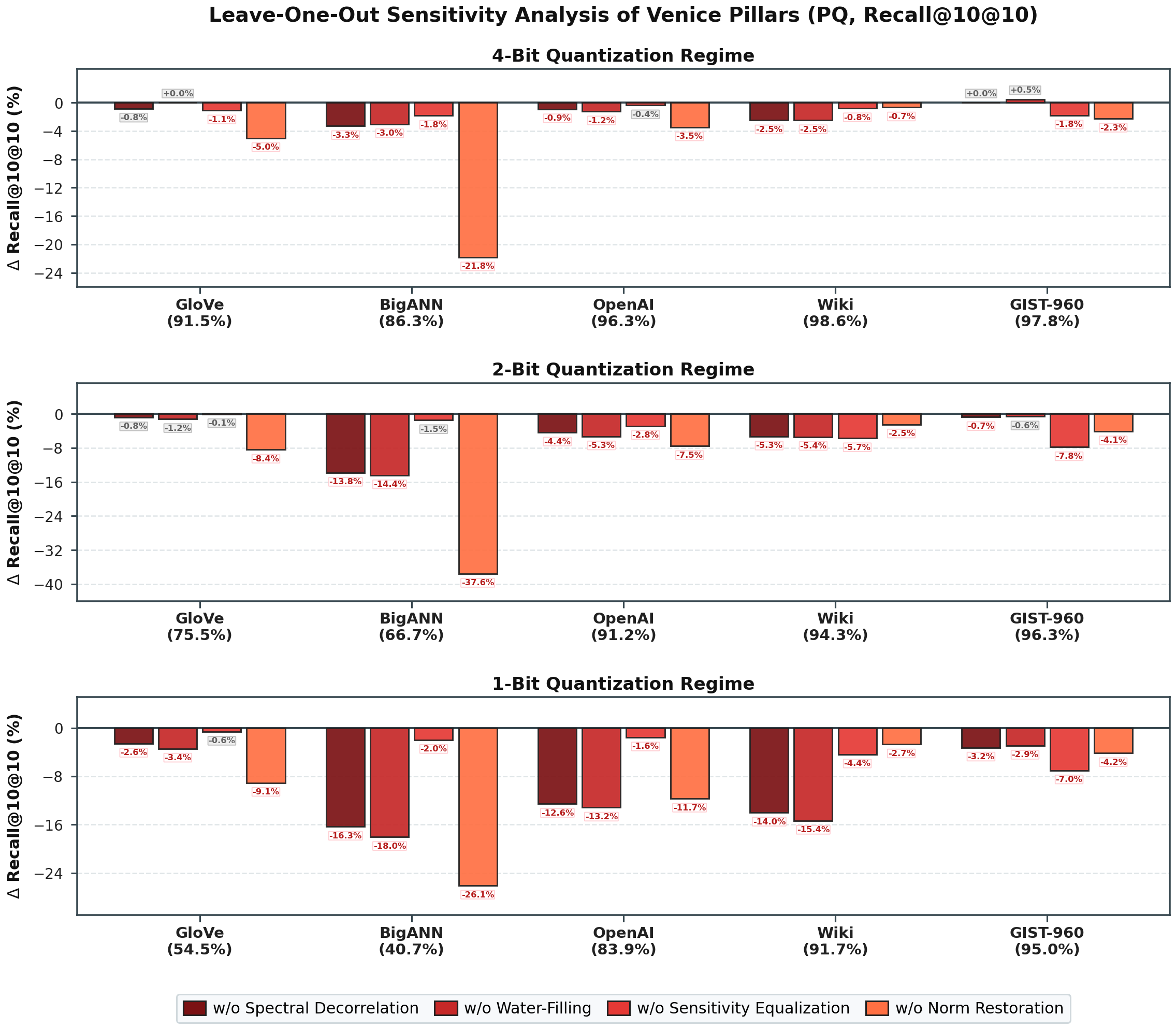}
    \caption{Leave-one-out ablation of the \venice pillars on \pq: change in \recat{10}{10} when each pillar is removed, at $4$, $2$ and $1$ bits per dimension. In parentheses, the recall of the full pipeline; grey: not significant.}
    \label{fig:venice-ablation-pq}
\end{figure}

\begin{figure}[t]
    \centering
    \includegraphics[width=0.95\linewidth]{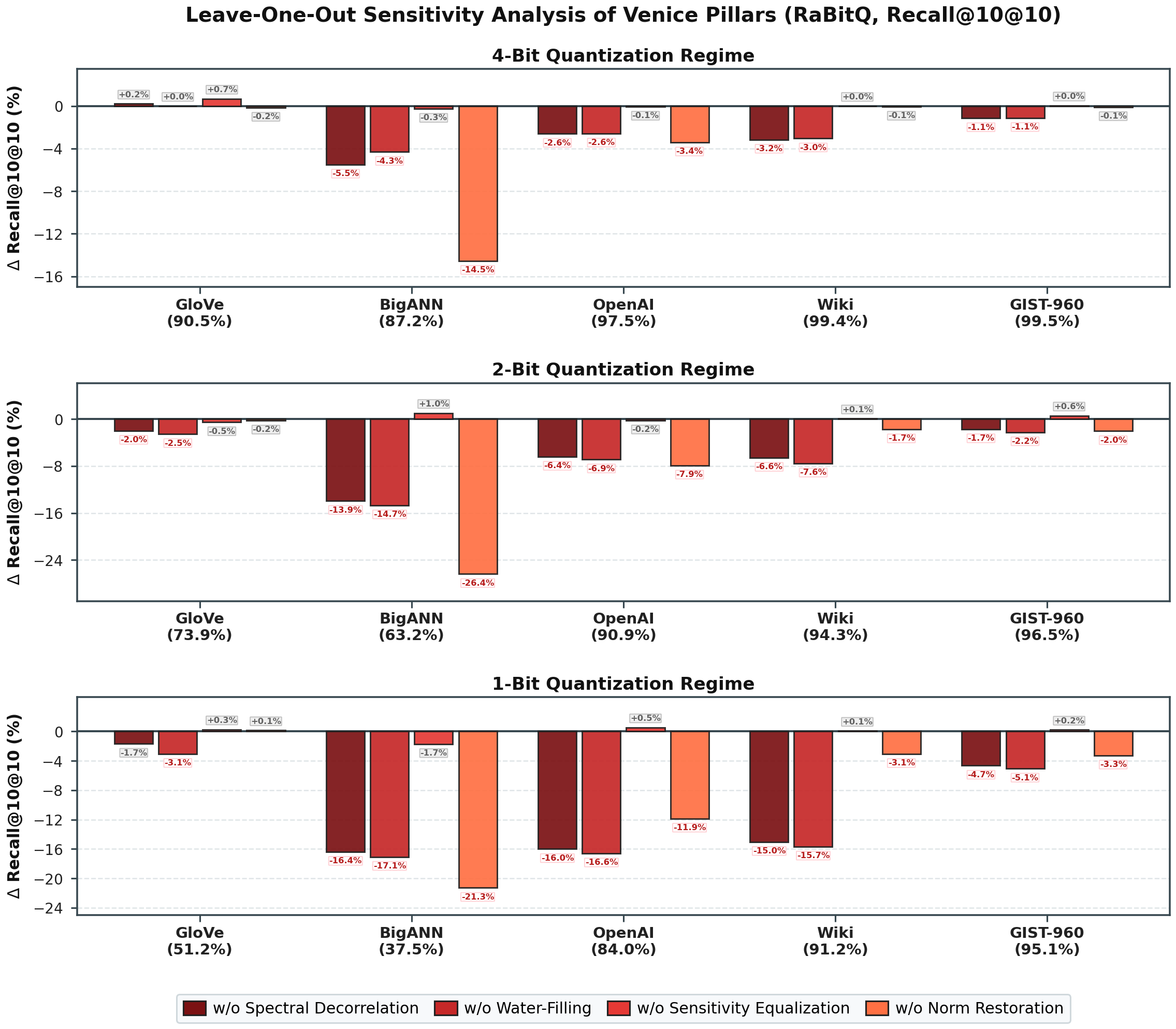}
    \caption{Leave-one-out ablation of the \venice pillars on \rabitq: change in \recat{10}{10} when each pillar is removed, at $4$, $2$ and $1$ bits per dimension. In parentheses, the recall of the full pipeline; grey: not significant.}
    \label{fig:venice-ablation-rabitq}
\end{figure}

Figures~\ref{fig:venice-ablation-pq} and \ref{fig:venice-ablation-rabitq} remove one pillar at a time from \venice applied to \pq and \rabitq, respectively. They show results referenced from the main text in Section \ref{sec:eval:results}. \rabitq results are representative of similar results for other data-independent codecs we evaluated---as they do both rotation and norm restoration.

\vspace{20pt}

\clearpage

\clearpage

\section{Tier Configuration and Storage Cost}
\label{app:storage-accounting}

\paragraph{From bit allocation to codec configurations.}
Algorithm~\ref{alg:venice-framework} assigns each spectral coordinate a width $b^\star_k$. Coordinates with the same width $b > 0$ form a tier of $d_b$ coordinates, and coordinates with $b^\star_k = 0$ are dropped. The admissible widths are $\mathcal{B}_+ = \{2, 4, 8\}$ for $R = 4$ and $\{1, 2, 4\}$ for $R \le 2$ (subsets of $\mathcal{B}$, Section~\ref{sec:eval:setup}), so the number of active tiers is $T \le 3$ by construction. On \wikifull\ at $R = 1$ (Table~\ref{tab:storage-and-loss-venice}), $1{,}998$ of the $3{,}072$ coordinates are dropped, $122$ keep $1$ bit, and the freed bits go to $523$ coordinates at $4$ bits and $429$ at $2$ bits. Each tier is encoded by an unmodified uniform $b$-bit instance of the base codec, where $m$ denotes the per-vector metadata bytes stored by that codec:
\begin{itemize}
    \item \textbf{\pq:}  splits the tier into sub-vectors of $8/b$ coordinates (a shorter last sub-vector takes any remainder) and stores one $1$-byte codeword ID ($256$ centroids) per sub-vector, yielding $\lceil d_b\, b / 8 \rceil$ code bytes and no per-vector metadata ($m = 0$).
    \item \textbf{Other codecs} (\eden, \rslm, \turboquant, \caq, \rabitq):  the rotated tier sub-vector is quantized at $b$ bits ($\lceil d_b\, b / 8 \rceil$ code bytes) plus the codec's per-vector metadata $m$ ($2$\,B scale; $8$\,B correction factors for \rabitq).
\end{itemize}

\paragraph{Per-vector storage cost.}
With every per-vector scalar stored in $f = 16$ bits ($2$\,B), a standalone codec costs $\lceil dR/8 \rceil + m$ bytes, and \venice\ costs
\begin{equation}
\label{eq:venice-bytes}
\text{Bytes}_{\venice}
= \underbrace{2}_{n_i} + \sum_{b \in \mathcal{B}_+,\, d_b > 0} \Big( \underbrace{\Big\lceil \frac{d_b\, b}{8} \Big\rceil}_{\text{tier codes}} + \underbrace{m}_{\text{tier metadata}} \Big),
\end{equation}
where $n_i = [\|z_{i,\mathcal{I}_+}\|]_f$ is the quantized active-coordinate norm (Algorithm~\ref{alg:venice-framework}, line~10). Since $\sum_{b \in \mathcal{B}_+} d_b\, b \le dR$, \venice\ adds $2 + (T-1)\,m$ metadata bytes over the standalone codec (up to byte-alignment in $\lceil d_b\, b / 8 \rceil$). Index-level state ($V$, $\nu$, $b^\star$, $s$, $\{R_b\}$, and \pq\ codebooks) is stored once per index.

\begin{figure*}[t]
    \centering
    \includegraphics[width=0.95\textwidth]{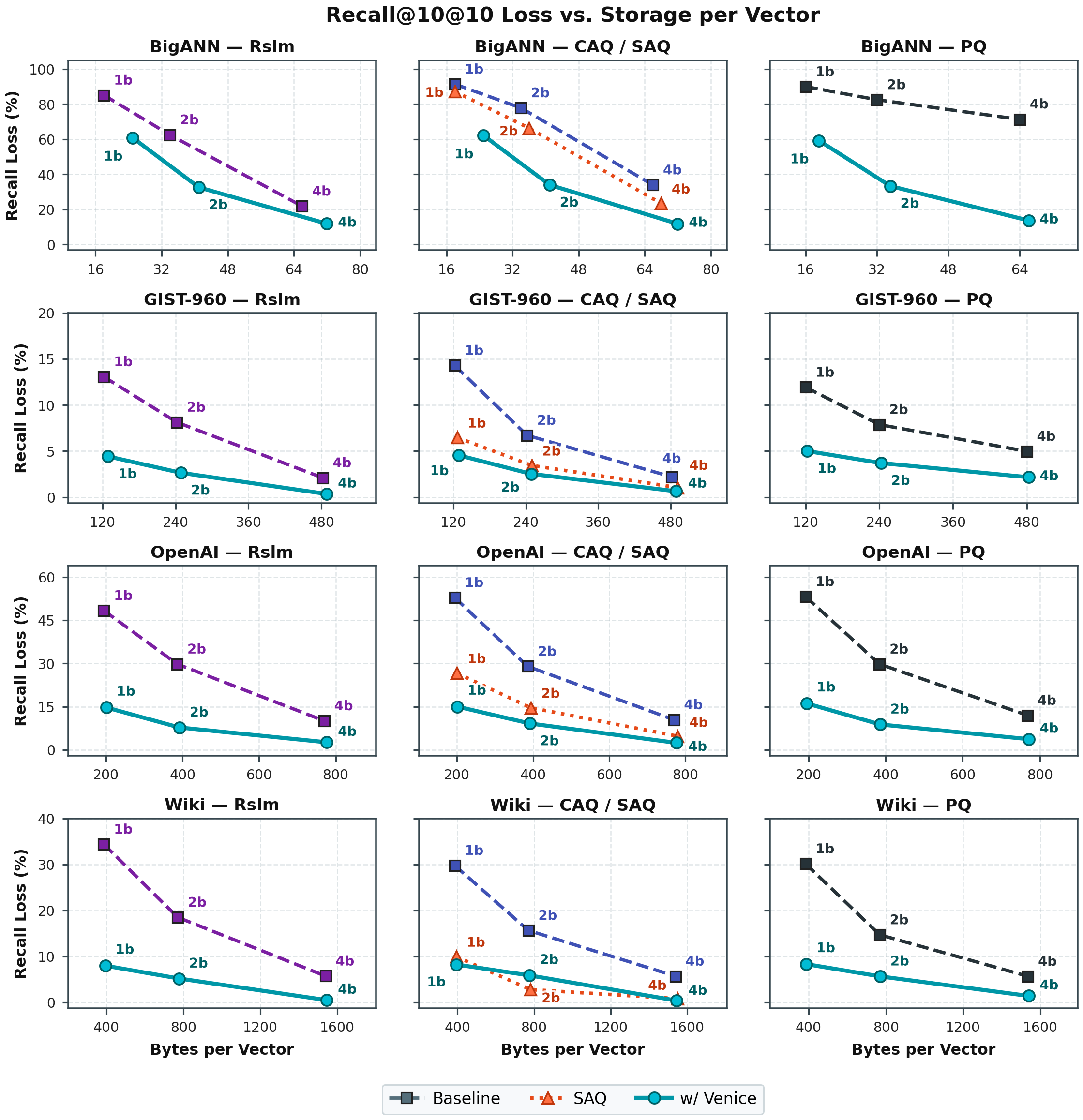}
    \caption{\textbf{Recall@10@10 loss vs.\ total bytes per vector} across \bigann, \gist, \openai, and \wikifull\ (rows) $\times$ \rslm, \caq, and \pq\ (columns) at $1$, $2$, and $4$ bits per dimension (subset of Table~\ref{tab:storage-and-loss-venice}). Squares: standalone codec; circles: with \venice; triangles (\caq\ column): standalone \saq.}
    \label{fig:pareto-storage}
\end{figure*}

\paragraph{Results.}
For $d \ge 960$ (Table~\ref{tab:storage-and-loss-venice}), \venice\ adds $0.20\%$--$2.50\%$ bytes for \pq, $0.46\%$--$5.74\%$ for \eden, \rslm, \turboquant, and \caq, and $1.23\%$--$14.84\%$ for \rabitq, while the loss drops by $51\%$--$93\%$ (Figures~\ref{fig:venice-res-4bit} and~\ref{fig:venice-res-2-1bit-recall1010}). On \bigann\ ($d = 128$) the fixed overhead weighs more ($3.1\%$--$79.2\%$), yet the loss still drops by $24\%$--$81\%$ across the three rates; overall, \venice lowers the loss in $87$ of $90$ settings (the exceptions are three codecs on the nearly isotropic \glove\ at $R = 4$). Figure~\ref{fig:pareto-storage} illustrates the resulting storage--accuracy Pareto curves across \bigann, \gist, \openai, and \wikifull\ for \rslm, \caq, and \pq, and includes standalone \saq for comparison. While \saq\ improves over standalone \caq, \caq\ with \venice\ outperforms \saq\ in $11$ of the $12$ plotted configurations ($13$ of $15$ overall, Figure~\ref{fig:venice-vs-saq})---winning at all three rates on \bigann, \gist, and \openai, and at $1$ and $4$ bits on \wikifull\ (where \saq\ leads only at $2$ bits)---while using $-5$ to $+3$\,B relative to \saq\ for $d \ge 960$.

\definecolor{ovhblue}{RGB}{30, 64, 175}
\definecolor{splitgray}{RGB}{55, 65, 81}
\providecommand{\ovh}[1]{\textcolor{ovhblue}{\textbf{#1}}}

\begin{table*}[tp]
\centering
\caption{\textbf{Total storage per vector in bytes (all metadata included), standalone codec $\rightarrow$ with \venice}, with the relative overhead (\ovh{$+\Delta\%$}). \textbf{Active Tiers} / \textcolor{splitgray}{\textbf{Bit Split}}: number of active tiers and of coordinates at $8$, $4$, $2$, $1$, $0$ bits. Per-vector codec metadata $m$: $0$\,B (\pq), $2$\,B (\eden, \rslm, \turboquant, \caq), $8$\,B (\rabitq); standalone bytes are $\lceil dR/8 \rceil + m$, \venice\ bytes follow equation~\ref{eq:venice-bytes}.}
\label{tab:storage-and-loss-venice}
\vspace{1.0mm}
{\normalsize
\setlength{\tabcolsep}{2.6pt}
\renewcommand{\arraystretch}{1.18}
\resizebox{\textwidth}{!}{
\begin{tabular}{l ccccc}
\toprule
\textbf{Method} & \begin{tabular}[c]{@{}c@{}}\textbf{\glove}\\[-1.0pt]{\small\textbf{($d{=}100$)}}\end{tabular} & \begin{tabular}[c]{@{}c@{}}\textbf{\bigann}\\[-1.0pt]{\small\textbf{($d{=}128$)}}\end{tabular} & \begin{tabular}[c]{@{}c@{}}\textbf{\gist}\\[-1.0pt]{\small\textbf{($d{=}960$)}}\end{tabular} & \begin{tabular}[c]{@{}c@{}}\textbf{\openai}\\[-1.0pt]{\small\textbf{($d{=}1536$)}}\end{tabular} & \begin{tabular}[c]{@{}c@{}}\textbf{\wikifull}\\[-1.0pt]{\small\textbf{($d{=}3072$)}}\end{tabular} \\
\midrule
\multicolumn{6}{c}{\textbf{4-Bit Quantization Regime ($R = 4$ bits/dim)}} \\
\midrule
\begin{tabular}[c]{@{}l@{}}\textbf{Active Tiers}\\[-0.5pt]\textcolor{splitgray}{\textbf{Bit Split}}\end{tabular} & \begin{tabular}[c]{@{}c@{}}\textbf{1~Tier}\\[-0.5pt]\textcolor{splitgray}{$\mathbf{4\text{b}}:100$}\end{tabular} & \begin{tabular}[c]{@{}c@{}}\textbf{3~Tiers}\\[-0.5pt]\textcolor{splitgray}{$\mathbf{8\text{b}}:8,\;\mathbf{4\text{b}}:104,$}\\[-0.5pt]\textcolor{splitgray}{$\mathbf{2\text{b}}:16$}\end{tabular} & \begin{tabular}[c]{@{}c@{}}\textbf{3~Tiers}\\[-0.5pt]\textcolor{splitgray}{$\mathbf{8\text{b}}:77,\;\mathbf{4\text{b}}:729,$}\\[-0.5pt]\textcolor{splitgray}{$\mathbf{2\text{b}}:154$}\end{tabular} & \begin{tabular}[c]{@{}c@{}}\textbf{3~Tiers}\\[-0.5pt]\textcolor{splitgray}{$\mathbf{8\text{b}}:158,\;\mathbf{4\text{b}}:1063,$}\\[-0.5pt]\textcolor{splitgray}{$\mathbf{2\text{b}}:314,\;\mathbf{0\text{b}}:1$}\end{tabular} & \begin{tabular}[c]{@{}c@{}}\textbf{3~Tiers}\\[-0.5pt]\textcolor{splitgray}{$\mathbf{8\text{b}}:1173,\;\mathbf{4\text{b}}:627,$}\\[-0.5pt]\textcolor{splitgray}{$\mathbf{2\text{b}}:198,\;\mathbf{0\text{b}}:1074$}\end{tabular} \\
\midrule
\textbf{\eden} & 52$\rightarrow$54 (\ovh{+3.85\%}) & 66$\rightarrow$72 (\ovh{+9.09\%}) & 482$\rightarrow$489 (\ovh{+1.45\%}) & 770$\rightarrow$777 (\ovh{+0.91\%}) & 1538$\rightarrow$1545 (\ovh{+0.46\%}) \\
\addlinespace[2.4pt]
\textbf{\rslm} & 52$\rightarrow$54 (\ovh{+3.85\%}) & 66$\rightarrow$72 (\ovh{+9.09\%}) & 482$\rightarrow$489 (\ovh{+1.45\%}) & 770$\rightarrow$777 (\ovh{+0.91\%}) & 1538$\rightarrow$1545 (\ovh{+0.46\%}) \\
\addlinespace[2.4pt]
\textbf{\turboquant} & 52$\rightarrow$54 (\ovh{+3.85\%}) & 66$\rightarrow$72 (\ovh{+9.09\%}) & 482$\rightarrow$489 (\ovh{+1.45\%}) & 770$\rightarrow$777 (\ovh{+0.91\%}) & 1538$\rightarrow$1545 (\ovh{+0.46\%}) \\
\addlinespace[2.4pt]
\textbf{\caq} & 52$\rightarrow$54 (\ovh{+3.85\%}) & 66$\rightarrow$72 (\ovh{+9.09\%}) & 482$\rightarrow$489 (\ovh{+1.45\%}) & 770$\rightarrow$777 (\ovh{+0.91\%}) & 1538$\rightarrow$1545 (\ovh{+0.46\%}) \\
\addlinespace[2.4pt]
\textbf{\pq} & 50$\rightarrow$52 (\ovh{+4.00\%}) & 64$\rightarrow$66 (\ovh{+3.13\%}) & 480$\rightarrow$483 (\ovh{+0.63\%}) & 768$\rightarrow$771 (\ovh{+0.39\%}) & 1536$\rightarrow$1539 (\ovh{+0.20\%}) \\
\addlinespace[2.4pt]
\textbf{\rabitq} & 58$\rightarrow$60 (\ovh{+3.45\%}) & 72$\rightarrow$90 (\ovh{+25.00\%}) & 488$\rightarrow$507 (\ovh{+3.89\%}) & 776$\rightarrow$795 (\ovh{+2.45\%}) & 1544$\rightarrow$1563 (\ovh{+1.23\%}) \\
\midrule
\multicolumn{6}{c}{\textbf{2-Bit Quantization Regime ($R = 2$ bits/dim)}} \\
\midrule
\begin{tabular}[c]{@{}l@{}}\textbf{Active Tiers}\\[-0.5pt]\textcolor{splitgray}{\textbf{Bit Split}}\end{tabular} & \begin{tabular}[c]{@{}c@{}}\textbf{3~Tiers}\\[-0.5pt]\textcolor{splitgray}{$\mathbf{4\text{b}}:2,\;\mathbf{2\text{b}}:94,$}\\[-0.5pt]\textcolor{splitgray}{$\mathbf{1\text{b}}:4$}\end{tabular} & \begin{tabular}[c]{@{}c@{}}\textbf{3~Tiers}\\[-0.5pt]\textcolor{splitgray}{$\mathbf{4\text{b}}:22,\;\mathbf{2\text{b}}:63,$}\\[-0.5pt]\textcolor{splitgray}{$\mathbf{1\text{b}}:42,\;\mathbf{0\text{b}}:1$}\end{tabular} & \begin{tabular}[c]{@{}c@{}}\textbf{3~Tiers}\\[-0.5pt]\textcolor{splitgray}{$\mathbf{4\text{b}}:203,\;\mathbf{2\text{b}}:426,$}\\[-0.5pt]\textcolor{splitgray}{$\mathbf{1\text{b}}:256,\;\mathbf{0\text{b}}:75$}\end{tabular} & \begin{tabular}[c]{@{}c@{}}\textbf{3~Tiers}\\[-0.5pt]\textcolor{splitgray}{$\mathbf{4\text{b}}:386,\;\mathbf{2\text{b}}:580,$}\\[-0.5pt]\textcolor{splitgray}{$\mathbf{1\text{b}}:368,\;\mathbf{0\text{b}}:202$}\end{tabular} & \begin{tabular}[c]{@{}c@{}}\textbf{3~Tiers}\\[-0.5pt]\textcolor{splitgray}{$\mathbf{4\text{b}}:1317,\;\mathbf{2\text{b}}:336,$}\\[-0.5pt]\textcolor{splitgray}{$\mathbf{1\text{b}}:204,\;\mathbf{0\text{b}}:1215$}\end{tabular} \\
\midrule
\textbf{\eden} & 27$\rightarrow$34 (\ovh{+25.93\%}) & 34$\rightarrow$41 (\ovh{+20.59\%}) & 242$\rightarrow$249 (\ovh{+2.89\%}) & 386$\rightarrow$392 (\ovh{+1.55\%}) & 770$\rightarrow$777 (\ovh{+0.91\%}) \\
\addlinespace[2.4pt]
\textbf{\rslm} & 27$\rightarrow$34 (\ovh{+25.93\%}) & 34$\rightarrow$41 (\ovh{+20.59\%}) & 242$\rightarrow$249 (\ovh{+2.89\%}) & 386$\rightarrow$392 (\ovh{+1.55\%}) & 770$\rightarrow$777 (\ovh{+0.91\%}) \\
\addlinespace[2.4pt]
\textbf{\turboquant} & 27$\rightarrow$34 (\ovh{+25.93\%}) & 34$\rightarrow$41 (\ovh{+20.59\%}) & 242$\rightarrow$249 (\ovh{+2.89\%}) & 386$\rightarrow$392 (\ovh{+1.55\%}) & 770$\rightarrow$777 (\ovh{+0.91\%}) \\
\addlinespace[2.4pt]
\textbf{\caq} & 27$\rightarrow$34 (\ovh{+25.93\%}) & 34$\rightarrow$41 (\ovh{+20.59\%}) & 242$\rightarrow$249 (\ovh{+2.89\%}) & 386$\rightarrow$392 (\ovh{+1.55\%}) & 770$\rightarrow$777 (\ovh{+0.91\%}) \\
\addlinespace[2.4pt]
\textbf{\pq} & 25$\rightarrow$28 (\ovh{+12.00\%}) & 32$\rightarrow$35 (\ovh{+9.38\%}) & 240$\rightarrow$243 (\ovh{+1.25\%}) & 384$\rightarrow$386 (\ovh{+0.52\%}) & 768$\rightarrow$771 (\ovh{+0.39\%}) \\
\addlinespace[2.4pt]
\textbf{\rabitq} & 33$\rightarrow$52 (\ovh{+57.58\%}) & 40$\rightarrow$59 (\ovh{+47.50\%}) & 248$\rightarrow$267 (\ovh{+7.66\%}) & 392$\rightarrow$410 (\ovh{+4.59\%}) & 776$\rightarrow$795 (\ovh{+2.45\%}) \\
\midrule
\multicolumn{6}{c}{\textbf{1-Bit Quantization Regime ($R = 1$ bit/dim)}} \\
\midrule
\begin{tabular}[c]{@{}l@{}}\textbf{Active Tiers}\\[-0.5pt]\textcolor{splitgray}{\textbf{Bit Split}}\end{tabular} & \begin{tabular}[c]{@{}c@{}}\textbf{2~Tiers}\\[-0.5pt]\textcolor{splitgray}{$\mathbf{2\text{b}}:6,\;\mathbf{1\text{b}}:88,$}\\[-0.5pt]\textcolor{splitgray}{$\mathbf{0\text{b}}:6$}\end{tabular} & \begin{tabular}[c]{@{}c@{}}\textbf{3~Tiers}\\[-0.5pt]\textcolor{splitgray}{$\mathbf{4\text{b}}:6,\;\mathbf{2\text{b}}:29,$}\\[-0.5pt]\textcolor{splitgray}{$\mathbf{1\text{b}}:46,\;\mathbf{0\text{b}}:47$}\end{tabular} & \begin{tabular}[c]{@{}c@{}}\textbf{3~Tiers}\\[-0.5pt]\textcolor{splitgray}{$\mathbf{4\text{b}}:53,\;\mathbf{2\text{b}}:224,$}\\[-0.5pt]\textcolor{splitgray}{$\mathbf{1\text{b}}:300,\;\mathbf{0\text{b}}:383$}\end{tabular} & \begin{tabular}[c]{@{}c@{}}\textbf{3~Tiers}\\[-0.5pt]\textcolor{splitgray}{$\mathbf{4\text{b}}:89,\;\mathbf{2\text{b}}:394,$}\\[-0.5pt]\textcolor{splitgray}{$\mathbf{1\text{b}}:392,\;\mathbf{0\text{b}}:661$}\end{tabular} & \begin{tabular}[c]{@{}c@{}}\textbf{3~Tiers}\\[-0.5pt]\textcolor{splitgray}{$\mathbf{4\text{b}}:523,\;\mathbf{2\text{b}}:429,$}\\[-0.5pt]\textcolor{splitgray}{$\mathbf{1\text{b}}:122,\;\mathbf{0\text{b}}:1998$}\end{tabular} \\
\midrule
\textbf{\eden} & 15$\rightarrow$19 (\ovh{+26.67\%}) & 18$\rightarrow$25 (\ovh{+38.89\%}) & 122$\rightarrow$129 (\ovh{+5.74\%}) & 194$\rightarrow$201 (\ovh{+3.61\%}) & 386$\rightarrow$394 (\ovh{+2.07\%}) \\
\addlinespace[2.4pt]
\textbf{\rslm} & 15$\rightarrow$19 (\ovh{+26.67\%}) & 18$\rightarrow$25 (\ovh{+38.89\%}) & 122$\rightarrow$129 (\ovh{+5.74\%}) & 194$\rightarrow$201 (\ovh{+3.61\%}) & 386$\rightarrow$394 (\ovh{+2.07\%}) \\
\addlinespace[2.4pt]
\textbf{\turboquant} & 15$\rightarrow$19 (\ovh{+26.67\%}) & 18$\rightarrow$25 (\ovh{+38.89\%}) & 122$\rightarrow$129 (\ovh{+5.74\%}) & 194$\rightarrow$201 (\ovh{+3.61\%}) & 386$\rightarrow$394 (\ovh{+2.07\%}) \\
\addlinespace[2.4pt]
\textbf{\caq} & 15$\rightarrow$19 (\ovh{+26.67\%}) & 18$\rightarrow$25 (\ovh{+38.89\%}) & 122$\rightarrow$129 (\ovh{+5.74\%}) & 194$\rightarrow$201 (\ovh{+3.61\%}) & 386$\rightarrow$394 (\ovh{+2.07\%}) \\
\addlinespace[2.4pt]
\textbf{\pq} & 13$\rightarrow$15 (\ovh{+15.38\%}) & 16$\rightarrow$19 (\ovh{+18.75\%}) & 120$\rightarrow$123 (\ovh{+2.50\%}) & 192$\rightarrow$195 (\ovh{+1.56\%}) & 384$\rightarrow$388 (\ovh{+1.04\%}) \\
\addlinespace[2.4pt]
\textbf{\rabitq} & 21$\rightarrow$31 (\ovh{+47.62\%}) & 24$\rightarrow$43 (\ovh{+79.17\%}) & 128$\rightarrow$147 (\ovh{+14.84\%}) & 200$\rightarrow$219 (\ovh{+9.50\%}) & 392$\rightarrow$412 (\ovh{+5.10\%}) \\
\bottomrule
\end{tabular}
}
}
\end{table*}

\clearpage

\section{The High-Resolution Law Suffices: Allocation with the Actual Quantizer Distortion}
\label{app:distortion}

Pillar~II allocates the bit budget with the high-resolution distortion law: a coordinate of weight $w_k$ quantized with $b_k$ bits contributes $w_k\,\psi(b_k)$ to the retrieval distortion, where $\psi(b)=2^{-2b}$ is the distortion per unit weight at $b$ bits (Section~4.2). At low bit rates this law is only approximate: averaged over datasets, the measured normalized distortion of \rslm{} is $0.376$, $0.111$ and $0.0083$ at 1, 2 and 4 bits, whereas the law predicts $0.25$, $0.0625$ and $0.0039$. This section compares the law with an allocation based on the actual distortion of each base codec at budgets $R\in\{1,2,4\}$, and shows that the approximation has negligible practical consequence: the average recall of \venice{} remains essentially unchanged.

\paragraph{Distortion-aware allocation.}
As a reference, we consider a calibrated variant of Pillar~II that uses the actual distortion of the base codec $Q$. For every codec and dataset, we measure on a validation split its normalized distortion $\hat\psi_Q(b)=\mathbb E\|u-Q_b(u)\|^2/\mathbb E\|u\|^2$ at each bit-width $b\in\mathcal B$, where $u$ denotes standardized, decorrelated and rotated inputs that approximate those seen by the tiers of \venice. Both allocations then minimize $\sum_k w_k\,\psi(b_k)$ subject to $\sum_k b_k\le Rd$ with the same exact solver (dynamic programming over the admissible tiers), using $\psi(b)=2^{-2b}$ for \venice and $\psi=\hat\psi_Q$ for the distortion-aware allocation.\footnote{Tiers smaller than a codec's minimum block size are removed and the program re-solved, for both variants. With the discretization used in our main experiments, the recall loss of \venice is $0.35$ points higher than with the exact solver on average, an effect of the solver rather than of the curve.} All other components of \venice are unchanged, and both variants use at most the storage of the base codec. We evaluate six codecs, five datasets and $R\in\{1,2,4\}$ bits ($90$ configurations) on the query set, with 95\% confidence intervals from a paired bootstrap over
queries, conditional on the configurations.

\begin{figure}[h]
\centering
\includegraphics[width=0.9\linewidth]{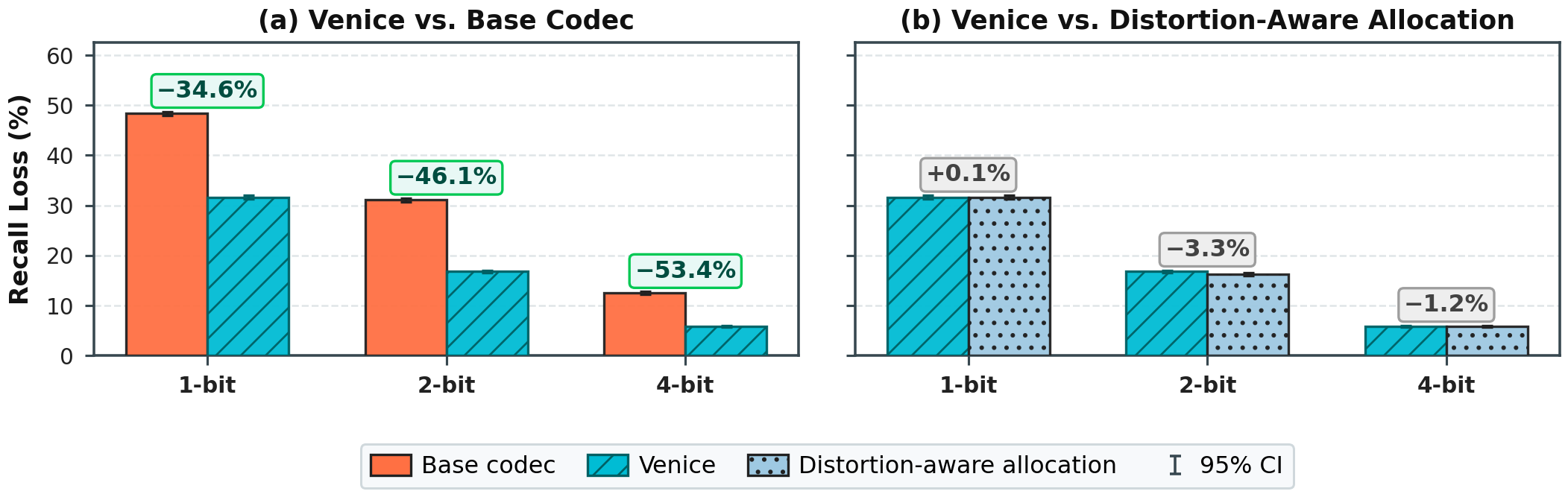}
\caption{Mean recall loss ($1-$Recall@10@10, \%) over the 30 configurations of each bit budget; error bars are per-method 95\% CIs. Badges: relative change of the mean recall loss (a)~of \venice with respect to the base codec and (b)~of the distortion-aware allocation with respect to \venice; negative values denote a lower loss.}
\label{fig:actual_distortion}
\end{figure}

\paragraph{Results.}
\venice reduces the mean recall loss of the base codecs by $34.6\%$, $46.1\%$ and $53.4\%$ at 1, 2 and 4 bits (Figure~\ref{fig:actual_distortion}a). Using the measured distortion instead of the law changes the mean recall loss of \venice by $+0.1\%$, $-3.3\%$ and $-1.2\%$, respectively (Figure~\ref{fig:actual_distortion}b). The changes at 1 and 4 bits are not statistically significant (95\% CIs $[-0.5,+0.7]\%$ and $[-2.6,+0.2]\%$). At 2 bits the change is statistically significant but small: the mean recall loss decreases from $16.8\%$ to $16.2\%$, i.e.\ by $0.55$ points, about 26 times less than the $14.3$-point reduction obtained by \venice itself. Individual configurations vary in both directions (by at most $5.8$ points,  largest at 1 bit).

\paragraph{Why the high-resolution law suffices.}
By Remark~\ref{rem:app:beyond_law}, for any strictly decreasing curve $\psi$ shared by all coordinates, every optimal allocation never assigns fewer bits to a larger weight, and any pruned coordinates are those of smallest weight; a more accurate curve therefore only shifts the tier boundaries along this ordering (possibly emptying a tier). Moreover, the distortion-aware allocation requires calibrating every base codec at every bit-width on each dataset, whereas the closed-form law is training-free and codec-agnostic.

\clearpage

\section{Sensitivity to Calibration Sample Size}
\label{app:calib}

\begin{figure}[h]
\centering
\includegraphics[width=0.9\linewidth]{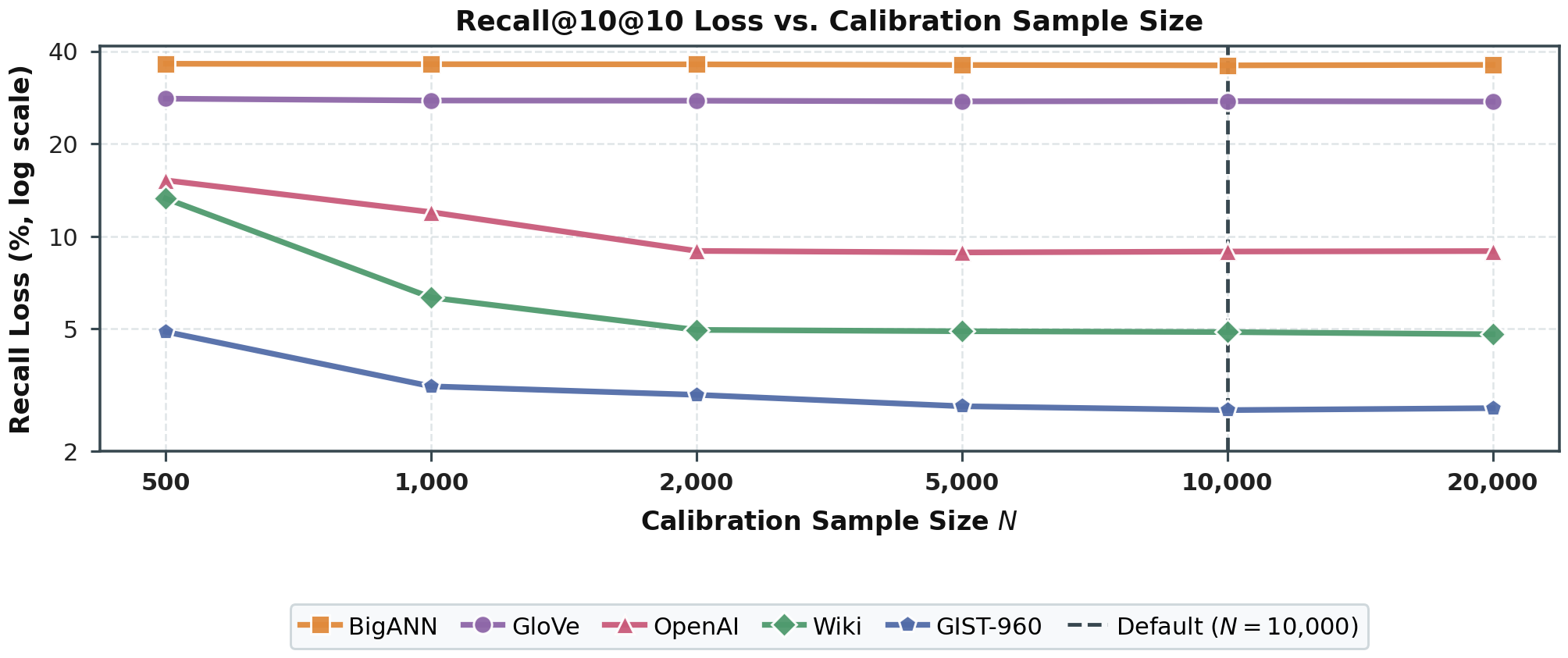}
\caption{Recall@10@10 loss (\%) of \venice vs.\ calibration sample size $N$ (average
over six codecs and 4, 2 and 1 bits; log $y$-scale). The dashed line marks the
default $N=10{,}000$.}
\label{fig:calib}
\end{figure}

\venice estimates its data-dependent quantities from a calibration sample of $N$ database vectors; by default $N=10^4$. We recalibrate \venice on random subsets of $N\in\{500,\, 1{,}000,\, 2{,}000,\, 5{,}000,\, 10{,}000,\, 20{,}000\}$ vectors, keep the evaluation unchanged ($500$ queries, Recall@10@10 Loss), and average the recall loss over the six codecs and $4$, $2$ and $1$ bits (Figure~\ref{fig:calib}).
The recall loss plateaus from $N\approx2{,}000$ on all five datasets: from $N=2{,}000$ to $20{,}000$ it changes by at most $0.33\%$ (at most $0.14\%$ from $5{,}000$ to $20{,}000$), and at $N=10{,}000$ it is within $0.1\%$ of the reported values on every dataset. Smaller samples increase the recall loss mildly on \glove and \bigann (at most $0.5\%$ at $N=500$) and more markedly in higher dimension (\wiki, $d=3072$: $13.26\%$ at $N=500$ and $6.32\%$ at $N=1{,}000$ vs.\ $4.88\%$ at $N=10{,}000$; \openai: $15.20\%$ vs.\ $8.92\%$; \gist: $4.89\%$ vs.\ $2.72\%$). $N=10{,}000$ is thus a good compromise: it lies well inside the plateau on all datasets (at least $2\times$ its onset and more than $3d$ for the largest $d=3072$) and doubling it brings no gain.

\vspace{20pt}

\clearpage

\section{Query Distribution Shift and Score-Margin Geometry}
\label{app:query-shift}

Section~\ref{sec:formulation:retrieval-distortion} formulates retrieval distortion as the $H$-weighted quadratic form $\mathcal{L}(e) = \mathbb{E}_q[\langle q, e\rangle^2] = e^\top H e$ with $H = \mathbb{E}_q[qq^\top]$, and estimates $H$ offline from the indexed collection via $\widehat{H} = \frac{1}{|X|}\sum_{x\in X} xx^\top$. This raises two natural questions: (i)~how sensitive is \textsc{Venice} when test queries depart from the collection distribution ($\mathcal{D}_q \neq \mathcal{D}_x$, so $H_q \neq H_x$), and (ii)~how does quadratic inner-product distortion translate into discrete top-$k$ ranking errors across collections with very different geometries?

\paragraph{Matched document-query control ($H_q = H_x$) versus real benchmark queries ($H_q \neq H_x$).}
Standard retrieval benchmarks do not satisfy $\mathcal{D}_q = \mathcal{D}_x$: as summarized in Table~\ref{tab:query-shift-summary}, the real test query sets exhibit substantial mean shift relative to the indexed documents ($\cos(\mu_q,\mu_x) = 0.16$ on \textsc{GloVe} and $0.78$ on \textsc{Wiki}) as well as second-moment spectral differences (for instance, on \textsc{OpenAI}, real queries place $19.0\%$ of their energy in the top-$10$ document principal components versus $24.6\%$ for documents; on \textsc{GIST-960}, $43.0\%$ versus $46.6\%$). Consequently, our primary results in Section~5.2 already evaluate \textsc{Venice} under natural query--database distribution shift.

\begin{figure}[h]
  \centering
  \includegraphics[width=0.95\textwidth]{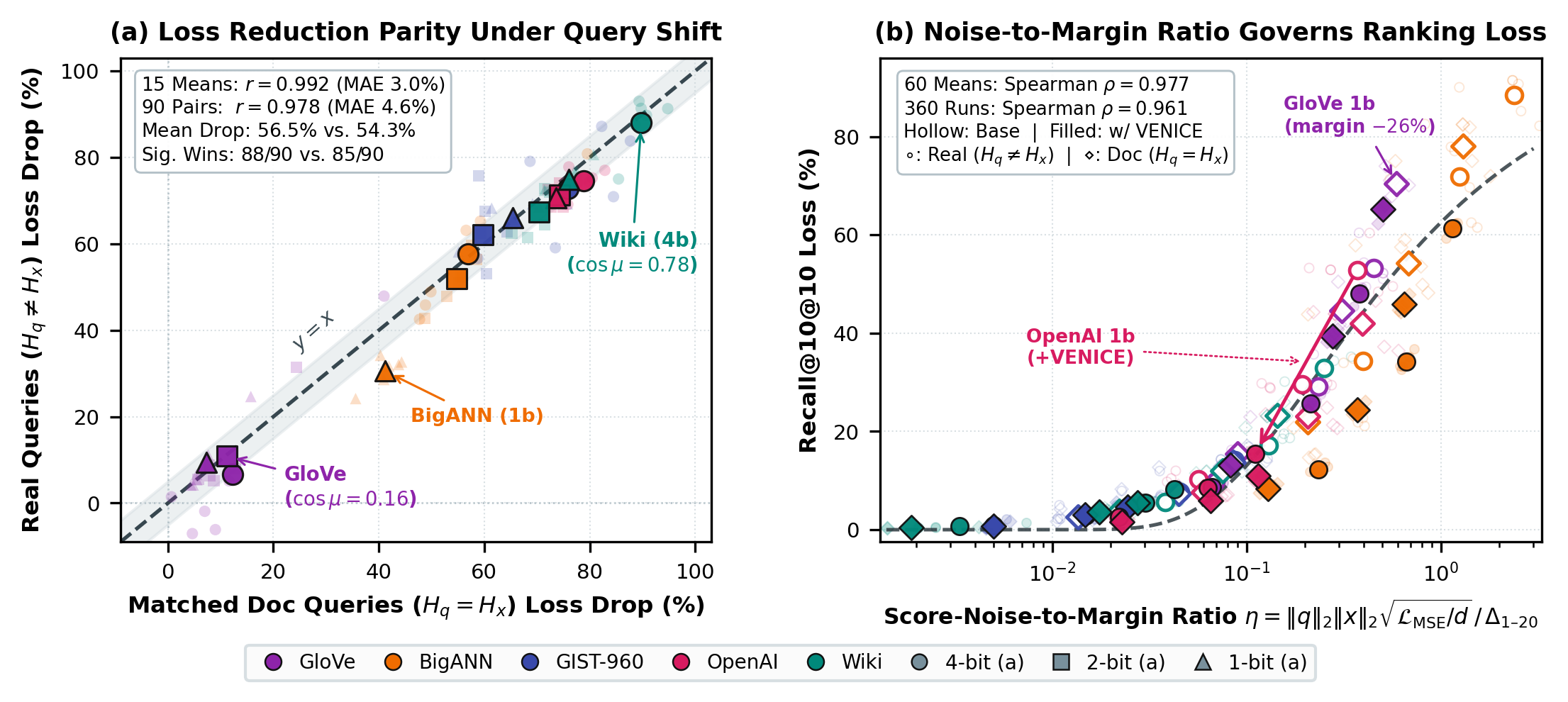}
  \caption{\textbf{Robustness to Query Distribution Shift and Link to Top-$k$ Ranking Loss} across all five benchmarks, three bit budgets, and six base codecs.
  \textbf{(a)} Relative $\mathrm{Recall}@10@10$ loss reduction achieved by \textsc{Venice} on standard out-of-distribution benchmark \emph{Real Queries} versus held-out in-distribution \emph{Document Queries}.
  \textbf{(b)} Recall loss collapses onto a single monotonic curve governed by the parameter-free score-noise-to-margin ratio.}
  \label{fig:query-shift}
\end{figure}

To establish an exact matched-distribution control where $H_q = H_x$ holds by construction, we sample $500$ vectors uniformly at random from each collection ($q \sim \mathcal{D}_x$), remove them from the database so self-matches cannot occur, compute exact full-precision top-$k$ inner-product ground truth over the remaining collection, and evaluate all six base codecs at $4$, $2$, and $1$ bits per dimension ($90$ codec--collection--rate pairs per query distribution). Because raw recall gains ($\mathrm{Recall}_{\textsc{Venice}} - \mathrm{Recall}_{\mathrm{Base}}$) are bounded above by $100\% - \mathrm{Recall}_{\mathrm{Base}}$ when baseline recall approaches $100\%$, comparing our primary metric---relative recall-loss reduction $( \mathrm{Loss}_{\mathrm{Base}} - \mathrm{Loss}_{\textsc{Venice}} ) / \mathrm{Loss}_{\mathrm{Base}}$---isolates \textsc{Venice}'s effectiveness from baseline ceiling effects. Across all $90$ pairs (Figure~\ref{fig:query-shift}a and Table~\ref{tab:query-shift-summary}), \textsc{Venice} reduces $\mathrm{Recall}@10@10$ loss by $56.5\%$ on matched document queries ($88/90$ pairs with strictly positive $95\%$ paired bootstrap confidence intervals) versus $54.3\%$ on real queries ($85/90$ significant pairs), with Pearson correlation $r = 0.992$ ($\mathrm{MAE} = 3.0$ percentage points) across the $15$ collection--rate means and $r = 0.978$ ($\mathrm{MAE} = 4.6$ points) across all $90$ individual codec pairs. Because \textsc{Venice} aligns the representation with the dominant semantic subspace of the collection, any query workload whose relevant items lie in that subspace benefits nearly identically without requiring query samples at indexing time.

\paragraph{Connecting quadratic distortion to top-$k$ recall via the score-noise-to-margin ratio.}
Reconstruction error $\mathcal{L}_{\mathrm{MSE}}$ alone cannot compare recall across workloads: at $2$ bits, standalone codecs incur similar $\mathcal{L}_{\mathrm{MSE}} \approx 0.08\text{--}0.12$ across benchmarks, yet $\mathrm{Recall}@10@10$ loss spans $7.7\%$ (\textsc{GIST-960}) to $71.9\%$ (\textsc{BigANN}).

Because quantized inner products $\widehat{s}_i = \langle q, x_i\rangle - \langle q, e_i\rangle$ invert candidate $i$ and distractor $j$ only when score noise $\langle q, e_i - e_j\rangle$ exceeds their exact score gap $s_i - s_j$, rank-swap probability is governed by the per-vector RMS score perturbation $\sqrt{\mathbb{E}_q[\langle q, e\rangle^2]} = \sqrt{e^\top H e}$ relative to the score margin---directly linking the $H$-weighted distortion of Section~\ref{sec:formulation:retrieval-distortion} to top-$k$ ranking errors. Evaluating the numerator via its isotropic scale $\sigma_{\mathrm{score}} = \|q\|_2\|x\|_2\sqrt{\mathcal{L}_{\mathrm{MSE}}/d}$ against the exact score margin across the $2k{=}20$ boundary neighborhood defines the parameter-free ratio:

\begin{equation}
  \eta \;\triangleq\; \frac{\sigma_{\mathrm{score}}}{\Delta_{1\text{--}20}}
  \;=\; \frac{\|q\|_2 \|x\|_2 \sqrt{\mathcal{L}_{\mathrm{MSE}} / d}}{\Delta_{1\text{--}20}},
  \qquad
  \Delta_{1\text{--}20} \triangleq \mathbb{E}_q\!\big[\langle q, x_{(1)}\rangle - \langle q, x_{(20)}\rangle\big].
  \label{eq:noise-to-margin}
\end{equation}
Plotting $1 - \mathrm{Recall}@10@10$ against $\eta$ with \emph{no} fitted parameters collapses all $360$ evaluations across collections, rates, codecs, and both query distributions onto a single monotonic curve (Figure~\ref{fig:query-shift}b; Spearman $\rho = 0.961$ across $360$ runs, $\rho = 0.977$ across $60$ means), transitioning smoothly from near-zero loss ($\eta \lesssim 0.03$) through a steep rank-swap cliff ($0.1 \lesssim \eta \lesssim 0.5$) to saturation ($\eta \gtrsim 1$).

\paragraph{Separating query-workload difficulty from quantization quality.}
Figure~\ref{fig:query-shift}b separates two effects confounded in raw recall tables: changing the query distribution leaves $\mathcal{L}_{\mathrm{MSE}}$ nearly unchanged and shifts only the denominator $\Delta_{1\text{--}20}$ along the curve---widening margins on \textsc{BigANN} ($+79\%$) and \textsc{Wiki} ($+76\%$) to lower baseline loss, while compressing \textsc{GloVe}'s margin by $26\%$ via shared mean alignment to raise loss for all codecs alike.
Conversely, at any fixed margin $\Delta_{1\text{--}20}$, wrapping a codec with \textsc{Venice} minimizes the $H$-weighted score variance $e^\top H e$---concentrating bits on high-variance principal axes so that $\sigma_{\mathrm{score}}$ contracts by $2\times$ to $10\times$ across anisotropic collections, pulling base quantizers out of the steep transition cliff and into the low-loss regime under both matched and shifted query distributions.

\begin{table}[h]
\centering
\caption{\textbf{Robustness of \textsc{Venice} to Query--Database Distribution Shift.} Comparison between held-out in-distribution \emph{Document Queries} ($q \sim \mathcal{D}_x$, matched second moment $H_q = H_x$) and standard benchmark \emph{Real Queries} ($q \sim \mathcal{D}_q \neq \mathcal{D}_x$). $\tilde{\Delta}_{1\text{--}20} = \Delta_{1\text{--}20}/(\|q\|_2\|x\|_2)$ denotes the normalized exact top-$1$-to-top-$20$ score margin. Entries report macro-averaged $\mathrm{Recall}@10@10$ ($\mathrm{Base} \to \text{w/ \textsc{Venice}}$) and relative recall loss reduction across $1, 2, 4$ bits and all six base codecs ($18$ runs per cell; $90$ total).}
\label{tab:query-shift-summary}
\vspace{1mm}
{\footnotesize
\setlength{\tabcolsep}{4.2pt}
\renewcommand{\arraystretch}{1.05}
\resizebox{\textwidth}{!}{
\begin{tabular}{l r c c c cc cc}
\toprule
& & \textbf{Mean Shift} & \textbf{Top-10 PC Energy} & \textbf{Margin $\tilde{\Delta}_{1\text{--}20}$} & \multicolumn{2}{c}{\textbf{Matched Doc Queries ($H_q = H_x$)}} & \multicolumn{2}{c}{\textbf{Real Queries ($H_q \neq H_x$)}} \\
\cmidrule(lr){6-7} \cmidrule(lr){8-9}
\textbf{Dataset} & $d$ & $\cos(\mu_q, \mu_x)$ & (Real / Doc) & (Real $\to$ Doc) & Base $\to$ \textsc{Venice} & Loss Drop & Base $\to$ \textsc{Venice} & Loss Drop \\
\midrule
\textsc{GloVe} & 100 & 0.16 / 1.00 & 27.8\% / 18.9\% & 0.149 $\to$ 0.110 (-26\%) & 56.5 $\to$ \textbf{60.7} & \textbf{$-$10.3\%} & 69.2 $\to$ \textbf{72.5} & \textbf{$-$8.9\%} \\
\textsc{BigANN} & 128 & 1.00 / 1.00 & 52.7\% / 52.1\% & 0.021 $\to$ 0.037 (+79\%) & 48.5 $\to$ \textbf{73.8} & \textbf{$-$51.0\%} & 35.1 $\to$ \textbf{64.0} & \textbf{$-$46.7\%} \\
\textsc{GIST-960} & 960 & 0.99 / 0.99 & 43.0\% / 46.6\% & 0.189 $\to$ 0.192 (+2\%) & 92.1 $\to$ \textbf{97.2} & \textbf{$-$67.0\%} & 91.8 $\to$ \textbf{97.2} & \textbf{$-$67.0\%} \\
\textsc{OpenAI} & 1536 & 0.99 / 1.00 & 19.0\% / 24.6\% & 0.034 $\to$ 0.032 (-7\%) & 75.7 $\to$ \textbf{93.8} & \textbf{$-$75.5\%} & 69.1 $\to$ \textbf{91.1} & \textbf{$-$72.2\%} \\
\textsc{Wiki} & 3072 & 0.78 / 1.00 & 13.3\% / 11.9\% & 0.040 $\to$ 0.070 (+76\%) & 87.0 $\to$ \textbf{96.8} & \textbf{$-$78.7\%} & 81.4 $\to$ \textbf{95.2} & \textbf{$-$76.8\%} \\
\midrule
\textbf{Overall (90 pairs)} & --- & --- & --- & --- & 71.98 $\to$ \textbf{84.48} & \textbf{$-$56.5\%} (88/90 sig.) & 69.33 $\to$ \textbf{84.02} & \textbf{$-$54.3\%} (85/90 sig.) \\
\bottomrule
\end{tabular}}}
\end{table}

\vspace{20pt}

\clearpage

\section{Query Latency and Encoding Cost}
\label{app:latency}

We measure end-to-end query latency, including all query preprocessing, for two codec families, each
with the authors' reference implementation: RaBitQ~\citep{gao2025erabitq}, whose query rotation is a
fast Hadamard-based $O(d\log d)$ transform, and CAQ/SAQ~\citep{li2025saq}, the closest algorithm to
VENICE.

\paragraph{Setup.}
\emph{RaBitQ}: the official RaBitQ-Library (v0.3.4) as an exhaustive scan (IVF with one cluster), with
its own query rotation, FastScan estimates, error-bound pruning and refinement.
\emph{CAQ/SAQ}: the official SAQ library with its own index and search. 
For VENICE, query preprocessing is the projection onto the $m\le d$ active coordinates, with the tier
rotations fused into a single int8 matrix, plus the per-tier lookup tables. All timings use one thread
on an AMD Rome CPU (AVX2), 64 queries, top-10, and the median of repeated runs. 

\begin{figure}[b]
  \centering
  \includegraphics[width=0.95\linewidth]{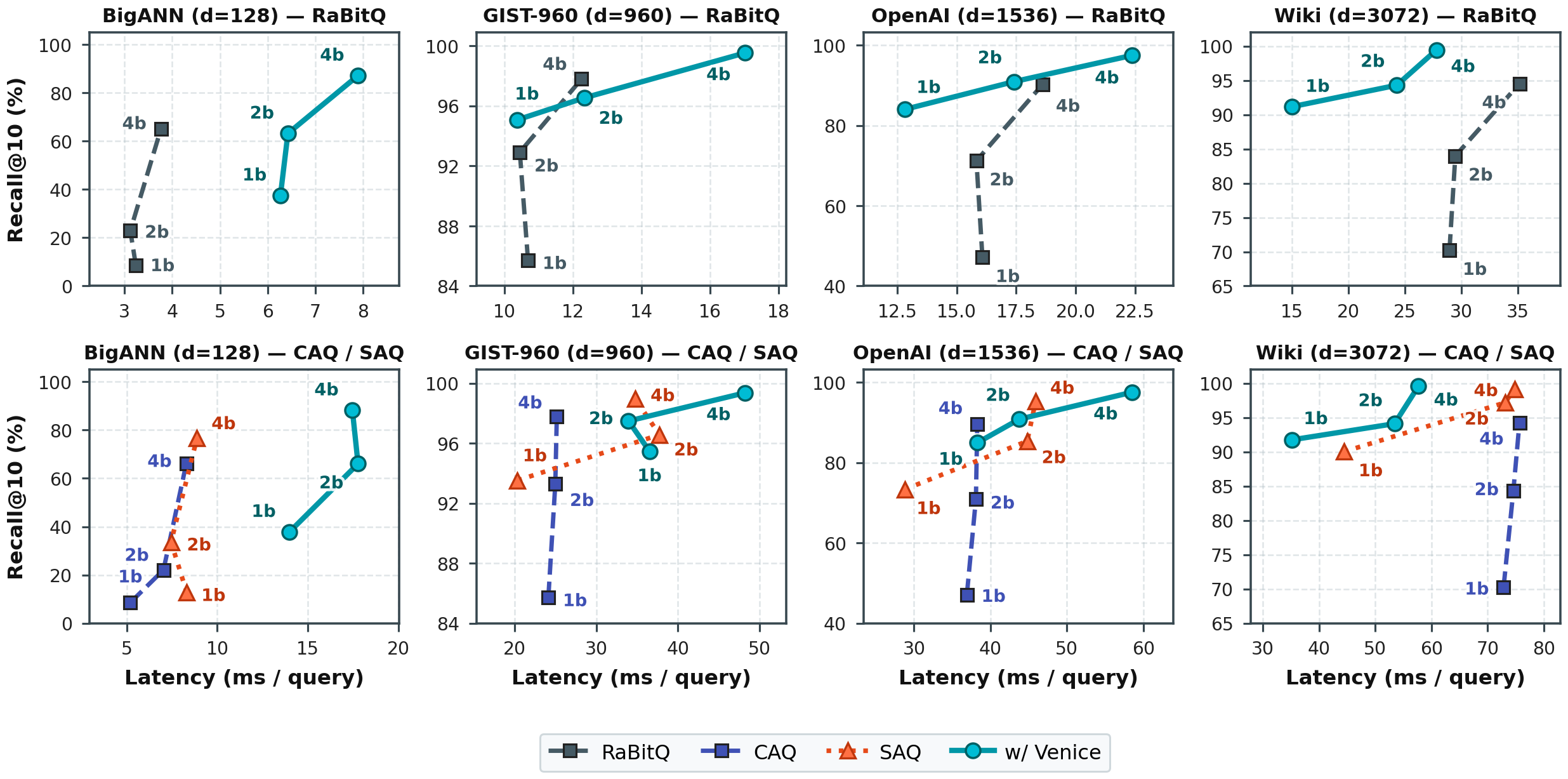}
  \caption{Recall@10@10 vs.\ end-to-end query latency for an exhaustive scan of $N=10^6$ vectors. 
  Top: RaBitQ with and without VENICE. Bottom: CAQ, SAQ and CAQ wrapped
  by VENICE.}
  \label{fig:latency-1m}
\end{figure}

\begin{figure}
  \centering
  \includegraphics[width=0.95\linewidth]{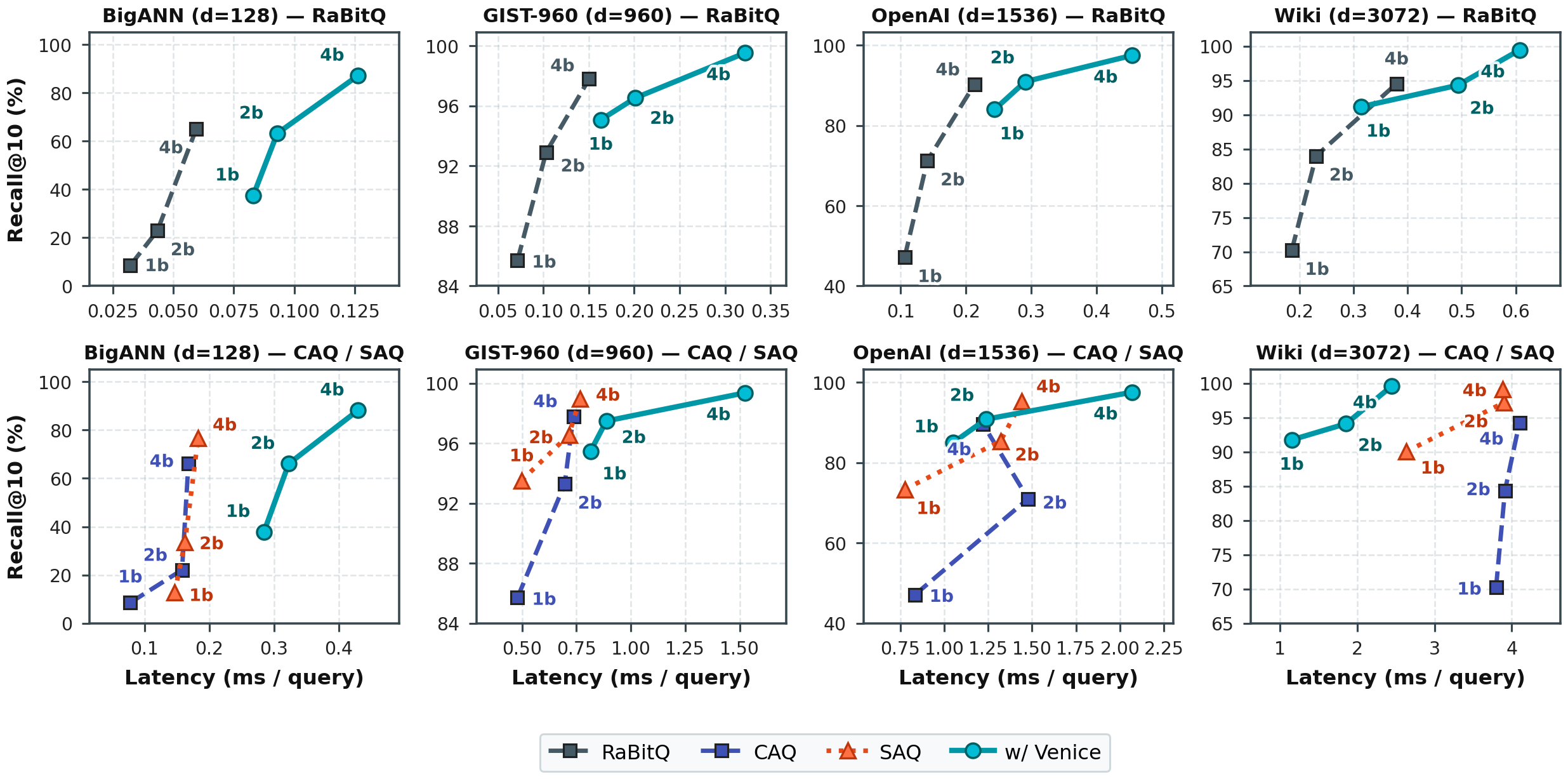}
  \caption{Same as Figure~\ref{fig:latency-1m} for $N=10^4$ vectors, a typical candidate-list size
  behind an IVF or graph index, where fixed per-query costs dominate.}
  \label{fig:latency-10k}
\end{figure}

\paragraph{Recall versus latency.}
On high-dimensional embeddings (\textsc{Wiki}, \textsc{OpenAI}), the VENICE curves lie above the
baselines (Figures~\ref{fig:latency-1m} and~\ref{fig:latency-10k}). VENICE reaches the same recall at
half the rate and prunes dimensions, so its scan is shorter. At $N=10^6$ and matched recall, VENICE is
$1.5$--$2\times$ faster than RaBitQ and CAQ on \textsc{Wiki}, and $1.2\times$ faster than RaBitQ and SAQ
on \textsc{OpenAI}. At $N=10^4$ the query projection becomes a larger part of the cost and VENICE is slower than RaBitQ, but still faster than CAQ and SAQ on \textsc{Wiki}, which rotate every query densely. 
On low-dimensional \textsc{BigANN},
VENICE is about $2\times$ slower. This is an artifact of the reference base codecs, which often only have vector-optimized code for segments whose length is a multiple of 64: VENICE's tiers have arbitrary lengths (e.g.\ 8, 104 and 16
dimensions at 4 bits).

\paragraph{Cost of the query projection.}
An initial dense $O(d^2)$ query rotation is not specific to VENICE. EDEN, RaBitQ and TurboQuant were introduced
with a dense random (Haar) rotation, and only more recent implementations replaced it with an
$O(d\log d)$ randomized Hadamard transform; the CAQ and SAQ reference implementations still apply a
dense random rotation, per segment, to every query. VENICE's projection costs $O(md)$, with $m\le d$
active coordinates and the tier rotations fused into one int8 matrix. In VENICE+RaBitQ it takes
10--40\% of the query time at $N=10^4$, growing with $d$, but at most 2.5\% at $N=10^6$.

\paragraph{Encoding cost.}
Training (estimating $\boldsymbol{H}$ from $10^4$ vectors, its eigendecomposition and the
water-filling allocation) takes 4--6\,s once. Building a $10^6$-vector index with 24 threads in the SAQ
library takes 8--28\,s for VENICE+CAQ on \gist and \openai, comparable to CAQ
(13--28\,s) and \saq (12--22\,s), and 16--32\,s on \wiki, $2.5$--$5.8\times$ faster than CAQ and
SAQ (72--111\,s), because pruned dimensions are never encoded.

\clearpage

\section{\venice vs.\ \saq on \caq: Pillar-by-Pillar Comparison}
\label{app:eval:ablation_saq}

\saq~\citep{li2025saq} is a standalone codec built around \caq, whereas \venice is a framework that wraps any base quantizer unchanged; wrapping \caq with \venice therefore compares the two constructions around the same quantizer.
The components of \saq each have a \venice counterpart, and differ as follows:
\begin{itemize}
    \item \textbf{Decorrelation.} \saq uses the PCA basis of the centered data, i.e.\ the eigenbasis $\mV_{\mSigma}$ of $\mSigma=\mH-\vmu\vmu^\top$; Pillar~I uses the eigenbasis of $\mH$ and then subtracts the rotated mean (\Secref{sec:venice:decorrelation}). When $\vmu\neq\vzero$, $\mV_{\mSigma}$ leaves rank-one cross-talk in $\mH$ (Remark~\ref{rem:app:h-vs-sigma}).
    \item \textbf{Allocation.} \saq runs a DP over segments aligned to multiples of $64$ dimensions, with one rate per segment; Pillar~II assigns rates per coordinate by reverse water-filling, in closed form (\Propref{prop:reverse-waterfilling}). A common rate on a block $S$ of unequal weights costs up to a factor $\mathrm{AM}(w_S)/\mathrm{GM}(w_S)$ over the optimum (\Propref{prop:transform-coding-gain}), and at $d\le128$ \saq has at most two segments.
    \item \textbf{Rotation.} \saq rotates each unscaled segment, so the Hessian block $\mLambda_S$, diagonal but not a multiple of the identity, becomes $\mR_S\mLambda_S\mR_S^\top$ with non-zero off-diagonal entries; Pillar~III first rescales by $\lambda_k^{1/2}$, so each tier block is the identity and the rotation is an isometry of the loss (\Propref{prop:tier-isometry}).
    \item \textbf{Norm.} \saq keeps only \caq's per-segment scale $s_{i,s}=\|\vo_{i,s}\|_2^2/\langle\vo_{i,s},\vo_{a,i,s}\rangle$, which reconstructs each segment with norm $\|\vo_{i,s}\|_2/\cos(\vo_{i,s},\vo_{a,i,s})\ge\|\vo_{i,s}\|_2$ and drops $0$-bit segments; Pillar~IV restores one norm per vector (\Secref{sec:venice:norm}).
\end{itemize}

Table~\ref{tab:meta_ablation_caq_saq} reports both constructions and, for each pair of counterparts, the change in recall when the component is removed from its own pipeline.
\caq + \venice outperforms \saq in $13$ of $15$ configurations, by $2.9$, $7.6$, and $8.6$ points on average at $4$, $2$, and $1$ bits.

\begin{enumerate}
    \item \textbf{Decorrelation and allocation.}
    On high-dimensional embeddings (\openai, $d{=}1536$; \wikifull, $d{=}3072$), which offer $24$ and $48$ candidate $64$-dimension blocks, removing decorrelation or allocation hurts both constructions ($-15.1$ to $-26.7$ points at $1$ bit).
    On \bigann ($d{=}128$), \saq's $64$-dimension alignment permits at most two segments: DP allocation and PCA contribute only $3.3$ and $3.5$ points to \saq at $1$ bit ($9.6$ and $10.2$ at $2$ bits), whereas \venice's water-filling and decorrelation contribute $17.4$ and $16.8$ points ($18.7$ and $16.9$ at $2$ bits).

    \item \textbf{Rotation.}
    Removing Pillar~III changes \caq + \venice by $-1.1$ to $+1.5$ points, because the wrapped \caq already applies a random rotation inside each tier; on rotation-free PQ it contributes up to $7.8$ points (\Figref{fig:venice-ablation-pq}).
    In \saq, the segment rotation is the only rotation before \caq's coordinate descent, and removing it costs up to $10.3$ points on \bigann and $4.6$ on \glove ($2$ bits).

    \item \textbf{Norm restoration.}
    When segments are concatenated and $0$-bit tail dimensions are pruned, the length of the reassembled \caq reconstruction varies across datapoints, from truncated tail energy and from the $1/\cos(\vo_{i,s},\vo_{a,i,s})$ factor of low-bit segments.
    Removing Pillar~IV costs \venice $13.0$, $26.5$, and $21.4$ points on \bigann and $3.6$, $7.6$, and $12.5$ on \openai at $4$, $2$, and $1$ bits.
    The same correction also helps \saq ($+11.7$, $+25.4$, $+20.3$ on \bigann), but \venice remains $7.0$ and $4.9$ points ahead on \bigann at $2$ and $1$ bits, where $64$-dimension segmentation is the bottleneck.
\end{enumerate}

\begin{table*}[t]
\centering
\caption{\textbf{\venice vs.\ \saq on \caq, pillar by pillar} ($\mathrm{Recall}@10@10$, \%). Left: recall of the two constructions (bold: higher). Right: change in recall ($\Delta$, points) when a component is removed from its own pipeline; negative values mean the component helps. For \saq the components are PCA, DP allocation, and segment rotation; for \venice they are Pillars~I--IV. $^\dagger$\saq has no norm restoration: this column is measured from \saq with \venice's norm restoration added. Datasets ordered by dimension $d$.}
\label{tab:meta_ablation_caq_saq}
\vspace{1mm}
\small
\setlength{\tabcolsep}{4pt}
\resizebox{\textwidth}{!}{
\begin{tabular}{llrcccccccccc}
\toprule
 & & & \multicolumn{2}{c}{\textbf{Recall (\%)}} & \multicolumn{2}{c}{\textbf{Decorrelation}} & \multicolumn{2}{c}{\textbf{Allocation}} & \multicolumn{2}{c}{\textbf{Rotation}} & \multicolumn{2}{c}{\textbf{Norm restoration}} \\
\cmidrule(lr){4-5} \cmidrule(lr){6-7} \cmidrule(lr){8-9} \cmidrule(lr){10-11} \cmidrule(lr){12-13}
\textbf{Rate} & \textbf{Dataset} & $d$ & \textbf{\saq} & \textbf{\caq + \venice} & \saq & \venice & \saq & \venice & \saq & \venice & \saq$^\dagger$ & \venice \\
\midrule
\textbf{4-bit} & \glove    & 100  & \textbf{91.2} & 90.9          & $+0.7$  & $+0.7$  & $+0.0$  & $+0.0$  & $-4.1$  & $+1.5$ & $+0.0$  & $+0.2$  \\
               & \bigann   & 128  & 76.6          & \textbf{88.2} & $-10.5$ & $-5.2$  & $-10.0$ & $-5.7$  & $-8.9$  & $-0.3$ & $-11.7$ & $-13.0$ \\
               & \gist     & 960  & 99.0          & \textbf{99.4} & $-1.4$  & $-1.1$  & $-1.6$  & $-0.9$  & $-0.4$  & $+0.3$ & $-0.4$  & $-0.0$  \\
               & \openai   & 1536 & 95.3          & \textbf{97.6} & $-5.3$  & $-3.1$  & $-6.2$  & $-3.1$  & $-0.9$  & $-0.3$ & $-3.0$  & $-3.6$  \\
               & \wikifull & 3072 & 99.2          & \textbf{99.6} & $-4.6$  & $-4.1$  & $-4.6$  & $-3.8$  & $-0.7$  & $-0.2$ & $-0.2$  & $-0.2$  \\
\midrule
\textbf{2-bit} & \glove    & 100  & 71.5          & \textbf{73.6} & $+1.0$  & $-0.8$  & $+0.0$  & $-1.0$  & $-4.6$  & $+0.3$ & $-0.9$  & $+0.0$  \\
               & \bigann   & 128  & 33.6          & \textbf{66.0} & $-10.2$ & $-16.9$ & $-9.6$  & $-18.7$ & $-10.3$ & $+0.0$ & $-25.4$ & $-26.5$ \\
               & \gist     & 960  & 96.6          & \textbf{97.5} & $-3.1$  & $-2.9$  & $-2.8$  & $-3.2$  & $-2.8$  & $-0.8$ & $-0.9$  & $-1.2$  \\
               & \openai   & 1536 & 85.4          & \textbf{90.9} & $-15.6$ & $-6.0$  & $-14.8$ & $-6.2$  & $-1.9$  & $+0.2$ & $-7.1$  & $-7.6$  \\
               & \wikifull & 3072 & \textbf{97.2} & 94.1          & $-13.2$ & $-6.2$  & $-12.5$ & $-6.8$  & $+0.1$  & $-0.4$ & $-0.9$  & $-2.2$  \\
\midrule
\textbf{1-bit} & \glove    & 100  & 48.4          & \textbf{50.6} & $-0.6$  & $-1.0$  & $+0.0$  & $-2.4$  & $-0.9$  & $+1.2$ & $-0.2$  & $-0.0$  \\
               & \bigann   & 128  & 12.7          & \textbf{37.9} & $-3.5$  & $-16.8$ & $-3.3$  & $-17.4$ & $-3.2$  & $-1.1$ & $-20.3$ & $-21.4$ \\
               & \gist     & 960  & 93.5          & \textbf{95.5} & $-4.1$  & $-4.7$  & $-5.2$  & $-5.4$  & $-4.4$  & $+0.2$ & $-1.5$  & $-1.6$  \\
               & \openai   & 1536 & 73.4          & \textbf{85.0} & $-26.7$ & $-17.0$ & $-26.4$ & $-17.6$ & $-2.6$  & $-0.4$ & $-12.1$ & $-12.5$ \\
               & \wikifull & 3072 & 90.0          & \textbf{91.8} & $-21.1$ & $-15.1$ & $-20.9$ & $-16.3$ & $-1.1$  & $-0.4$ & $-2.3$  & $-3.1$  \\
\bottomrule
\end{tabular}
}
\end{table*}

\clearpage

\end{document}